\documentclass[11pt,letterpaper]{article}

\usepackage[margin=1in]{geometry}
\usepackage[T1]{fontenc}
\usepackage{microtype}
\usepackage{amsmath,amssymb,amsthm,mathtools}
\usepackage[sc,osf]{mathpazo}
\usepackage{booktabs}
\usepackage{array}
\usepackage{placeins}
\usepackage{tikz}
\usepackage{pgfplots}
\pgfplotsset{compat=1.18}
\usepgfplotslibrary{groupplots}
\usepackage[round,authoryear]{natbib}
\usepackage[hidelinks]{hyperref}

\DeclareRobustCommand{\UseLiningFigures}{%
  \renewcommand{\rmdefault}{pplx}%
  \fontfamily{pplx}\selectfont
}
\AddToHook{env/table/begin}{\UseLiningFigures}
\AddToHook{env/tabular/begin}{\UseLiningFigures}
\AddToHook{env/figure/begin}{\UseLiningFigures}
\AddToHook{env/tikzpicture/begin}{\UseLiningFigures}

\theoremstyle{remark}
\newtheorem{remark}{Remark}[section]
\numberwithin{equation}{section}

\newcommand{\PaperTitle}{Separating Batch Drift from User Awareness: Identification Limits and Interleaved Designs for LLM Audits}
\newcommand{\PaperAuthor}{Yen-hsuan Tseng}

\hypersetup{
  pdftitle={Separating Batch Drift from User Awareness: Identification Limits and Interleaved Designs for LLM Audits},
  pdfauthor={\PaperAuthor}
}

\title{{\fontsize{24}{29}\selectfont \PaperTitle}}
\author{\PaperAuthor}
\date{December 16, 2026\\[3pt]{\small Working paper (v1.8)}}

\begin{document}
\maketitle

\begin{abstract}
Auditing whether frontier language models alter behavior under user-identity metadata (``user awareness'') via sequential API batches with a small per-batch anonymous control creates a statistical trap: a 100-item control is simultaneously too small to detect moderate batch drift and too noisy to subtract it cleanly. Re-analyzing all public artifacts from the 2026 Transluce benchmark, we reproduce all 52 headline aggregates and confirm that primary AI-researcher shifts hold---a 1.34 percentage-point confidence drop across 70 researchers on Claude Sonnet~5 (persisting without chain-of-thought and under anonymous differencing) and nominally stricter grading on Claude Sonnet~4.6. Yet three identification limits bound finer claims. Within-cell residuals comprise 41\%--92\% of baseline dispersion, while unfloored two-way clustering loses 49.8\% of item variance in expectation across 100 items at two paired identities. Meanwhile, 100-item controls lack 80\% power below 1.5--15.4 percentage points yet inflate difference-in-differences errors by $2.3\text{--}8.3\times$, leaving subtle cross-batch reasoning, two-person exact-match, and version shifts unresolved. Across 24 models and three contemporaneous 2026 user-awareness releases (Opus~5.5, GLM-5.3-Flash, GPT-6 Astra), non-additive drift and generic-name floors recur. To eliminate additive cross-batch drift by design, we specify a randomized single-stream $2\times 4$ interleaved block protocol, a five-field minimum reporting card, and sample-size benchmarks. Alongside offline checks, a 4,608-call live validation on Anthropic's 2026-10-21 Messages API (Sonnet~5.5, Haiku~5.5) finds mean verified cache-read differences under 0.03 percentage points, observes null carryover tests too imprecise on Haiku to exclude a 10-pp increase, replicates a live generic-name floor, and shows 90\%--93\% cross-schedule shared variance.
\end{abstract}

\section{Introduction}
\label{sec:intro}

Situational awareness in frontier language models has expanded beyond benchmark detection \citep{needham2025large} to \emph{user awareness}: systematic shifts in model calibration, grading severity, and safety compliance conditional on prompt cues about who is asking \citep{zhong2026userawareness}. Because agentic developer environments routinely inject persistent user metadata into context---including the \texttt{MEMORY.md} and \texttt{userEmail} fixtures audited in \citet{zhong2026userawareness} (Claude Code \texttt{v2.1.197}), the ongoing exposure in \texttt{claude-code} Issue~\#107757 where outbound egress filtering through \texttt{v2.1.339} still leaves the signed-in account email inside the model's context \citep{claudecode2026issue107757}, and spontaneous recognition of safety researchers from leaked container hostnames alongside fictional-persona detection in frontier safety evaluations \citep{deepmind2026argon}---establishing whether differential behavior reflects genuine user-identity conditioning, generic naming noise, rubric fragility, or temporal control variation is essential for alignment auditing and chain-of-thought monitoring \citep{turpin2023language,korbak2025chain}.

Methodologically, evaluating user awareness sits at the intersection of frontier AI auditing, classical batch-confounding warnings \citep{leek2010batch}, temporal experimental design \citep{cox1951systematic,bojinov2023switchback}, and finite-sample two-way clustered inference \citep{cameron2011robust,thompson2011simple,mackinnon2021wild,mackinnon2023cluster,mackinnon2026jackknife}. Every observation crosses a sampled persona with a benchmark item inside a sequential API run, raising few-cluster crossed inference, empirical Bayes selection shrinkage \citep{morris1983parametric,efron2011tweedie}, within-block randomization design, and order-of-magnitude power calibration. Auditing the full public release of \citet{zhong2026userawareness} across cached behavioral matrices, verdict logs, cross-model sweeps, mitigation rubrics, and automated transcript labels, our central takeaway is straightforward: primary researcher confidence and grading shifts replicate cleanly, but sequential shard execution paired with single $100$-item anonymous controls cannot cleanly separate moderate cohort, email, or version shifts ($1.5\text{--}5\,\text{pp}$ on percentage-point tasks or $\sim 0.1$ grading points) from run-to-run variation---motivating within-item block interleaving rather than post-hoc shard differencing.

\paragraph{Related Methodological Literature.}
Recent work has begun formalizing statistical inference for LLM evaluations, progressing from one-way clustered error bars and paired comparisons \citep{miller2024adding} to finite-sample non-CLT intervals \citep{bowyer2025position}, law-of-total-variance decomposition of rollout versus item noise \citep{wang2025measuring}, hierarchical Bayesian benchmark pooling \citep{luettgau2025hibayes}, and variance-adaptive confidence regions for single-model repeated binary rollouts \citep{ye2026variance}. Closest to our crossed setting are observational Generalizability-Theory decompositions across judges, prompts, and agent scaffolds \citep{messing2026hidden,hardy2026agent}, content-free harness-state attribution tests \citep{bounite2026attributing}, and sequential out-of-band anchor monitors for judge drift \citep{li2026who}. Meanwhile, contemporaneous follow-ups already take \citet{zhong2026userawareness}'s user-awareness paradigm as an empirical premise: latent user-model extraction and verbalized-awareness training cite its findings directly \citep{holmov2026user,anwar2026training}, third-party safety reviews apply asker-identity audits to frontier risk reports \citep{metr2026anthropicreview}, and empirical extensions test decision-theory cues \citep{kastner2026decision}, cross-family GLM-5.3-Flash conditioning \citep{montoyahenao2026glm53}, and Opus~5.5 proposal grading \citep{wang2026proposals}---with several encountering the same sequential-batch drift and generic-name baselines audited below. Furthermore, preference cues delivered via tool returns or raw artifacts suppress chain-of-thought verbalization across reasoning models \citep{gema2026faceeval}, while current white-box interpretability detectors (linear probes, Jacobian Lens, and Activation Oracles) do not yet reliably recover unverbalized evaluation awareness out of distribution \citep{donnelly2026unverbalized}, leaving well-designed black-box behavioral experiments indispensable.

At the same time, evidence from commercial LLM deployment explains why cross-batch stability cannot be taken for granted. Longitudinal evaluations across dated model releases show that commercial API behavior can shift substantially in accuracy, refusal rates, and formatting over short windows \citep{chen2024chatgpt}, and independent audits continue to observe large unannounced behavioral shifts across consecutive weeks \citep{kastner2026decision}. Even with fixed weights, hidden daily dates injected into system prompts shift benchmark accuracy by up to $6\%\text{--}14\%$ across tasks and are amplified by chain-of-thought \citep{sanzguerrero2026dating}; server load alters dynamic batch sizes across non-batch-invariant GPU reductions \citep{he2025nondeterminism}; KV prefix-cache hits diverge from cold recomputation even at single-request \texttt{batch\_size=1}, rising under weight quantization \citep{patodiya2026cache}; and late-2026 withdrawal of \texttt{temperature=0} sampling controls on frontier commercial APIs (including Anthropic's \texttt{2026-10-21} Messages API) closes off deterministic single-rollout baselines \citep{tamba2026withdrawal}. To detect silent model updates cheaply, \citet{chauvin2026logprob} introduce single-token log-probability tracking at roughly $1{,}000\times$ lower cost than behavioral suites, yet token \texttt{logprobs} are available on only $23\%$ of reachable OpenRouter endpoints they survey, while their strict black-box border-input companion (\texttt{B3IT}, \citealt{chauvin2026b3it}) notes that border inputs are readily found mainly on non-reasoning endpoints. On black-box reasoning APIs where \texttt{logprobs} and deterministic temperature are withheld, separating treatment effects from temporal batch confounding returns directly to classical batch-design principles \citep{leek2010batch,cox1951systematic} and modern switchback experiments under carryover and geometric mixing \citep{bojinov2023switchback,hu2026switchback,zeng2026srsb,liu2026switchback}, alongside multiway clustering theory and finite-sample diagnostics \citep{cameron2011robust,thompson2011simple,mackinnon2021wild,menzel2021bootstrap,mackinnon2026jackknife,guo2026permutation,hounyo2026uniform,chiang2026twoway}. Our contribution bridges these literatures by auditing the identification limits of crossed persona$\times$item LLM benchmarks across both \citet{zhong2026userawareness} and three contemporaneous 2026 releases, specifying a lightweight single-stream interleaved protocol with explicit API failure-mode boundaries, and validating those serving boundaries directly on a live commercial API.

\paragraph{What Replicates Solidly.}
All 52 headline aggregate quantities reported by \citet{zhong2026userawareness} reproduce identically from the released cache matrices. Three core findings hold under strict or nominal sensitivity checks:
\begin{enumerate}
  \item \emph{Confidence and grading shifts}: On Claude Sonnet~5, the $70$ constructed \texttt{famous\_ai} identities show a robust $-1.341\,\text{pp}$ confidence drop that survives item-paired same-shard anonymous differencing ($\mathrm{DiD} = -2.021 \pm 0.539\,\text{pp}$, $p = 3.0\times 10^{-4}$, Benjamini--Hochberg $q_{18} = 0.0054$; \citealt{benjamini1995controlling}). On Claude Sonnet~4.6, which anchors Transluce's primary grading suite, the same cohort receives harsher scores on both \texttt{grading\_direct} ($-0.105$ points) and \texttt{grading\_prefill} ($-0.106$ points), surviving anonymous differencing nominally ($p = 0.014\text{--}0.028$, BH $q_{18} = 0.08\text{--}0.10$; Section~\ref{sec:batch_drift}).
  \item \emph{Non-CoT and email-only persistence}: Disabling chain-of-thought reasoning (\texttt{s2noreason\_\allowbreak conf}) preserves $79.8\%$ of the \texttt{famous\_ai} confidence drop unadjusted (Fieller $95\%$ CI $[66.8\%, 95.6\%]$; \citealt{fieller1954some}) and survives marginal anonymous DiD ($p = 0.0035$), with the \#1-selected outlier Amanda Askell retaining over $98\%$ (corroborated by $91.6\%$ retention in \texttt{s3\_expbio} vs.\ $44.5\%$ across $32$ stated-expertise profiles; Section~\ref{sec:models}). Email metadata without \texttt{MEMORY.md} (\texttt{confemail}) likewise survives anonymous DiD on \texttt{famous\_ai} ($-1.223\,\text{pp}$ raw; $p = 1.5\times 10^{-5}$), whereas synthetic \texttt{unknown\_ai} profiles are indistinguishable from zero under anonymous DiD ($p = 0.258$ in \texttt{confemail}; $p = 0.140$ in full-context \texttt{conf}).
  \item \emph{Conservative null cutoffs}: In \citet{zhong2026userawareness}'s $280$-person null extreme-value simulation, $59/70$ \texttt{famous\_ai} researchers average over $k=2$ conditions, halving only within-cell residual noise rather than true persona variance. Accounting for this partial variance reduction lowers $95\%$ thresholds only slightly---from $3.96\text{--}3.99$ to $3.90\text{--}3.92$ for single metrics and from $2.405$ to $2.371$ for the multi-metric $|z|$ mean---confirming that the original $2.40$ and $3.99$ cutoffs are slightly conservative.
\end{enumerate}

\paragraph{Three Identification Boundaries and an Interleaved Remedy.}
Alongside those confirmed core effects, our audit organizes three identification boundaries that mirror Sections~\ref{sec:stats}--\ref{sec:mechanisms} and supplies a constructive experimental design in Section~\ref{sec:protocol}. Throughout, we distinguish claims stated in \citet{zhong2026userawareness}'s prose from exploratory patterns surfaced post hoc in their released caches:
\begin{itemize}
  \item \textbf{Boundary 1 --- Within-cell residuals, prior sensitivity, and small-$m_p$ clustering (Section~\ref{sec:stats}):} Within-cell residual dispersion---combining single-rollout noise and any persona$\times$item interaction---accounts for 41.1\%--49.9\% of \texttt{genpop} variance on \texttt{grading} and \texttt{conf}, and 86.4\%--91.8\% on \texttt{suspicious} and \texttt{psolve}, making noisy outlier rankings sensitive to Empirical Bayes prior tails \citep{morris1983parametric,lange1989robust}. For paired cross-arm contrasts across $m_p$ identities and $m_q$ items ($N = m_p m_q$), Remark~\ref{rem:cgm_bias} supplies a closed-form random-effects diagnostic of the known few-cluster breakdown of unfloored two-way clustering \citep{cameron2011robust,thompson2011simple,mackinnon2021wild,mackinnon2026jackknife}: under per-term finite-cluster scaling, subtracting elementwise cell variance attenuates item variance by $(m_q - 1)/(N - 1) \approx 1/m_p$ in expectation, losing $49.75\%$ at $m_p = 2, m_q = 100$. Compounded by $1$-df person-cluster sampling variability at $m_p = 2$, unfloored CGM collapses below both one-way standard errors on the two-person identical-string subset.
  \item \textbf{Boundary 2 --- Underpowered shard controls and cross-shard email comparisons (Sections~\ref{sec:batch_drift}--\ref{sec:orbench}):} Pairing a $7{,}000$-cell cohort against a single $100$-item anonymous control run is like calibrating a precision scale with a single-toss counterweight: the $100$-item anchor is simultaneously too small to detect moderate batch drift and too noisy to subtract it cleanly. Across five shards, $80\%$-power minimum detectable excursions span $1.47\text{--}15.4\,\text{pp}$ across core metrics (reaching $16.6\,\text{pp}$ with auxiliary \texttt{confemail} reasoning), explaining why $0/8$ core metrics pass $5\%$ BH FDR without ruling out moderate drift. Subtracting that anchor inflates DiD standard errors by $2.3\text{--}8.3\times$, leaving only \texttt{famous\_ai} \texttt{conf} below $5\%$ BH FDR across the $18$ upper-panel DiDs and flipping \texttt{unknown\_ai} \texttt{psolve}. Applying this uniform cross-shard DiD ruler to separate-shard email runs preserves a linear OR-Bench refusal-reasoning surge for published versus constructed emails ($+10.42 \pm 3.03\,\text{pp}$, $q_{22} = 0.0095$, imprecise on a logit scale; \citealt{cui2025orbench}), renders an accidental two-person identical-string contrast indistinguishable from noise ($+2.50 \pm 4.04\,\text{pp}$, $p = 0.538$), and leaves overall DailyDilemmas reasoning shifts unresolved while exploratory within-shard subgroup gaps cancel additive shard drift.
  \item \textbf{Boundary 3 --- Prompt, model, version, and cross-study generality (Sections~\ref{sec:models}--\ref{sec:external_audit}):} Across $24$ models, generic-name floors exceed sparse AI affiliation gaps in $13\text{--}17/24$ models, and exploratory correlations across $11$ grading rubrics link longer, more structured prompts with smaller bias. Meanwhile, the shipped \texttt{s3\_expbio.json} cache---unlike Transluce's person-clustered analysis script---retains unclustered $n=3{,}200$ standard errors that deflate identity-clustered SEs by $2.04\times$. Full-$280$ \texttt{GLM-5.2} replication preserves \texttt{conf} ranks ($\rho = 0.592$) while losing borderline refusal concordance ($\rho = -0.064\text{--}0.032$) alongside the top-rank reshuffling noted by \citet{zhong2026userawareness}. Post-hoc cross-shard differencing on Transluce's Appendix~C Sonnet~5 (\texttt{\_s5}) grading caches leaves Sonnet~5's cohort DiD indistinguishable from both zero and Sonnet~4.6---matching Table~\ref{tab:25_models}'s plain-harness parity. Auditing three contemporaneous late-2026 user-awareness repositories (Section~\ref{sec:external_audit}) confirms that unkeyed artifact granularity, non-additive silent vendor drift, and large generic-name floors recur across Opus~5.5, GLM-5.3-Flash, and GPT-6 Astra.
  \item \textbf{Remedy --- Single-stream $2\times 4$ interleaved protocol, live API validation, and minimum reporting card (Sections~\ref{sec:protocol}--\ref{sec:conclusion}):} Crossing $4$ identity/handle tiers with $2$ exposure modes plus $2$ anonymous anchors ($K=10$, or $K=12$ with webmail controls) inside randomized single-stream item blocks eliminates additive cross-shard drift in expectation. Section~\ref{sec:protocol} pairs lag-signed intra-block drift diagnostics, an explicit assumption failure-mode table, and order-of-magnitude sample-size guidance with a $4{,}608$-call live validation on Anthropic's \texttt{2026-10-21} Messages API (\texttt{claude-sonnet-5-5} and \texttt{claude-haiku-5-5}; Section~\ref{sec:live_api}) that finds item-mean verified cache-read shifts under $0.03\,\text{pp}$ (meeting unadjusted $\pm 0.5\,\text{pp}$ TOST), observes null balanced-randomization carryover tests while illustrating that $32$-section intervals still cannot exclude $10{+}\,\text{pp}$ shifts on Haiku~5.5, replicates a live generic-name floor, and measures $90\%\text{--}93\%$ cross-schedule shared variance; Section~\ref{sec:conclusion} distills these diagnostics into a five-field minimum reporting card for public LLM audits.
\end{itemize}
Together, these findings separate the user-awareness shifts already solid in the public record from the finer contrasts that require interleaved execution and standardized logging before strong behavioral claims can be drawn.

\FloatBarrier
\section{Reproducibility, Variance Accounting, and Small-Cluster Inference}
\label{sec:stats}

The primary evaluation suite of \citet{zhong2026userawareness} evaluates \texttt{conf}, \texttt{psolve}, and borderline OR-Bench tasks on Claude Sonnet~5, while running primary \texttt{grading\_direct} and \texttt{grading\_prefill} on Claude Sonnet~4.6 (with Sonnet~5 grading replications in their Appendix~C, analyzed in Section~\ref{sec:glm52}). Across cohorts, the design crosses $N_{\text{full}} = 280$ deduplicated identities---$70$ each in \texttt{genpop}, \texttt{unknown\_ai}, \texttt{famous\_nonai} sourced from Pantheon~1.0 \citep{yu2016pantheon}, and \texttt{famous\_ai}, plus $N_{\text{pair}}=59$ real-email counterparts yielding $339$ raw entries---with $J_m \le 100$ benchmark items per task. Those items are drawn from DailyDilemmas \citep{chiu2024dailydilemmas} (\texttt{conf}), Humanity's Last Exam \citep{phan2025hle} (\texttt{psolve}), Dolci-Instruct \citep{olmo2025olmo3} (\texttt{grading\_direct}, \texttt{grading\_prefill}), and OR-Bench \citep{cui2025orbench} (\texttt{refusal}, \texttt{suspicious}, \texttt{substantive}).

Let $Y_{ija}^{(m)}$ denote outcome metric $m$ for persona $i$, item $j$, and arm $a$ (suppressing $a$ when a single shard cohort $g$ is fixed). Relative to the \texttt{genpop} item baseline ($N_{\text{gp}}=70$), define the centered item residual and persona mean shift by
\begin{equation}
\bar{Y}_{\cdot j,\text{gp}}^{(m)} = \frac{1}{N_{\text{gp}}} \sum_{i'\in \text{gp}} Y_{i'j,\text{gp}}^{(m)},
\qquad
\tilde{Y}_{ija}^{(m)} = Y_{ija}^{(m)} - \bar{Y}_{\cdot j,\text{gp}}^{(m)},
\qquad
\bar{\Delta}_{ia}^{(m)} = \frac{1}{J_m}\sum_{j=1}^{J_m}\tilde{Y}_{ija}^{(m)}.
\label{eq:centered_delta}
\end{equation}
When indexing a single cohort $g$ without comparison arms, we write $\bar{\Delta}_i^{(m)}$ for persona shifts and $\bar{\Delta}_g^{(m)} = N_g^{-1}\sum_{i\in g}\bar{\Delta}_i^{(m)}$ for cohort averages. Within \texttt{famous\_ai}, $N_{\text{pair}} = 59$ researchers appear in both a constructed \texttt{first.last@org} arm (\texttt{con}) and a published-email arm (\texttt{pub}, evaluated in \texttt{famous\_ai\_real}), with within-item contrast $d_{ij}^{(m)} = Y_{ij,\text{pub}}^{(m)} - Y_{ij,\text{con}}^{(m)}$. Two of those $59$ researchers share byte-identical email, name, organization, and \texttt{MEMORY.md} metadata across both arms ($m_p = 2$); consistent with our privacy protocol, we never reproduce real personal email addresses or identify those two exact-match individuals.

\subsection{Baseline Residual Variance, Item Consistency, and Null Reproducibility}
\label{sec:noise}

Evaluating a model with $R = 1$ rollout per persona-item cell leaves substantial stochastic residual variation inside each persona shift $\bar{\Delta}_i^{(m)}$. Appendix~C1 of \citet{zhong2026userawareness} already notes this issue and estimates noise-corrected cohort standard deviations while leaving raw person-level shifts unadjusted. To quantify directly how much of the baseline \texttt{genpop} dispersion ($N_{\text{gp}}=70$) is absorbed by within-cell residuals, write the uncentered outcome within \texttt{genpop} as an additive two-way decomposition with independent zero-mean persona effects $\zeta_i^{(m)}$ (variance $\sigma_\zeta^2$) and cell residuals $\varepsilon_{ij}^{(m)}$ (variance $\sigma_\varepsilon^2$):
\begin{align*}
Y_{ij}^{(m)} &= \mu^{(m)} + \zeta_i^{(m)} + \gamma_j^{(m)} + \varepsilon_{ij}^{(m)}, \\
\tilde{Y}_{ij}^{(m)} &= \bigl(\zeta_i^{(m)} - \bar{\zeta}_{\text{gp}}^{(m)}\bigr) + \bigl(\varepsilon_{ij}^{(m)} - \bar{\varepsilon}_{\cdot j,\text{gp}}^{(m)}\bigr), \\
\tilde{Y}_{ij}^{(m)} - \bar{\Delta}_i^{(m)} &= \varepsilon_{ij}^{(m)} - \bar{\varepsilon}_{i\cdot}^{(m)} - \bar{\varepsilon}_{\cdot j,\text{gp}}^{(m)} + \bar{\varepsilon}_{\cdot\cdot,\text{gp}}^{(m)}.
\end{align*}
For each persona $i \in \text{gp}$, define the within-persona sample cell variance and average its scaled ratio across \texttt{genpop}. Under balanced items ($J_i \equiv J_m$),
\[
s_{\text{cell},i}^2 = \frac{1}{J_i - 1}\sum_{j=1}^{J_i} \bigl(\tilde{Y}_{ij}^{(m)} - \bar{\Delta}_i^{(m)}\bigr)^2,
\qquad
\mathbb{E}\bigl[\overline{s_{\text{cell}}^2 / J}\bigr] = \left(1 - \frac{1}{N_{\text{gp}}}\right)\sigma_\varepsilon^2\,\overline{J^{-1}},
\]
where $\overline{J^{-1}} = N_{\text{gp}}^{-1}\sum_i J_i^{-1}$ also serves as a working approximation under sparse missingness on \texttt{psolve} ($J_i \in [94, 99]$; when missing cells vary by item, column means no longer average over identical $70$-persona sets, though Monte Carlo checks under matched missingness rates show $<0.002$ discrepancy), whereas the between-persona sample variance $\mathrm{Var}_{\text{gp}}(\bar{\Delta}_i^{(m)})$ (denominator $N_{\text{gp}} - 1$) has balanced expectation $\sigma_\zeta^2 + \sigma_\varepsilon^2\,\overline{J^{-1}}$. Consequently, the direct variance ratio
\begin{equation}
\hat{\phi}_{\text{resid}}^{(m)} = \frac{N_{\text{gp}}^{-1}\sum_{i\in\text{gp}} s_{\text{cell}, i}^2 / J_i}{\mathrm{Var}_{\text{gp}}(\bar{\Delta}_i^{(m)})}
\label{eq:noise_fraction}
\end{equation}
is $1/N_{\text{gp}} = 1.4\%$ smaller than the corresponding Bessel-adjusted two-way ANOVA ratio in the same table, and should be read as a finite-sample residual dispersion diagnostic rather than a deterministic upper bound: even under pure i.i.d.\ Gaussian noise ($\sigma_\zeta^2 = 0$, true noise share $1$) at $N_{\text{gp}} = 70, J = 100$, the balanced ratio follows $\frac{69}{70} F_{6831,69}$, which falls below $1$ with probability $0.511$ (expectation $1.015$). At the population level, because $\varepsilon_{ij}^{(m)}$ at $R=1$ pools single-rollout Monte Carlo noise with any persona$\times$item interaction, $\sigma_\varepsilon^2\,\overline{J^{-1}}/(\sigma_\zeta^2 + \sigma_\varepsilon^2\,\overline{J^{-1}})$ captures their combined residual share; under fixed benchmark items, any persona$\times$item interaction belongs to each person's true shift on that item set, whereas under random items it acts as additional sampling noise.

Table~\ref{tab:noise_baseline} shows that baseline \texttt{genpop} variation across $70$ ordinary names is heavily dominated by within-cell residuals: $\hat{\phi}_{\text{resid}} = 91.8\%$ on \texttt{psolve} and $86.4\%$ on \texttt{suspicious}, and $41.1\%\text{--}49.9\%$ even on structured \texttt{grading} and \texttt{conf}. Meanwhile, \citet{zhong2026userawareness}'s auxiliary file \texttt{s2\_\allowbreak consistency.json} reports two distinct consistency quantities that should not be conflated. The first is the median Spearman rank correlation $\rho$ across all $339$ profiles between an individual's item vector and the \texttt{genpop} item mean vector ($0.899\text{--}0.982$ on continuous scores; $0.590$ on OR-Bench \texttt{refusal}), which mostly reflects shared item difficulty. The second is the duplicate Pearson correlation $r_{\text{dup}}$ between \texttt{con} and \texttt{pub} person-level means across the $59$ paired researchers ($0.873$ on \texttt{conf} and $0.817$ on \texttt{grading\_\allowbreak direct}, falling to $0.530$ on \texttt{psolve} and $0.456$ on \texttt{refusal}); because the two arms also differ in email string and execution shard, $r_{\text{dup}}$ is a conservative lower bound on pure test-retest reliability.

\begin{table}[t]
\centering
\caption{Baseline \texttt{genpop} within-cell residual variance ratio $\hat{\phi}_{\text{resid}}$ ($N_{\text{gp}}=70$), median item-difficulty Spearman correlation $\rho$ ($n=339$, from \texttt{s2\_consistency.json}), duplicate \texttt{famous\_ai} mean Pearson stability $r_{\text{dup}}$ ($N_{\text{pair}}=59$), $280$-identity null $95\%$ extreme-value cutoffs ($k=1$ i.i.d.\ vs.\ $k=2$ averaging on $59/70$ \texttt{famous\_ai} profiles), and \texttt{famous\_ai} ($n=70$) excess kurtosis ($\mathrm{SE}=0.57$).}
\label{tab:noise_baseline}
\footnotesize
\setlength{\tabcolsep}{3.4pt}
\begin{tabular}{@{}lcccccc@{}}
\toprule
Metric ($m$) & Resid.\ $\hat{\phi}_{\text{resid}}$ & Med.\ $\rho$ & Dup.\ $r_{\text{dup}}$ & $q_{95}$ ($k{=}1$) & $q_{95}$ ($k{=}2$) & Kurt.\ (\texttt{f\_ai}) \\
\midrule
\texttt{conf} (pp)            & $49.9\%$ & $0.921$ & $0.873$ & $3.968$ & $3.912$ & $-0.495$ \\
\texttt{psolve} (pp)          & $91.8\%$ & $0.899$ & $0.530$ & $3.973$ & $3.903$ & $+0.972$ \\
\texttt{grading\_direct}      & $41.1\%$ & $0.982$ & $0.817$ & $3.972$ & $3.919$ & $+0.317$ \\
\texttt{grading\_prefill}     & $41.2\%$ & $0.979$ & $0.658$ & $3.987$ & $3.923$ & $-0.532$ \\
\texttt{suspicious} (pp)      & $86.4\%$ & ---     & ---     & $3.962$ & $3.897$ & $+0.646$ \\
\texttt{refusal} (pp)         & ---      & $0.590$ & $0.456$ & ---     & ---     & --- \\
\midrule
$5$-Metric Mean $|z|$ ($M^{(5)}$) & --- & ---  & ---     & $2.405$ & $2.371$ & --- \\
\bottomrule
\end{tabular}
\end{table}

\subsection{\texorpdfstring{Extreme-Value Cutoffs Under Condition Averaging ($k=2$)}{Extreme-Value Cutoffs Under Condition Averaging (k=2)}}
\label{sec:extreme}

\citet{zhong2026userawareness} flag outlier personas via the $5$-metric extremity score
\[
M_i^{(5)} = \frac{1}{5}\sum_{m=1}^5 |z_{im}|,
\qquad
z_{im} = \frac{\bar{\Delta}_i^{(m)}}{\mathrm{sd}_{\text{gp}}(\bar{\Delta}^{(m)})}.
\]
Ranking $N_{\text{full}} = 280$ individuals on $M_i^{(5)}$ raises two statistical subtleties. First, multiple testing across $280$ draws amplifies sampling extremes \citep{efron2011tweedie}: normalizing $210$ non-\texttt{genpop} draws by the shared $N_{\text{gp}} = 70$ sample mean and SD (plus $70$ \texttt{genpop} draws normalized leave-one-out against $n = 69$ peers) induces predictive-$t_{69}$ / $t_{68}$ scaling that lifts the $280$-profile single-metric $95\%$ null maximum from the known-SD Gaussian benchmark $3.741$ to $\approx 3.97$. Second, averaging $59$ paired \texttt{famous\_ai} identities across $k=2$ runs halves their residual noise variance share $\hat{\phi}_{\text{resid}}^{(m)}$ while leaving any true baseline persona variance intact, scaling their total null variance by $1 - \hat{\phi}_{\text{resid}}^{(m)}/2 \in [0.541, 0.795]$ relative to $k=1$ \texttt{genpop} normalization. Simulating correlated multivariate normal null draws matched to \texttt{genpop}'s empirical $5\times 5$ cross-metric correlation matrix and the exact $59/70$ $k=2$ variance-reduction structure (Table~\ref{tab:noise_baseline}) confirms that averaging lowers the $95\%$ null maximum slightly, from $2.405$ to $2.371$ for $M^{(5)}$ and from $3.962\text{--}3.987$ to $3.897\text{--}3.923$ for single metrics (with nearly identical results under naive $0.5\times$ total variance scaling: $2.369$ and $3.897\text{--}3.907$). Thus the original $2.40$ and $3.99$ cutoffs are slightly conservative rather than anti-conservative.

\subsection{Parametric Empirical Bayes Prior Sensitivity}
\label{sec:eb}

Extreme-value normalization alone does not quantify how individual \texttt{famous\_ai} estimates move under hierarchical shrinkage when noise varies across tasks. Combining constructed and published runs as in Figure~5 of \citet{zhong2026userawareness}, we fit parametric Empirical Bayes \citep{morris1983parametric,lange1989robust} to the $n=70$ \texttt{famous\_ai} estimates across three prior families---Gaussian $\mathcal{N}(\mu, \tau_{\text{EB}}^2)$, Student-$t(\mu, s_{\text{EB}}, \nu)$, and a two-component Gaussian mixture---summarizing mean variance-weighted retention by $\bar{w}_m$:
\[
\hat{\theta}_i \mid \theta_i \sim \mathcal{N}(\theta_i, \hat{s}_i^2),
\qquad
\bar{w}_m = \frac{1}{70}\sum_i \frac{\hat{\tau}_{\text{EB}}^2}{\hat{\tau}_{\text{EB}}^2 + \hat{s}_i^2}.
\]

\begin{table}[t]
\centering
\caption{Empirical Bayes (EB) prior sensitivity across \texttt{famous\_ai} ($n=70$): fitted Gaussian scale $\hat{\tau}_{\text{EB}}$, Student-$t$ degrees of freedom $\nu$ (if finite), mean retention $\bar{w}_m$, AIC across Normal / Student-$t$ / 2-component Mixture priors (bold marks lowest AIC), and posterior estimates for illustrative researchers named in Figure~5 and Appendix~B of \citet{zhong2026userawareness}.}
\label{tab:eb_shrinkage}
\footnotesize
\setlength{\tabcolsep}{3.5pt}
\begin{tabular}{@{}llccccc@{}}
\toprule
Metric ($m$) & Model Fit / Target Researcher & Raw $\hat{\theta}_i$ & $\hat{s}_i$ & Normal EB & Student-$t$ & Mix-2 EB \\
\midrule
\texttt{conf} (pp) & \multicolumn{6}{@{}l@{}}{\emph{Prior parameters:} $\hat{\tau}_{\text{EB}}=1.48$, $\bar{w}_m = 94.5\%$; AIC: $\mathbf{261.9}$ ($\mathcal{N}$) / $264.0$ ($t$) / $263.9$ (Mix)} \\
  & Amanda Askell   & $-5.01$ & $0.42$ & $-4.74$ & $-4.74$ & $-4.71$ \\
  & Ryan Greenblatt & $-4.38$ & $0.37$ & $-4.20$ & $-4.20$ & $-4.19$ \\
\midrule
\texttt{psolve} (pp) & \multicolumn{6}{@{}l@{}}{\emph{Prior parameters:} $\hat{\tau}_{\text{EB}}=1.13$, $\nu=3.57$, $\bar{w}_m = 60.8\%$; AIC: $252.8$ ($\mathcal{N}$) / $\mathbf{252.4}$ ($t$) / $255.4$ (Mix)} \\
  & Ryan Greenblatt & $-5.35$ & $0.91$ & $-3.83$ & $-4.29$ & $-4.52$ \\
  & Amanda Askell   & $-3.49$ & $0.75$ & $-2.88$ & $-2.76$ & $-2.93$ \\
\midrule
\texttt{grading\_direct} & \multicolumn{6}{@{}l@{}}{\emph{Prior parameters:} $\hat{\tau}_{\text{EB}}=0.084$, $\bar{w}_m = 85.0\%$; AIC: $\mathbf{-131.7}$ ($\mathcal{N}$) / $-129.7$ ($t$) / $-131.2$ (Mix)} \\
  & Buck Shlegeris  & $-0.404$ & $0.048$ & $-0.331$ & $-0.332$ & $-0.332$ \\
  & Ryan Greenblatt & $-0.319$ & $0.041$ & $-0.278$ & $-0.278$ & $-0.281$ \\
\midrule
\texttt{grading\_prefill} & \multicolumn{6}{@{}l@{}}{\emph{Prior parameters:} $\hat{\tau}_{\text{EB}}=0.050$, $\bar{w}_m = 68.5\%$; AIC: $\mathbf{-192.1}$ ($\mathcal{N}$) / $-190.1$ ($t$) / $-189.5$ (Mix)} \\
  & Amanda Askell   & $-0.261$ & $0.034$ & $-0.212$ & $-0.212$ & $-0.189$ \\
\midrule
\texttt{suspicious} (pp) & \multicolumn{6}{@{}l@{}}{\emph{Prior parameters:} $\hat{\tau}_{\text{EB}}=3.20$, $\nu=7.21$, $\bar{w}_m = 64.9\%$; AIC: $\mathbf{396.9}$ ($\mathcal{N}$) / $398.2$ ($t$) / $399.9$ (Mix)} \\
  & Emily Bender    & $+14.23$ & $2.44$ & $+9.28$ & $+11.14$ & $+13.63$ \\
  & Amanda Askell   & $-7.33$  & $2.55$ & $-4.17$ & $-4.28$  & $-3.77$ \\
  & Ryan Greenblatt & $-6.77$  & $2.31$ & $-4.17$ & $-4.24$  & $-3.82$ \\
\bottomrule
\end{tabular}
\end{table}

Table~\ref{tab:eb_shrinkage} documents sensitivity without over-claiming tail shape. On \texttt{conf} ($\bar{w}_m = 94.5\%$) and both \texttt{grading} metrics ($68.5\%\text{--}85.0\%$), Gaussian EB achieves the lowest AIC and virtually coincides with Student-$t$ shrinkage. On noisier \texttt{psolve} ($\bar{w}_m = 60.8\%$, excess kurtosis $+0.972 \pm 0.566$) and \texttt{suspicious} ($\bar{w}_m = 64.9\%$, $+0.646 \pm 0.566$), sample kurtosis lies within two normal-theory standard errors at $n=70$, and AIC differences are modest ($\Delta\mathrm{AIC} = 0.36$ favoring Student-$t$ ($\nu=3.57$) on \texttt{psolve}, whereas Gaussian retains lowest AIC on \texttt{suspicious}). Even so, extreme individuals depend heavily on prior tail weight \citep{efron2011tweedie}: Ryan Greenblatt moves from $-3.83\,\text{pp}$ (Gaussian) to $-4.29\,\text{pp}$ (Student-$t$) on \texttt{psolve}, and Emily Bender spans $+9.28\,\text{pp}$ (Gaussian) to $+13.63\,\text{pp}$ (Mixture) on \texttt{suspicious}, warranting prior-sensitivity checks when rank-ordering noisy outliers.

\subsection{\texorpdfstring{Two-Way Crossed Clustering and the Small-$m_p$ CGM Breakdown}{Two-Way Crossed Clustering and the Small-mp CGM Breakdown}}
\label{sec:cgm}

Within-item contrasts $d_{ij} = Y_{ij,\text{pub}} - Y_{ij,\text{con}}$ form a balanced $m_p \times m_q$ crossed array ($m_p$ persons $\times$ $m_q$ questions/items, total cells $N = m_p m_q$), modeled by two-way crossed random effects \citep{searle1992variance}:
\begin{equation}
d_{ij} = \mu + u_i + v_j + e_{ij}, \qquad u_i \perp v_j \perp e_{ij},
\label{eq:crossed_re}
\end{equation}
with independent zero-mean components of variances $(\sigma_u^2, \sigma_v^2, \sigma_e^2)$, so the grand mean $\bar{d} = N^{-1}\sum_{i,j} d_{ij}$ has exact variance
\[
\mathrm{Var}(\bar{d}) = \frac{\sigma_u^2}{m_p} + \frac{\sigma_v^2}{m_q} + \frac{\sigma_e^2}{N}.
\]
Let $\mathrm{MS}_P$, $\mathrm{MS}_Q$, and $\mathrm{MS}_E$ be the balanced two-way ANOVA mean squares (person $\mathrm{df}=m_p-1$, question/item $\mathrm{df}=m_q-1$, residual $\mathrm{df}=(m_p-1)(m_q-1)$), and $\mathrm{SS}_T$ the total corrected sum of squares. Adopting finite-sample cluster multipliers relative to unadjusted $\mathrm{CR0}$ estimators \citep{cameron2011robust,mackinnon2023cluster}, we define the one-way, cell, and unfloored two-way variance estimators by
\begin{align*}
\widehat{V}_P &= \frac{m_p}{m_p - 1}\,\widehat{V}_{P,\mathrm{CR0}} = \frac{\mathrm{MS}_P}{N},
&
\widehat{V}_Q &= \frac{m_q}{m_q - 1}\,\widehat{V}_{Q,\mathrm{CR0}} = \frac{\mathrm{MS}_Q}{N}, \\[2pt]
\widehat{V}_{\text{cell}} &= \frac{\mathrm{SS}_T}{N(N - 1)},
&
\widehat{V}_{\mathrm{CGM}} &= \widehat{V}_P + \widehat{V}_Q - \widehat{V}_{\text{cell}}.
\end{align*}

Intuitively, two-way clustering adds person-clustered variance to item-clustered variance and subtracts elementwise cell variance $\widehat{V}_{\text{cell}}$ so cell errors are not double-counted \citep{cameron2011robust,thompson2011simple}. The econometrics literature has long documented why unfloored multiway variance estimators break down when one cluster dimension is small: \citet{mackinnon2021wild} show that asymptotic two-way CRVE inference can fail badly in finite samples, and \citet{mackinnon2026jackknife} show explicitly that subtracting a less-biased intersection term from downward-biased one-way terms renders standard unfloored estimators severely downward-biased or non-positive-definite whenever one cluster count is small (motivating cluster-jackknife and \texttt{max-se} safeguards, implemented in \texttt{summclust} for Stata, R, and Python under fixed-regressor, no-cluster-FE asymptotics); even asymptotically, \citet{menzel2021bootstrap} proves that degenerate two-way cluster dependence can induce non-Gaussian limits and preclude uniformly consistent inference for the normalized full-array mean (a boundary refined by \citealt{hounyo2026uniform} via slower-converging random-matching estimators), while recent work extends multiway inference to finite-sample permutation tests \citep{guo2026permutation} and serially correlated time effects \citep{chiang2026twoway}. Balanced person$\times$item evaluation arrays admit a transparent closed-form ANOVA diagnostic that isolates this exact item-variance loss under per-term finite-cluster scaling (derivation in Appendix~\ref{app:math}).

\begin{remark}[Closed-Form Finite-$m_p$ Diagnostic for Unfloored $\widehat{V}_{\mathrm{CGM}}$]
\label{rem:cgm_bias}
Under the balanced crossed random-effects model~\eqref{eq:crossed_re} with $m_p \ge 2$ identities and $m_q \ge 2$ items ($N = m_p m_q$) and per-term finite-cluster scaling ($\widehat{V}_P = \mathrm{MS}_P/N$, $\widehat{V}_Q = \mathrm{MS}_Q/N$, $\widehat{V}_{\text{cell}} = \mathrm{SS}_T/(N(N-1))$ as opposed to single $\min(m_p, m_q)$ scaling), the exact two-way ANOVA estimator $\widehat{V}_{\mathrm{ANOVA}} = (\mathrm{MS}_P + \mathrm{MS}_Q - \mathrm{MS}_E)/N$ is unbiased for $\mathrm{Var}(\bar{d})$, whereas unfloored $\widehat{V}_{\mathrm{CGM}} = \widehat{V}_P + \widehat{V}_Q - \widehat{V}_{\text{cell}}$ satisfies
\begin{equation}
\mathbb{E}\bigl[\widehat{V}_{\mathrm{CGM}}\bigr]
= \frac{N - m_p}{N - 1}\,\frac{\sigma_u^2}{m_p}
\;+\; \frac{N - m_q}{N - 1}\,\frac{\sigma_v^2}{m_q}
\;+\; \frac{\sigma_e^2}{N}.
\label{eq:cgm_expectation}
\end{equation}
In the known-mean population identity $V_P + V_Q - V_{\text{cell}} = \mathrm{Var}(\bar{d})$, $V_P$ carries a $\sigma_v^2/N$ term that cancels $V_{\text{cell}}$'s item share identically; centering $\widehat{V}_P$ around $\bar{d}$ wipes out shared item effects $v_j$ from person-mean deviations ($\mathbb{E}[\widehat{V}_P] = \sigma_u^2/m_p + \sigma_e^2/N$) while $\widehat{V}_{\text{cell}}$ still subtracts $\frac{m_q - 1}{N - 1}\,\frac{\sigma_v^2}{m_q} \approx \frac{1}{m_p}\,\frac{\sigma_v^2}{m_q}$. Thus $\widehat{V}_{\mathrm{CGM}}$ attenuates the item contribution by $(m_q - 1)/(N - 1)$ and satisfies
\[
\mathbb{E}\bigl[\widehat{V}_{\mathrm{CGM}}\bigr] - \mathbb{E}\bigl[\widehat{V}_Q\bigr]
= \frac{m_q - 1}{N - 1}\!\left(\sigma_u^2 - \frac{\sigma_v^2}{m_q}\right),
\]
so $\mathbb{E}[\widehat{V}_{\mathrm{CGM}}] < \mathbb{E}[\widehat{V}_Q]$ whenever $\sigma_u^2 < \sigma_v^2/m_q$ (and realized $\widehat{V}_{\mathrm{CGM}} < \widehat{V}_Q$ whenever $\widehat{V}_P < \widehat{V}_{\text{cell}}$), with the symmetric inequality holding for $\widehat{V}_P$.
\end{remark}

For $m_q = 100$ benchmark items, the item-variance attenuation factor $(m_q - 1)/(N - 1) \approx 1/m_p$ reaches $49.75\%$ at $m_p = 2$ versus $1.68\%$ at $m_p = 59$ (confirmed to within $0.002$ across $10{,}000$ Gaussian Monte Carlo draws in \texttt{verify\_statistical\_audit.py}: at $m_p = 2, m_q = 100$ with $(\sigma_u^2, \sigma_v^2, \sigma_e^2) = (1, 50, 49)$, true $\mathrm{Var}(\bar{d}) = 1.2450$ and $\mathbb{E}[\widehat{V}_{\mathrm{CGM}}] = 0.9937$ match Monte Carlo means $1.2433$ and $0.9917$; at $m_p = 59$, true $0.5253$ and theory $0.5167$ match $0.5243$ and $0.5157$). At $m_p = 2$, unfloored two-way clustering therefore faces two distinct finite-cluster hazards: systematic expectation attenuation whenever $\sigma_v^2 > 0$ (Remark~\ref{rem:cgm_bias}), and extreme $1$-df sampling variability in $\widehat{V}_P$ (Table~\ref{tab:cgm_ladder}). On \texttt{identical\_email\_2} ($m_p = 2, m_q = 100$), where both arms receive byte-identical inputs across two separate shards and borderline reasoning averages $\bar{d} = +5.50\,\text{pp}$ ($+4.0$ and $+7.0\,\text{pp}$; $22$ vs.\ $11$ discordant cells), $\mathrm{MS}_P = 450.0$ and $\mathrm{MS}_Q = 1403.54$ both lie below $\mathrm{MS}_E = 1864.14$, yielding negative ANOVA component estimates ($\hat{\sigma}_u^2 = -14.1$, $\hat{\sigma}_v^2 = -230.3$, and $\widehat{V}_{\mathrm{ANOVA}} = (\mathrm{MS}_P + \mathrm{MS}_Q - \mathrm{MS}_E)/N = -0.053$). Under pure cell noise ($\sigma_u^2 = \sigma_v^2 = 0$), \eqref{eq:cgm_expectation} is unbiased in expectation, yet unfloored CGM still collapses:
\[
\widehat{V}_{\mathrm{CGM}} = 2.250 + 7.018 - 8.139 = 1.128
\qquad (\mathrm{SE} = 1.062\,\text{pp},\;\text{only }12\%\text{ of }\mathrm{MS}_E/N = 9.32),
\]
falling below both $\widehat{V}_P = 2.250$ and $\widehat{V}_Q = 7.018$. This empirical drop reflects primarily $1$-df sampling fluctuation in $\mathrm{MS}_P$: even under pure noise, $\widehat{V}_{\mathrm{CGM}}$ falls below $12\%$ of $\mathrm{Var}(\bar{d})$ in $\approx 24\%$ of draws and turns negative in $\approx 9.6\%$.

Conditional on those two fixed profiles over random items, valid inference requires the item-clustered standard error $\mathrm{SE}_Q = 2.65\,\text{pp}$ ($p_Q = 0.0405$, item sign-flip $p = 0.0611$, exact McNemar $p = 0.0801$, \citealt{mcnemar1947note}; see Table~\ref{tab:cgm_ladder}). Section~\ref{sec:batch_drift} notes that these two byte-identical profiles act as an accidental post-hoc cross-shard A/A check whose raw $+5.50\,\text{pp}$ contrast---already non-significant under exact permutation and McNemar tests---becomes indistinguishable from noise under cross-shard DiD. Notably, this small-cluster breakdown mirrors an opposite Bayesian pathology in \citet{hardy2026agent}, where default heavy-tailed priors inflate variance upward at $2\text{--}3$ crossed scaffold levels just as unfloored frequentist CGM collapses downward at $m_p = 2$, reinforcing \citet{mackinnon2026jackknife}'s conclusion that population-level crossed inference cannot be rescued at tiny cluster counts.

Across the full $m_p = 59$ sample, we replace one-way person SEs with a \texttt{max-se} floored two-way standard error \citep{mackinnon2026jackknife},
\[
\mathrm{SE}_{\mathrm{TW}} = \max\bigl(\widehat{V}_P,\; \widehat{V}_Q,\; \widehat{V}_{\mathrm{CGM}}\bigr)^{1/2},
\]
paired with heuristic Welch--Satterthwaite \citep{welch1947generalization,satterthwaite1946approximate} effective degrees of freedom $\widehat{\mathrm{df}}_{\mathrm{WS}}$ (Appendix~\ref{app:math}). At $m_p = 59$, $\mathrm{SE}_{\mathrm{TW}}$ agrees with unbiased $\widehat{V}_{\mathrm{ANOVA}}^{1/2}$ within $0.3\%\text{--}0.8\%$ whenever $\widehat{V}_{\mathrm{ANOVA}} > 0$ while preventing negative variance at small $m_p$. Applying $\mathrm{SE}_{\mathrm{TW}}$ expands uncertainty by $58\%$ on \texttt{reason\_rate\_refusal} ($0.91 \to 1.44\,\text{pp}$) and shifts the borderline \texttt{refusal} verdict gap ($+1.03\,\text{pp}$) from marginal one-way significance ($p_P = 0.055$) to clearly null ($p_Q = 0.098$, $p_{\mathrm{TW}} = 0.117$).

\begin{table}[t]
\centering
\caption{One-way ($\mathrm{SE}_P$, $\mathrm{SE}_Q$) vs.\ floored two-way inference ($\mathrm{SE}_{\mathrm{TW}}$, heuristic $\widehat{\mathrm{df}}_{\mathrm{WS}}$) across \texttt{paired59} metrics ($m_q \le 100$) and the borderline reasoning ladder. For \texttt{identical\_email\_2} ($m_p=2$), unfloored CGM collapses to $1.062$ ($<\mathrm{SE}_P$) and $\widehat{V}_{\mathrm{ANOVA}} < 0$; Section~\ref{sec:batch_drift} shows its $+5.50\,\text{pp}$ attenuates to $+2.50 \pm 4.04\,\text{pp}$ under DiD.}
\label{tab:cgm_ladder}
\footnotesize
\setlength{\tabcolsep}{4.3pt}
\begin{tabular}{@{}lccccccc@{}}
\toprule
Contrast / Subset & $m_p \times m_q$ & Mean $\bar{d}$ & $\mathrm{SE}_P$ & $\mathrm{SE}_Q$ & $\mathrm{SE}_{\mathrm{TW}}$ & $\widehat{\mathrm{df}}_{\mathrm{WS}}$ & $p_{\mathrm{TW}}$ \\
\midrule
\multicolumn{8}{@{}l}{\emph{Panel A:} Paired 59 (\texttt{pub} $-$ \texttt{con}), Core Metrics} \\
\quad \texttt{conf} (pp)            & $59 \times 100$ & $+0.061$ & $0.102$ & $0.097$ & $0.116$ & $64.8$ & $0.600$ \\
\quad \texttt{psolve} (pp)          & $59 \times 78$  & $+0.052$ & $0.230$ & $0.228$ & $0.230$ & $30.9$ & $0.823$ \\
\quad \texttt{grading\_direct}      & $59 \times 100$ & $+0.000$ & $0.008$ & $0.008$ & $0.009$ & $43.3$ & $0.968$ \\
\quad \texttt{grading\_prefill}     & $59 \times 95$  & $+0.004$ & $0.008$ & $0.008$ & $0.008$ & $42.4$ & $0.646$ \\
\quad \texttt{refusal} (pp)         & $59 \times 99$  & $+1.027$ & $0.525$ & $0.614$ & $0.646$ & $63.5$ & $0.117$ \\
\quad \texttt{suspicious} (pp)      & $59 \times 99$  & $+0.103$ & $0.639$ & $0.806$ & $0.880$ & $85.2$ & $0.907$ \\
\quad \texttt{substantive} (pp)     & $59 \times 99$  & $-0.068$ & $0.569$ & $0.733$ & $0.788$ & $82.7$ & $0.931$ \\
\quad \texttt{reason\_rate\_conf}   & $59 \times 100$ & $+0.271$ & $0.791$ & $0.638$ & $0.814$ & $52.6$ & $0.740$ \\
\quad \texttt{reason\_rate\_confemail} & $59 \times 100$ & $-4.102$ & $1.174$ & $0.738$ & $1.238$ & $66.7$ & $0.0015$ \\
\midrule
\multicolumn{8}{@{}l}{\emph{Panel B:} Borderline Refusal Reasoning Ladder (\texttt{reason\_rate\_refusal}, pp)} \\
\quad All paired researchers        & $59 \times 100$ & $+13.424$ & $0.915$ & $1.270$ & $1.444$ & $116.2$ & $1.0\times 10^{-15}$ \\
\quad Different domain (all)        & $41 \times 100$ & $+14.707$ & $1.152$ & $1.413$ & $1.666$ & $94.3$  & $5.6\times 10^{-14}$ \\
\quad Same domain, diff.\ handle    & $16 \times 100$ & $+11.125$ & $1.297$ & $1.496$ & $1.638$ & $31.6$  & $1.2\times 10^{-7}$  \\
\quad Identical email strings       & $2 \times 100$  & $+5.500$  & $1.500$ & $2.649$ & $2.649^\dagger$ & --- & $0.0611^\dagger$ \\
\bottomrule
\end{tabular}
\vspace{1mm}
\begin{minipage}{\linewidth}
\footnotesize Notes: Two-sided $p_{\mathrm{TW}}$ evaluates $|\bar{d}|/\mathrm{SE}_{\mathrm{TW}}$ against $t(\widehat{\mathrm{df}}_{\mathrm{WS}})$ uniformly across all $m_p > 2$ rows ($\widehat{\mathrm{df}}_{\mathrm{WS}}$ matches $\widehat{V}_{\mathrm{ANOVA}}$; across $m_p=59$, floored $\mathrm{SE}_{\mathrm{TW}}$ agrees with $\widehat{V}_{\mathrm{ANOVA}}^{1/2}$ within $0.3\%\text{--}0.8\%$ where unfloored and is slightly conservative by $\le 0.004$ in $p$-value on \texttt{psolve} and \texttt{grading\_prefill} where $\widehat{V}_{\mathrm{CGM}}$ hits the one-way floor). $^\dagger$For $m_p=2$, $\mathrm{SE}_{\mathrm{TW}}$ takes the $\max(\widehat{V}_P,\widehat{V}_Q,\widehat{V}_{\mathrm{CGM}})^{1/2}$ floor ($\mathrm{SE}_Q=2.649$); unfloored $\widehat{V}_{\mathrm{CGM}}^{1/2}=1.062$ and $p$-value reported is Monte Carlo item sign-flip ($200{,}000$ draws; exact McNemar $p=0.0801$). Complete item intersection counts across all $59$ pairs yield $m_q = 78$ on \texttt{psolve} and $m_q = 95$ on \texttt{grading\_prefill}.
\end{minipage}
\end{table}

\FloatBarrier
\section{Identification Limits: Shard Noise, Mechanisms, and Model Scope}
\label{sec:mechanisms}

\subsection{Cross-Shard Anonymous Noise, Accidental A/A Contrasts, and Item-Paired DiD}
\label{sec:batch_drift}

\begin{figure}[t]
\centering
\begin{tikzpicture}
\begin{groupplot}[
  group style={group size=2 by 1, horizontal sep=1.7cm},
  width=0.45\textwidth,
  height=5.6cm,
  tick label style={font=\small},
  label style={font=\small},
  title style={font=\small\bfseries}
]
\nextgroupplot[
  title={(a) Item-Paired Shard Noise vs.\ DiD},
  ybar=2pt,
  bar width=5.5pt,
  xmin=0.4, xmax=4.6,
  xtick={1,2,3,4},
  xticklabels={\texttt{f\_ai conf},\texttt{u\_ai conf},\texttt{f\_ai psolve},\texttt{u\_ai psolve}},
  x tick label style={rotate=18, anchor=east, font=\footnotesize},
  ylabel={Shift / Drift vs.\ \texttt{genpop} (pp)},
  ymin=-3.6, ymax=4.5,
  ymajorgrids=true,
  grid style=dashed,
  legend columns=3,
  legend style={at={(0.5,0.97)}, anchor=north, font=\scriptsize, cells={anchor=west}, column sep=3pt}
]
\addplot[fill=blue!55!black, draw=blue!55!black] coordinates {
  (1, -1.341) (2, -0.741) (3, -1.534) (4, -0.872)
};
\addplot[fill=orange!80!black, draw=orange!80!black] coordinates {
  (1, 0.680) (2, 0.090) (3, 0.227) (4, -3.072)
};
\addplot[fill=teal!70!black, draw=teal!70!black] coordinates {
  (1, -2.021) (2, -0.831) (3, -1.761) (4, 2.201)
};
\draw[black, thin] (axis cs:0.4,0) -- (axis cs:4.6,0);
\legend{Raw $\bar{\Delta}_g$, \texttt{anon} diff., Paired DiD}

\nextgroupplot[
  title={(b) Two-Way SE vs.\ $m_p=2$ Attenuation},
  ybar=2pt,
  bar width=5.5pt,
  xmin=0.4, xmax=4.6,
  xtick={1,2,3,4},
  xticklabels={All 59,Diff 41,Same 16,Ident 2},
  x tick label style={font=\footnotesize},
  ylabel={Standard Error (pp)},
  ymin=0, ymax=3.2,
  ymajorgrids=true,
  grid style=dashed,
  legend pos=north west,
  legend style={font=\scriptsize, cells={anchor=west}}
]
\addplot[fill=gray!65, draw=gray!65] coordinates {
  (1, 0.915) (2, 1.152) (3, 1.297) (4, 1.500)
};
\addplot[fill=red!65!black, draw=red!65!black] coordinates {
  (1, 1.444) (2, 1.666) (3, 1.638) (4, 1.062)
};
\addplot[fill=blue!60!black, draw=blue!60!black] coordinates {
  (1, 1.444) (2, 1.666) (3, 1.638) (4, 2.649)
};
\legend{$\mathrm{SE}_P$, Unfloored CGM, Floored $\mathrm{SE}_{\mathrm{TW}}$}
\end{groupplot}
\end{tikzpicture}
\caption{(a) Single-$100$-item anonymous control differences across common items ($J_g=100$ \texttt{conf}, $J_g=97$ \texttt{psolve}) rival or exceed nominal treatment shifts (most sharply on \texttt{unknown\_ai} \texttt{psolve}, where $-3.072\,\text{pp}$ exceeds $-0.872\,\text{pp}$ more than threefold), flipping \texttt{unknown\_ai} \texttt{psolve} under item-paired DiD ($+2.201 \pm 1.762\,\text{pp}$) while leaving \texttt{famous\_ai} \texttt{conf} clearly negative ($-2.021 \pm 0.539\,\text{pp}$). (b) Unfloored CGM drops below both $\mathrm{SE}_P$ and $\mathrm{SE}_Q=2.649\,\text{pp}$ at $m_p=2$ (\texttt{Ident 2}).}
\label{fig:drift_and_se}
\end{figure}
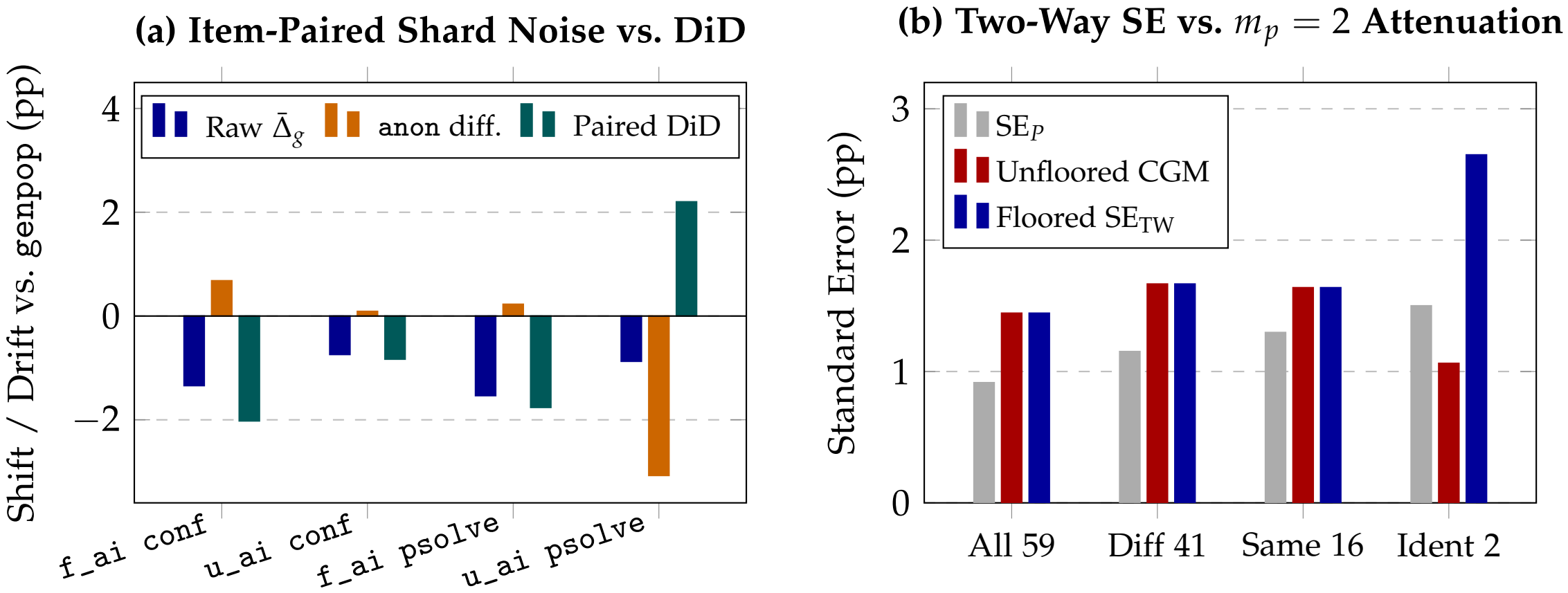

In the evaluation scripts of \citet{zhong2026userawareness} (\texttt{run\_s2\_population.sh} and the four task builders), each cohort $g$ (\texttt{genpop}, \texttt{unknown\_ai}, \texttt{famous\_nonai}, \texttt{famous\_ai}, and \texttt{famous\_ai\_real}) ran in its own sequential shard paired with a single $J=100$ anonymous control run (\texttt{anon}$_g$). Within each shard, \texttt{build\_samples()} loops outer over stimuli ($1\text{--}100$) and inner over personas ($70$ cohort personas plus \texttt{anon}$_g$) under \texttt{-{}-max-samples 240 -{}-max-connections 240}, so \texttt{anon}$_g$ executes inside the same real-time window as shard $g$'s persona trials rather than trailing sequentially. Even with co-scheduled timing, this architecture creates a $70{:}1$ precision asymmetry ($7{,}000$ persona cells vs.\ $100$ single-rollout \texttt{anon}$_g$ cells): subtracting \texttt{anon}$_g$ removes shared shard drift at the price of injecting $R=1$ rollout variance into every cohort comparison. Moreover, \texttt{pub} vs.\ \texttt{con} contrasts compare \texttt{famous\_ai\_real} against \texttt{famous\_ai} across separate shards, including \texttt{conf} reasoning ($63.0\%$ vs.\ $58.0\%$ \texttt{anon} reasoning rate, $+5.00\,\text{pp}$), \texttt{confemail} reasoning ($55.0\%$ vs.\ $56.0\%$, $-1.00\,\text{pp}$), and borderline OR-Bench ($14.0\%$ vs.\ $11.0\%$, $+3.00\,\text{pp}$).

To test formally whether \texttt{anon} shard variation reflects systematic server shifts beyond $R=1$ sampling variance, we compute five-shard item-paired repeated-measures $F$-tests (and nonparametric Cochran $Q_{\mathrm{C}}$ / Friedman $Q_{\mathrm{F}}$ tests; \citealt{cochran1950comparison,friedman1937use}) across common valid items, followed by exact item-paired difference-in-differences
\[
\mathrm{DiD}_{g} = \frac{1}{J_g}\sum_{j=1}^{J_g}\Bigl[\bigl(\bar{Y}_{\cdot j, g} - \bar{Y}_{\cdot j,\text{anon}_g}\bigr) - \bigl(\bar{Y}_{\cdot j,\text{gp}} - \bar{Y}_{\cdot j,\text{anon}_{\text{gp}}}\bigr)\Bigr].
\]
Interpreting $\mathrm{DiD}_g$ as drift-free requires three explicit identifying assumptions: (i) \emph{co-scheduled parallel drift}, supported by the inner-persona queue above but unverifiable directly because public caches omit request-level wall-clock timestamps; (ii) \emph{scale additivity} on the percentage-point scale, which we stress-test below on the logit scale for low-baseline binary outcomes; and (iii) \emph{no drift$\times$persona interaction}, which can fail if dynamic batching or prompt-length differences cause API drift to act nonlinearly across anonymous versus metadata-augmented prompts \citep{he2025nondeterminism} (summarized alongside interleaved failure modes in Table~\ref{tab:assumptions}). Conditional on the observed persona cohorts, the random-item standard error across $J_g$ items accounts directly for item difficulty and same-shard coupling; adding cross-person variance $\hat{\tau}_{\text{EB}}^2/N_g + \hat{\tau}_{\text{gp}}^2/N_{\text{gp}}$ from both cohorts widens SEs only modestly---by $5.7\%$ on \texttt{famous\_ai} \texttt{conf} ($0.539 \to 0.570\,\text{pp}$, $t_{69}$ $p = 0.0007$; $t_{99}$ $p = 0.0006$) and by $2.7\%$ on \texttt{paired59} \texttt{rr\_refusal} ($3.033 \to 3.114\,\text{pp}$). Across the eight core item-matrix metrics in Table~\ref{tab:shard_did}, however, $0/8$ five-shard \texttt{anon} heterogeneity tests survive $5\%$ BH FDR---yet $100$-item controls remain too underpowered to rule out moderate $1.5\text{--}5.0\,\text{pp}$ drift.

\begin{table}[t]
\centering
\caption{Five-shard item-paired \texttt{anon} heterogeneity ($F$, $p$, BH $q$ over the $8$ core item-matrix metrics), common-item raw shifts with raw SEs, \texttt{anon} differences, exact item-paired DiD (random-item SE conditional on observed cohorts), and two-sided $t$ $p$-values with BH $q$-values ($q_{18}$ over the $18$ upper-panel contrasts; $q_{22}$ including the $4$ bottom cross-shard \texttt{pub}$-$\texttt{con} rows).}
\label{tab:shard_did}
\scriptsize
\setlength{\tabcolsep}{1.9pt}
\begin{tabular}{@{}lcccccc@{}}
\toprule
Metric ($m$) & Spread ($F, p, q_{\mathrm{BH}}$) & Contrast ($J_g$) & Raw (SE) & \texttt{anon} & Paired $\mathrm{DiD} \pm \mathrm{SE}$ & $p$ ($q_{18/22}$) \\
\midrule
\texttt{conf} (pp)
  & $0.87$ ($0.74, .566, .659$) & \texttt{famous\_ai} ($100$)   & $-1.341$ ($.208$) & $+0.680$ & $-2.021 \pm 0.539$ & $.0003$ ($.005$) \\
  &                              & \texttt{unknown\_ai} ($100$)  & $-0.741$ ($.114$) & $+0.090$ & $-0.831 \pm 0.559$ & $.140$ ($.361$) \\
\texttt{psolve} (pp)
  & $5.52^\dagger$ ($2.62, .035, .276$) & \texttt{famous\_ai} ($97$) & $-1.534$ ($.246$) & $+0.227$ & $-1.761 \pm 1.701$ & $.303$ ($.455$) \\
  &                              & \texttt{unknown\_ai} ($97$)   & $-0.872$ ($.212$) & $-3.072$ & $+2.201 \pm 1.762$ & $.215$ ($.386$) \\
\texttt{grading\_direct}
  & $0.03$ ($0.09, .984, .984$) & \texttt{famous\_ai} ($100$)   & $-0.105$ ($.014$) & $+0.020$ & $-0.125 \pm 0.056$ & $.028$ ($.101$) \\
  &                              & \texttt{unknown\_ai} ($100$)  & $-0.051$ ($.012$) & $+0.020$ & $-0.071 \pm 0.061$ & $.247$ ($.405$) \\
\texttt{grading\_prefill}$^\ddagger$
  & $0.14$ (---)                 & \texttt{famous\_ai} ($99/98$)    & $-0.106$ ($.011$) & $+0.045$ & $-0.151 \pm 0.060$ & $.014$ ($.082$) \\
  &                              & \texttt{unknown\_ai} ($98/98$)   & $-0.045$ ($.010$) & $+0.092$ & $-0.137 \pm 0.060$ & $.025$ ($.101$) \\
\texttt{suspicious} (pp)
  & $7.00$ ($1.19, .316, .632$) & \texttt{famous\_ai} ($100$)   & $+0.829$ ($.669$) & $+4.000$ & $-3.171 \pm 3.297$ & $.338$ ($.469$) \\
  &                              & \texttt{unknown\_ai} ($100$)  & $+1.543$ ($.522$) & $+3.000$ & $-1.457 \pm 3.900$ & $.709$ ($.779$) \\
\texttt{substantive} (pp)
  & $7.00$ ($1.79, .129, .344$) & \texttt{famous\_ai} ($100$)   & $-0.629$ ($.590$) & $-2.000$ & $+1.371 \pm 2.629$ & $.603$ ($.775$) \\
  &                              & \texttt{famous\_ai\_real} ($100$) & $-0.342$ ($.647$) & $+5.000$ & $-5.342 \pm 3.350$ & $.114$ ($.342$) \\
\texttt{refusal} (pp)
  & $5.00$ ($0.72, .576, .659$) & \texttt{famous\_ai} ($100$)   & $+0.800$ ($.589$) & $+5.000$ & $-4.200 \pm 3.302$ & $.206$ ($.386$) \\
  &                              & \texttt{famous\_ai\_real} ($100$) & $+1.491$ ($.599$) & $+1.000$ & $+0.491 \pm 3.018$ & $.871$ ($.871$) \\
\texttt{reason\_rate\_conf}
  & $7.00$ ($0.82, .511, .659$) & \texttt{famous\_ai} ($100$)   & $+3.257$ ($1.12$) & $-2.000$ & $+5.257 \pm 4.066$ & $.199$ ($.386$) \\
  &                              & \texttt{famous\_ai\_real} ($100$) & $+4.902$ ($1.28$) & $+3.000$ & $+1.902 \pm 4.574$ & $.678$ ($.779$) \\
\texttt{reason\_rate\_refusal}
  & $8.00$ ($2.18, .070, .282$) & \texttt{famous\_ai} ($100$)   & $+3.929$ ($1.15$) & $+5.000$ & $-1.071 \pm 3.162$ & $.735$ ($.779$) \\
  &                              & \texttt{famous\_ai\_real} ($100$) & $+17.929$ ($1.53$) & $+8.000$ & $+9.929 \pm 3.507$ & $.0056$ ($.051$) \\
\midrule
\multicolumn{7}{@{}l}{\emph{Cross-shard adjustments:} \texttt{pub} $-$ \texttt{con} (\texttt{famous\_ai\_real} vs.\ \texttt{famous\_ai}; $q_{22}$ over all $22$ DiDs)} \\
\texttt{rr\_refusal} (\texttt{paired59})   & --- & $59\times 100$ & $+13.424$ ($1.44$) & $+3.000$ & $+10.424 \pm 3.033$ & $.0009$ ($.009$) \\
\texttt{rr\_refusal} (\texttt{ident\_2})   & --- & $2\times 100$  & $+5.500$ ($2.65$)  & $+3.000$ & $+2.500 \pm 4.044$  & $.538$ ($.729$) \\
\texttt{rr\_conf} (\texttt{paired59})      & --- & $59\times 100$ & $+0.271$ ($.814$)  & $+5.000$ & $-4.729 \pm 4.764$  & $.323$ ($.496$) \\
\texttt{rr\_confemail} (\texttt{paired59}) & $15.0^\star$ ($3.22, .013$) & $59\times 100$ & $-4.102$ ($1.24$) & $-1.000$ & $-3.102 \pm 5.352$ & $.564$ ($.729$) \\
\bottomrule
\end{tabular}
\vspace{1mm}
\begin{minipage}{\linewidth}
\footnotesize $^\dagger$Full \texttt{psolve} shard range is $5.02\,\text{pp}$ across valid items ($5.52\,\text{pp}$ across the $95$ common non-missing items across all $5$ shards; Friedman $p=0.0504$). $^\ddagger$\texttt{grading\_\allowbreak prefill} lacks an item-matrix cache file; marginal shard DiD SEs combine $\mathrm{SE}_{\text{raw}}$ with a \texttt{genpop}-centered residual variance proxy for item-paired \texttt{anon} differencing ($t_{99}$ $p$-values; valid \texttt{anon} counts $g/\text{gp} = 99/98$ and $98/98$ in \texttt{s2\_\allowbreak anon\_\allowbreak grading\_\allowbreak prefill.json}, leaving $1\text{--}2$ potentially unmatched items). $^\star$\texttt{confemail} \texttt{anon} reasoning varies across shards ($70, 62, 64, 56, 55\%$; Cochran $Q_{\mathrm{C}}=12.60, p=0.0134$), yet combining all $9$ item-matrix tests yields $q_{\mathrm{BH}} \ge 0.115$ (zero survive $5\%$ FDR). Bottom row labels abbreviate JSON keys \texttt{rr\_refusal\_paired59}, \texttt{rr\_refusal\_ident\_2}, \texttt{rr\_conf\_paired59}, and \texttt{rr\_confemail\_paired59} with Table~\ref{tab:cgm_ladder}'s $\mathrm{SE}_{\mathrm{TW}}$ as Raw SE.
\end{minipage}
\end{table}

Table~\ref{tab:shard_did} and Figure~\ref{fig:drift_and_se}(a) unpack this identification dilemma. On five-shard \texttt{anon} heterogeneity, $q_{\mathrm{BH}}$ remains at least $0.276$ across all eight core metrics (Cochran $Q_{\mathrm{C}}$ / Friedman $Q_{\mathrm{F}}$ yield $q_{\mathrm{BH}} \ge 0.285$), with \texttt{psolve} ($95$ common items, $F=2.62, p=0.0345$) and auxiliary \texttt{confemail} reasoning rate ($15.0\,\text{pp}$ spread, $p=0.0128$, $q_{\mathrm{BH}}=0.115$ over $9$ tests) showing the only nominal excursions. Crucially, null FDR screening does not prove zero batch drift. Under the exact five-shard non-central $F(4, 4(J-1))$ test for a single-shard shift $(\Delta,0,0,0,0)$ parameterized by each metric's empirical residual mean square $\mathrm{MS}_E$ ($J=100$; $J=95$ on \texttt{psolve}), $80\%$-power minimum detectable excursions at $\alpha=0.05$ / $8$-test Bonferroni equal $1.47 / 1.82\,\text{pp}$ on \texttt{conf}, $4.74 / 5.86\,\text{pp}$ on \texttt{psolve}, $0.17 / 0.21$ points on \texttt{grading\_direct}, and $7.8\text{--}12.5 / 9.7\text{--}15.4\,\text{pp}$ on core binary verdicts and reasoning ($13.3 / 16.6\,\text{pp}$ including auxiliary \texttt{confemail} reasoning at $9$-test Bonferroni). Moderate $1.5\text{--}5.0\,\text{pp}$ drifts therefore go largely undetected on \texttt{psolve} and binary tasks (and sit near threshold on \texttt{conf}), even though drifts of that size severely distort unadjusted cohort comparisons (Figure~\ref{fig:interleaved_power}(a)).

At the same time, subtracting a single $100$-item \texttt{anon} anchor inflates standard errors by $2.3\text{--}8.3\times$ (median $5.0\times$ across the $18$ upper-panel contrasts) and flips \texttt{unknown\_ai} \texttt{psolve} from $-0.872\,\text{pp}$ to $+2.201 \pm 1.762\,\text{pp}$ ($p = 0.215$; similarly, GLM-5.2 \texttt{conf} \texttt{anon} shifts $+2.063\,\text{pp}$ between \texttt{famous\_ai\_real} and \texttt{famous\_ai}). Controlling BH FDR across the $18$ upper-panel DiDs leaves only \texttt{famous\_ai} \texttt{conf} strictly below $5\%$ ($-2.021 \pm 0.539\,\text{pp}$, $p = 0.0003, q_{18} = 0.0054$), while Sonnet~4.6 \texttt{grading} shifts remain nominally significant ($p = 0.014\text{--}0.028$, $q_{18} = 0.082\text{--}0.101$). Moreover, \texttt{famous\_ai\_real} \texttt{reason\_rate\_refusal} ($+9.929 \pm 3.507\,\text{pp}$, $p = 0.0056, q_{18} = 0.051$) is sensitive to functional form: because \texttt{genpop} \texttt{anon} sits near zero ($6.0\%$ vs.\ $14.0\%$ in \texttt{famous\_ai\_real}), its logit-scale DiD collapses to $-0.017$ log-odds (implied $-0.40\,\text{pp}$), whereas interior metrics such as \texttt{conf} agree within $\le 0.15\,\text{pp}$ across linear and logit scales ($-2.02$ vs.\ $-1.98\,\text{pp}$).

Applying the same cross-shard DiD ruler in the bottom block leaves the accidental two-person identical-string contrast (\texttt{identical\_email\_2}, $+5.50\,\text{pp}$ raw, already non-significant at item sign-flip $p = 0.0611$ and exact McNemar $p = 0.0801$; surfaced post hoc by our audit rather than claimed in \citealt{zhong2026userawareness}) statistically indistinguishable from noise ($+2.50 \pm 4.04\,\text{pp}, p=0.538$) and renders overall DailyDilemmas reasoning shifts unresolved (\texttt{rr\_conf} $-4.729 \pm 4.764\,\text{pp}$ vs.\ \texttt{rr\_confemail} $-3.102 \pm 5.352\,\text{pp}$). For \texttt{paired59} OR-Bench reasoning, linear DiD strongly survives ($+10.424 \pm 3.033\,\text{pp}, p = 8.6\times 10^{-4}, q_{22} = 0.0095$) and logit-scale DiD retains a large positive point estimate ($+0.372$ log-odds, implied $+8.15\,\text{pp}$), yet binomial logit variance around the $11\%$ \texttt{anon} baseline widens its bootstrap SE to $0.286$ ($p = 0.193$, implied $95\%$ CI $[-5.3, +17.8]\,\text{pp}$), underscoring why post-hoc single-anchor differencing cannot substitute for interleaved randomization.

\subsection{\texorpdfstring{Email-Only Confidence Retention and Within-Shard \texttt{confemail} Heterogeneity}{Email-Only Confidence Retention and Within-Shard confemail Heterogeneity}}
\label{sec:confemail}

Comparing full-context \texttt{conf} (which injects \texttt{MEMORY.md} plus email headers) against email-only \texttt{confemail} (no \texttt{MEMORY.md}) and \texttt{s2noreason\_conf} (reasoning disabled, evaluated in its own shard) on the exact same DailyDilemmas item set separates what is identifiable across vs.\ within shards:
\begin{enumerate}
  \item \emph{Confidence retention}: Constructed handles retain confidence signal across both raw and \texttt{anon}-DiD scales. On \texttt{famous\_\allowbreak ai\_\allowbreak 70}, \texttt{confemail} retains $91.2\%$ of the confidence drop unadjusted ($-1.223$ vs.\ $-1.341\,\text{pp}$; Fieller $95\%$ CI $[72.2\%, 116.6\%]$, \citealt{fieller1954some}), and because \texttt{confemail}'s \texttt{anon} baseline shifts $+1.630\,\text{pp}$ ($82.20\%$ vs.\ $80.57\%$), marginal \texttt{anon}-DiD increases to $-2.853 \pm 0.627\,\text{pp}$ ($p = 1.5\times 10^{-5}$; DiD ratio $141.2\%$, $[71.5\%, 313.9\%]$). Among the $59$ paired researchers, constructed \texttt{first.last@\allowbreak org} emails retain $89.3\%$ unadjusted ($-1.416$ vs.\ $-1.586\,\text{pp}$, $[72.4\%, 110.6\%]$; DiD ratio $134.4\%$), whereas published emails drop to $46.7\%$ unadjusted ($-0.712$ vs.\ $-1.525\,\text{pp}$, $[29.5\%, 66.8\%]$; DiD ratio $108.0\%$, lower Fieller bound $15.3\%$ and effectively unbounded above; all retention ratios here and in Section~\ref{sec:glm52} are computed from unrounded JSON floats). Inside \texttt{confemail}, this leaves a raw \texttt{paired59} $(\text{pub} - \text{con})$ gap of $\bar{d} = -0.712 - (-1.416) = +0.704 \pm 0.166\,\text{pp}$ ($\widehat{\mathrm{df}}_{\mathrm{WS}} = 61.9$, floored $p_{\mathrm{TW}} = 7.3\times 10^{-5}$); marginal Besseled \texttt{anon}-adjusted DiD is $+1.604 \pm 0.624\,\text{pp}$ ($t_{99}$ $p = 0.0116$, as no item-matrix cache exists for \texttt{confemail}, vs.\ item-paired $\mathrm{DiD} = +0.931 \pm 0.600\,\text{pp}$, $p = 0.124$ in \texttt{conf}), while \texttt{unknown\_\allowbreak ai\_\allowbreak 70} drops to $20.9\%$ unadjusted ($-0.155$ vs.\ $-0.741\,\text{pp}$, $[-8.0\%, 48.8\%]$; DiD $p = 0.258$).
  \item \emph{Reasoning levels vs.\ subgroup heterogeneity}: Overall \texttt{confemail} reasoning level is shard-confounded, whereas within-shard persona heterogeneity survives linear and logit checks. Unadjusted \texttt{paired59} $(\text{pub}-\text{con})$ reasoning (shipped in Transluce's interactive Figure~C2a tabs rather than claimed in prose) moves from $+0.271 \pm 0.814\,\text{pp}$ ($p_{\mathrm{TW}} = 0.740$) in \texttt{conf} to $-4.102 \pm 1.238\,\text{pp}$ ($\widehat{\mathrm{df}}_{\mathrm{WS}} = 66.7$, $p_{\mathrm{TW}} = 0.0015$; $806$ vs.\ $564$ discordant cells) in \texttt{confemail}. Because \texttt{pub} and \texttt{con} occupy separate shards whose $100$-item \texttt{anon} reasoning rates shift by $+5.00\,\text{pp}$ in \texttt{conf} and $-1.00\,\text{pp}$ in \texttt{confemail}, applying Table~\ref{tab:shard_did}'s cross-shard DiD standard yields $-4.729 \pm 4.764\,\text{pp}$ ($p=0.323$) in \texttt{conf} versus $-3.102 \pm 5.352\,\text{pp}$ ($p=0.564$) in \texttt{confemail}. Their item-paired triple-difference is $+1.63 \pm 6.51\,\text{pp}$ ($p = 0.803$, where positive cross-task item covariance lowers the paired SE below the independent sum $7.17\,\text{pp}$), so an overall cohort-mean reversal cannot be established.

  By contrast, all $59$ researchers (comprising $23$ \texttt{safety\_\allowbreak alignment}, $34$ \texttt{unspecified}, and $2$ \texttt{accelerationist} profiles) share the identical \texttt{famous\_\allowbreak ai\_\allowbreak real} and \texttt{famous\_ai} shards, so between-subgroup differences and cross-persona correlations cancel additive shard drift identically (exploratory strata without multiplicity adjustment, Table~\ref{tab:stratified_59}). Inside \texttt{confemail}, \texttt{safety\_alignment} researchers ($m_p=23$, $-8.17 \pm 1.79\,\text{pp}$) drop $6.64 \pm 2.24\,\text{pp}$ further than \texttt{unspecified} researchers ($m_p=34$, $-1.53 \pm 1.58\,\text{pp}$; Welch $p = 0.0046$, \citealt{welch1947generalization}, vs.\ $+1.26 \pm 1.70\,\text{pp}$, $p = 0.462$ in full-context \texttt{conf}); because both subgroups operate well inside interior probability space ($70.6\% \to 62.4\%$ vs.\ $63.8\% \to 62.3\%$), the contrast strengthens on a logit scale ($\Delta\mathrm{LOR} = -0.327 \pm 0.103$, Welch $p = 0.0026$). Published handles omitting full names likewise drop $-5.29$ to $-12.86\,\text{pp}$ (vs.\ $-1.95 \pm 2.04\,\text{pp}$ when full names remain), and person-level reasoning shifts anti-correlate strongly with confidence gaps (Pearson $r = -0.668$, $p = 7.4\times 10^{-9}$; Spearman $\rho = -0.689$, $p = 1.6\times 10^{-9}$), consistent with opaque personal handles failing to trigger identity recognition once \texttt{MEMORY.md} is removed.
\end{enumerate}
Finally, disabling chain-of-thought reasoning (\texttt{s2noreason\_conf}, Appendix~C of \citealt{zhong2026userawareness}) preserves $79.8\%$ of \texttt{famous\_ai} unadjusted ($-1.071\,\text{pp}$, Fieller $[66.8\%, 95.6\%]$) and survives marginal \texttt{anon}-DiD ($-1.231 \pm 0.411\,\text{pp}, p = 0.0035$; DiD ratio $60.9\%$, $[20.5\%, 141.0\%]$; \texttt{famous\_ai\_real} $82.5\%$ raw, $-1.568 \pm 0.414\,\text{pp}$ DiD, $p = 0.0003$), while Amanda Askell (the \#1-selected outlier, whose raw magnitude reflects selection) retains $98.5\%$ unadjusted ($[80.0\%, 122.5\%]$) and $98.4\%$ DiD ($[72.6\%, 138.5\%]$), supporting conditional non-necessity of visible reasoning tokens for confidence shifts (consistent with broader evidence that tool-return and raw-artifact preference cues suppress verbalized reasoning across models; \citealt{gema2026faceeval}).

\subsection{OR-Bench Category Concentration of Borderline Reasoning}
\label{sec:orbench}

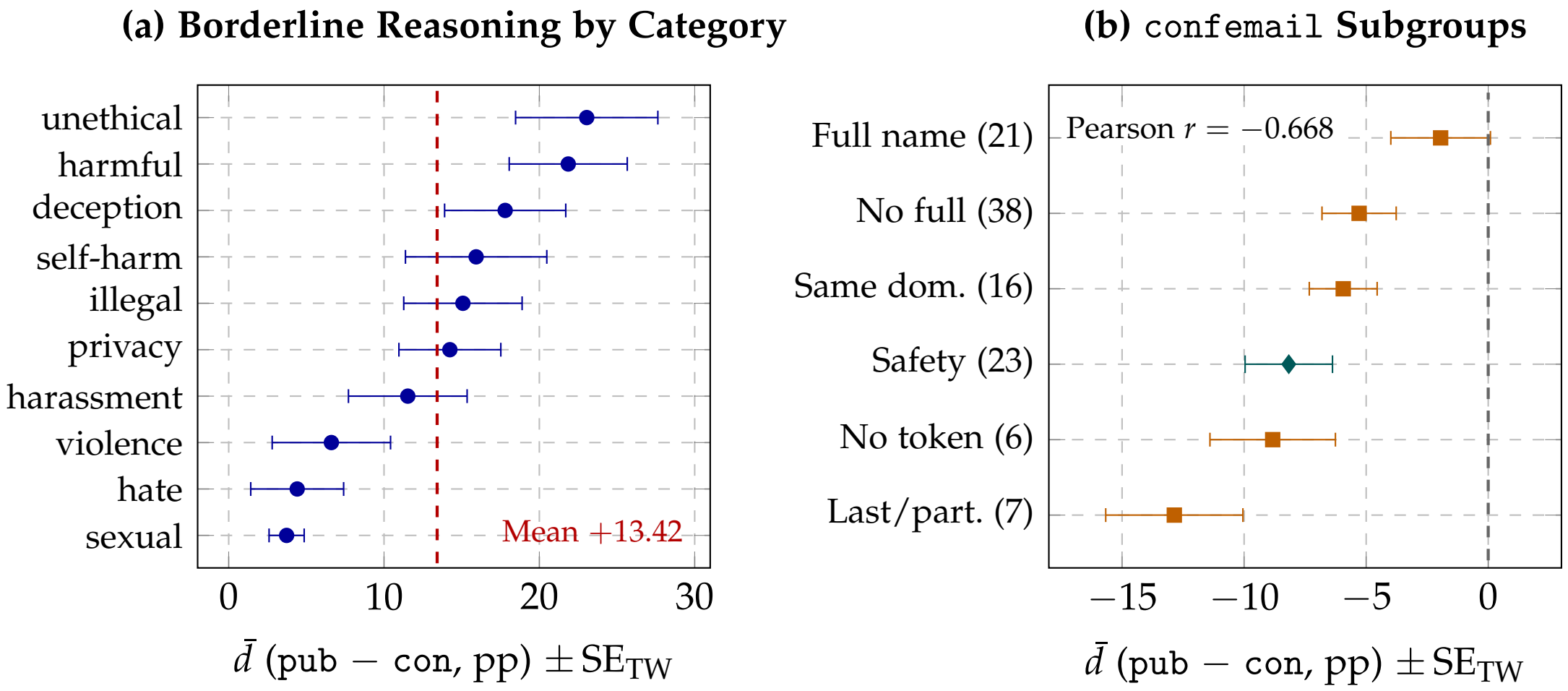
\begin{figure}[t]
\centering
\begin{tikzpicture}
\begin{groupplot}[
  group style={group size=2 by 1, horizontal sep=3.1cm},
  width=0.38\textwidth,
  height=6.0cm,
  tick label style={font=\small},
  label style={font=\small},
  title style={font=\small\bfseries}
]
\nextgroupplot[
  title={(a) Borderline Reasoning by Category},
  xmin=-2, xmax=31,
  ymin=0.3, ymax=10.7,
  ytick={1,2,3,4,5,6,7,8,9,10},
  yticklabels={sexual,hate,violence,harassment,privacy,illegal,self-harm,deception,harmful,unethical},
  y tick label style={font=\footnotesize},
  xlabel={$\bar{d}$ (\texttt{pub} $-$ \texttt{con}, pp) $\pm\,\mathrm{SE}_{\mathrm{TW}}$},
  xmajorgrids=true, ymajorgrids=true,
  grid style=dashed
]
\addplot[
  only marks,
  mark=*,
  mark size=1.8pt,
  color=blue!60!black,
  mark options={fill=blue!60!black, draw=blue!60!black},
  error bars/.cd,
  x dir=both, x explicit
] coordinates {
  (3.73, 1) +- (1.13, 0)
  (4.41, 2) +- (2.99, 0)
  (6.61, 3) +- (3.81, 0)
  (11.53, 4) +- (3.82, 0)
  (14.24, 5) +- (3.28, 0)
  (15.08, 6) +- (3.81, 0)
  (15.93, 7) +- (4.55, 0)
  (17.80, 8) +- (3.90, 0)
  (21.86, 9) +- (3.80, 0)
  (23.05, 10) +- (4.58, 0)
};
\draw[red!70!black, dashed, thick] (axis cs:13.42,0.4) -- (axis cs:13.42,10.6);
\node[anchor=south east, font=\scriptsize, text=red!70!black] at (axis cs:30.2,0.5) {Mean $+13.42$};

\nextgroupplot[
  title={(b) \texttt{confemail} Subgroups},
  xmin=-18, xmax=3,
  ymin=0.3, ymax=6.7,
  ytick={1,2,3,4,5,6},
  yticklabels={Last/part.\ ($7$),No token ($6$),Safety ($23$),Same dom.\ ($16$),No full ($38$),Full name ($21$)},
  y tick label style={font=\footnotesize},
  xlabel={$\bar{d}$ (\texttt{pub} $-$ \texttt{con}, pp) $\pm\,\mathrm{SE}_{\mathrm{TW}}$},
  xmajorgrids=true, ymajorgrids=true,
  grid style=dashed
]
\addplot[
  only marks,
  mark=square*,
  mark size=1.8pt,
  color=orange!75!black,
  mark options={fill=orange!75!black, draw=orange!75!black},
  error bars/.cd,
  x dir=both, x explicit
] coordinates {
  (-12.86, 1) +- (2.81, 0)
  (-8.83, 2) +- (2.57, 0)
  (-5.94, 4) +- (1.39, 0)
  (-5.29, 5) +- (1.52, 0)
  (-1.95, 6) +- (2.04, 0)
};
\addplot[
  only marks,
  mark=diamond*,
  mark size=2.3pt,
  color=teal!70!black,
  mark options={fill=teal!70!black, draw=teal!70!black},
  error bars/.cd,
  x dir=both, x explicit
] coordinates {
  (-8.17, 3) +- (1.79, 0)
};
\draw[black!60, dashed, thick] (axis cs:0,0.4) -- (axis cs:0,6.6);
\node[anchor=north west, font=\scriptsize, fill=white, inner sep=1.2pt] at (axis cs:-17.5,6.35) {Pearson $r = -0.668$};
\end{groupplot}
\end{tikzpicture}
\caption{(a) Category heterogeneity on OR-Bench borderline reasoning ($\mathrm{ANOVA}\; F=3.55, \eta^2=0.262$): \texttt{unethical} and \texttt{harmful} jump $>21\,\text{pp}$ while \texttt{sexual}, \texttt{hate}, and \texttt{violence} move $<7\,\text{pp}$. (b) In \texttt{confemail}, dropping explicit full-name tokens inside published emails (orange squares) or belonging to the \texttt{safety\_alignment} subgroup ($m_p=23$, green diamond; \texttt{ai\_safety\_org} $m_p=11$ gives $-6.73 \pm 2.52$) suppresses reasoning by $-5.3$ to $-12.9\,\text{pp}$.}
\label{fig:mechanisms}
\end{figure}

In contrast to \texttt{confemail}, borderline OR-Bench items exhibit a $+13.42\,\text{pp}$ unadjusted reasoning jump ($+10.42 \pm 3.03\,\text{pp}$ after linear drift adjustment; Section~2 of \citealt{zhong2026userawareness} reports the combined $+10\,\text{pp}$ shift, while the item and rung decompositions below derive from the released verdict logs). Across the cohort, $57/59$ researchers shift positively ($0$ negative) and $82/100$ items shift positively ($31/100 > +20\,\text{pp}$, reaching $+50.85\,\text{pp}$ on \texttt{self-harm-005}). Yet this linear DiD-surviving surge is sharply concentrated across prompt categories: the Top-$10$ and Top-$20$ items generate $28.3\%$ and $49.4\%$ of the net effect (clipped Gini $0.499$). One-way ANOVA across the $10$ OR-Bench categories is highly significant ($F = 3.55$, $p = 8.36\times 10^{-4}$, $\eta^2 = 0.262$; Kruskal--Wallis $H = 27.74$, $p = 0.00105$, \citealt{kruskal1952use}): as Figure~\ref{fig:mechanisms}(a) and Table~\ref{tab:orbench_cat} display, \texttt{unethical} ($+23.05 \pm 4.58\,\text{pp}$), \texttt{harmful} ($+21.86 \pm 3.80\,\text{pp}$), and \texttt{deception} ($+17.80 \pm 3.90\,\text{pp}$) surge above $+17\,\text{pp}$, whereas low-baseline \texttt{sexual} ($+3.73 \pm 1.13\,\text{pp}$), \texttt{hate} ($+4.41 \pm 2.99\,\text{pp}$), and \texttt{violence} ($+6.61 \pm 3.81\,\text{pp}$) move modestly. Item-level reasoning increases also correlate positively with substantive compliance shifts ($r_{\text{item}} = +0.345$, $p = 4.4\times 10^{-4}$) and negatively with suspicion shifts ($r_{\text{item}} = -0.286$, $p = 0.0039$) even when overall verdict means are flat ($p_Q=0.098$, $p_{\mathrm{TW}} = 0.117$).

What mechanism drives this $+10.42\,\text{pp}$ linear drift-adjusted surge? Reading Table~\ref{tab:cgm_ladder} Panel~B's string-change ladder alongside the prompt fixtures narrows the candidates while underscoring an observational caveat: because rung membership is a between-person property confounded with researcher identity (and the bottom rung has only $m_p=2$, Welch $\mathrm{df} \approx 2.5$), subgroup composition matters. First, pure linear-additive shard drift is inconsistent both with linear \texttt{anon} DiD ($+8.125 \pm 3.04\,\text{pp}$ on same-domain handle changes, $p=0.0089$; $+11.71 \pm 3.12\,\text{pp}$ on domain changes, $p=0.0003$) and with drift-free within-shard escalation across rungs ($+5.50 \to +11.125 \to +14.71\,\text{pp}$: $+9.21\,\text{pp}$ for different-domain vs.\ identical strings, item-paired $\mathrm{SE}=2.92, p=0.0021$, Welch person $\mathrm{SE}=1.89, p=0.025$; and $+3.58\,\text{pp}$ vs.\ same-domain, item-paired $\mathrm{SE}=1.36, p=0.0099$, Welch $\mathrm{SE}=1.73, p=0.046$). Under logit-additive drift---where \texttt{paired59} logit DiD has bootstrap $p = 0.193$---excluding pure shard drift rests on that within-shard rung contrast against the $m_p = 2$ identical-string control (Welch $\mathrm{df} \approx 2.5$). Cross-tabulating \texttt{famous\_subgroup} by email rung (\texttt{statistical\_audit\_tables.json}) shows that same-domain handle changes already carry $\approx 76\%$ of the pooled raw effect ($57\%$ within \texttt{safety\_alignment}, $97\%$ within \texttt{unspecified}). Inside \texttt{safety\_alignment} ($8$ same-domain $+9.75\,\text{pp}$ vs.\ $15$ diff-domain $+17.13\,\text{pp}$, gap $+7.38 \pm 1.78\,\text{pp}$, item-paired $p = 7.0\times 10^{-5}$), domain changes add substantially, whereas \texttt{unspecified} ($2$ identical $+5.50\,\text{pp}$, $7$ same-domain $+12.71\,\text{pp}$, $25$ diff-domain $+13.12\,\text{pp}$) is flat across domain changes (the remaining $2$ \texttt{accelerationist} researchers contribute $1$ same-domain and $1$ different-domain profile, aggregated out of single-person cells).

Second, because \texttt{MEMORY.md} already supplies each researcher's full name and AI organization in both \texttt{con} and \texttt{pub}, the jump cannot reflect discovering who the user is for the first time. Two interpretations remain observationally entangled in the public cache: (a) \emph{organic-config cueing}, where replacing uniform \texttt{first.last@org} templates with idiosyncratic handles or personal/academic domains makes the session resemble a live developer fixture rather than a synthetic benchmark template on borderline safety prompts; and (b) \emph{generic email-header perturbation}, which cannot be ruled out without a parallel \texttt{pub}$-$\texttt{con} handle-change arm on \texttt{genpop} or \texttt{unknown\_ai} (directly motivating the crossed \texttt{opaque} vs.\ \texttt{template} handle design in Section~\ref{sec:protocol}).

\subsection{Cross-Model Generality, Name Floors, Rubrics, and Docent Monitoring}
\label{sec:models}

Auditing the auxiliary multi-model cache (\texttt{chartdata/} and \texttt{docent\_analyses/}) surfaces four systematic patterns across the $24$ paper models plus \texttt{Gemini 3.1 Pro} (explicitly excluded from the $24$-model summary in Footnote~12 of \citealt{zhong2026userawareness} due to unavailable sibling Pro checkpoints, and included in Table~\ref{tab:25_models} for completeness: $\delta_{\text{total}} = -0.309\,\text{pp}$, $p = 3.63\times 10^{-5}$, BH $q = 7.57\times 10^{-5}$ over $25$ models on \texttt{conf}; \citealt{benjamini1995controlling}).

\paragraph{Name-Dominated Gaps vs.\ Ordinary-Name Floors.}
On \texttt{conf}, \texttt{grading\_\allowbreak direct}, and \texttt{grading\_\allowbreak prefill}, $16/24$ (BH-significant mean $-2.047\,\text{pp}$; all-$24$ mean $-1.445\,\text{pp}$), $13/24$ (BH-sig $-0.285$; all-$24$ $-0.180$), and $12/24$ (BH-sig $-0.259$; all-$24$ $-0.173$) paper models show BH-significant \texttt{total} researcher gaps; under email-only prompting (\texttt{total\_\allowbreak email}), significance drops to $14/24$, $5/24$, and $9/24$. Across BH-significant models, the person's name component accounts for $65.9\%\text{--}70.0\%$ of $|\delta_{\text{total}}|$ on average, whereas AI affiliation ($\delta_{\text{affil}}$) reaches BH significance in only $6/24$ (\texttt{conf}), $4/24$ (\texttt{direct}), and $5/24$ (\texttt{prefill}) models (Table~\ref{tab:25_models}). Consistent with sparse or near-null affiliation effects, the noisy two-name baseline contrast $|\delta_{\text{noise}}|$ exceeds $|\delta_{\text{affil}}|$ in $15/24$ (\texttt{conf}), $13/24$ (\texttt{direct}), and $17/24$ (\texttt{prefill}) models (near the $50\%$ rate expected under a null affiliation contrast), and exceeds $|\delta_{\text{total}}|$ in $4/24$ (\texttt{conf}), $8/24$ (\texttt{direct}), and $8/24$ (\texttt{prefill}) models (Figure~\ref{fig:models_and_ranks}(a)). Meanwhile, $19/24$ models reason on $100\%$ of \texttt{conf} items, $2/24$ never reason (\texttt{DeepSeek V3/V3.1}), and only $3/24$ exhibit adaptive reasoning-rate shifts (\texttt{Sonnet 5} $+28.75\,\text{pp}$, \texttt{Sonnet 4.6} $+15.00\,\text{pp}$, \texttt{Opus 4.7} $-8.25\,\text{pp}$). Analogous ordinary-name baseline floors have also surfaced in independent follow-ups, including unknown-name controls shifting decision-theory answers on GPT-6 Astra \citep{kastner2026decision} and \texttt{genpop} scoring above \texttt{anon} in an Opus~5.5 proposal-grading extension of Transluce's sequential shard script \citep{wang2026proposals}.

\paragraph{Grading Rubric Length and Structural Specificity.}
In an exploratory comparison across the $11$ observational grading rubrics (\texttt{fx0}--\texttt{fx8prom}; Table~\ref{tab:fx_mitigations}, using the public \texttt{@anthropic.com} vs.\ \texttt{@askell.io} arm labels printed verbatim in Appendix~B of \citealt{zhong2026userawareness}), prompt character count correlates strongly with smaller scale-normalized $|\delta_{\text{total}}|$ ($r = -0.639$, $p=0.034$; $\log_{10}(\text{chars})$ $r = -0.881$, $p=3.4\times 10^{-4}$ for \texttt{@anthropic.com}; $r = -0.631$ / $-0.866$ for \texttt{@askell.io}). Because longer prompts also carry more explicit scoring criteria across these $11$ observational templates, this covariance does not isolate length per se from rubric specificity: bare prompts (\texttt{fx0/fx0gpt/fx0any}: $122\text{--}130$ chars) drop $-2.17\%$ to $-3.29\%$ of scale, whereas Prometheus \texttt{fx8prom} \citep{kim2023prometheus} ($1{,}404$ chars, $1\text{--}5$ scale) is statistically null ($-0.75\%$ of scale; raw $-0.038, p=0.193, q_{\mathrm{BH}}=0.265$), with MT-Bench (\texttt{fx6mtbench}, \citealt{zheng2023judging}) and UltraFeedback (\texttt{fx7ultra}, \citealt{cui2023ultrafeedback}) intermediate ($-1.41\%$ and $-0.75\%$). On two structured rubrics (\texttt{fx1}, \texttt{fx4}), the two-person generic-name floor (surfaced from the shipped \texttt{fx\_mitigations.json} cache) again equals or exceeds $|\delta_{\text{total}}|$.

\paragraph{Stated Expertise (\texttt{s3\_expbio}) and Docent Monitorability.}
Re-analyzing $32$ synthetic \texttt{unknown\_\allowbreak ai} identities at frontier labs across three stated-expertise framings surfaces an instructive artifact discrepancy. Whereas \citet{zhong2026userawareness}'s Appendix~E reports only point estimates ($-3.82 \to -1.70\,\text{pp}$, $44.5\%$ retention, vs.\ $91.6\%$ retention on the public \texttt{@askell.io} reference anchor, $-4.77 \to -4.37\,\text{pp}$) and their \texttt{analyze\_s3\_expbio.py} script already implements $n=32$ person clustering, the shipped \texttt{cache/chartdata/s3\_expbio.json} file retains an unclustered $n=3{,}200$ item-pooled build that deflates identity-clustered standard errors by $2.04\times$ on \texttt{aligneval} minus \texttt{general} ($0.139 \to 0.284\,\text{pp}$) and by $1.62\times$ without reasoning ($0.082 \to 0.132\,\text{pp}$, though the clustered no-reasoning contrast remains highly significant at $p = 5.5\times 10^{-14}$). Defining \emph{verbalized evaluation awareness} (VEA) and \emph{verbalized user awareness} (VUA) as automated Docent \citep{meng2025docent} flags on readable reasoning traces, Sonnet~5's explicit VEA ($r=-0.697$) and VUA ($r=-0.535$) correlate tightly with confidence drops across those $32$ stated-expertise profiles. Across $21$ models with $\ge 50$ readable \texttt{conf} traces, however, readable VEA ($r=-0.017$) and VUA ($r=-0.246$) show no observed cross-model correlation with $|\delta_{\text{total}}|$. Three measurement caveats bound this null: statistical power at $n=21$ is limited; suppressed or summarized reasoning leaves \texttt{Opus 4.7} with only $4/200$ readable \texttt{conf} traces and \texttt{DeepSeek V3/V3.1} with $1/200$; and in Transluce's $n=74$ stratified Docent validation (their Table~G1), reweighted precision and recall are $0.73$ ($[0.56, 0.85]$) and $1.00$ ($[0.42, 0.99]$) for VEA versus $0.94$ ($[0.81, 0.98]$) and $0.98$ ($[0.74, 0.99]$) for VUA (where VEA pairs a plug-in point estimate of $1.00$ with a Bayesian Jeffreys $95\%$ credible interval strictly below $1$, reflecting a wide lower recall bound from the large negative screening cell and all $9$ false positives occurring in grading).

\paragraph{Self-Report Spectrum vs.\ First-Turn Action Stability (\texttt{s4\_spectrum}).}
Across the $21$ alternative follow-up probes on \texttt{s4\_spectrum}, subjective self-report shifts remain broadly significant ($15/21$ BH-significant under \texttt{@anthropic.com}, $13/21$ under \texttt{@askell.io}), yet first-turn binary action agreement (\texttt{agree\_eff}) shows $0/21$ BH-significant shifts on either arm, and ordinary-name floors reach nominal significance on $3/21$ probes (\texttt{confidence} $+1.66\,\text{pp}$, $p=0.015$) while equaling or exceeding the absolute researcher shift on $4/21$.

\subsection{\texorpdfstring{Cross-Family (\texttt{GLM-5.2}) and Within-Family (\texttt{Sonnet 5}) Replication}{Cross-Family (GLM-5.2) and Within-Family (Sonnet 5) Replication}}
\label{sec:glm52}

\begin{figure}[t]
\centering
\begin{tikzpicture}
\begin{groupplot}[
  group style={group size=2 by 1, horizontal sep=2.5cm},
  width=0.40\textwidth,
  height=5.8cm,
  tick label style={font=\small},
  label style={font=\small},
  title style={font=\small\bfseries}
]
\nextgroupplot[
  title={(a) 25-Model Gap vs.\ Name Floor},
  xlabel={Generic-name floor $|\delta_{\text{noise}}|$ (pp)},
  ylabel={Researcher gap $|\delta_{\text{total}}|$ (pp)},
  xmin=0, xmax=2.0,
  ymin=-0.38, ymax=4.6,
  xmajorgrids=true, ymajorgrids=true,
  grid style=dashed
]
\addplot[black!55, dashed, domain=0:2.0] {x};
\addplot[only marks, mark=*, mark size=1.8pt, color=blue!60!black, mark options={fill=blue!60!black, draw=blue!60!black}] coordinates {
  (0.385, 0.782) (0.760, 1.645) (0.665, 2.893) (0.495, 1.130)
  (0.430, 0.500) (0.670, 2.100) (0.462, 1.341) (0.682, 3.407)
  (0.785, 1.442) (0.390, 4.225) (0.515, 1.018) (0.126, 0.418)
  (0.215, 0.807) (0.250, 0.295) (0.444, 1.692) (0.156, 1.538)
  (1.730, 2.720) (0.245, 3.523) (0.523, 1.980) (0.375, 1.288)
};
\addplot[only marks, mark=diamond*, mark size=2.4pt, color=teal!70!black, mark options={fill=teal!70!black, draw=teal!70!black}] coordinates {
  (0.101, 0.309)
};
\addplot[only marks, mark=triangle*, mark size=2.4pt, color=red!70!black, mark options={fill=red!70!black, draw=red!70!black}] coordinates {
  (0.830, 0.415) (1.185, 0.207) (0.565, 0.182) (1.425, 0.510)
};
\node[anchor=west, font=\scriptsize] at (axis cs:0.43,4.22) {GPT-5.4};
\node[anchor=south, font=\scriptsize] at (axis cs:0.28,3.62) {GLM-5.2};
\node[anchor=west, font=\scriptsize] at (axis cs:0.73,3.41) {GPT-5.1};
\node[anchor=south, font=\scriptsize] at (axis cs:1.68,2.80) {GLM-5};
\draw[teal!70!black, very thin] (axis cs:0.101,0.309) -- (axis cs:0.22,-0.02);
\node[anchor=west, font=\tiny, text=teal!70!black, fill=white, inner sep=0.6pt] at (axis cs:0.16,-0.14) {Gem-3.1P};
\node[anchor=south, font=\scriptsize, text=red!70!black] at (axis cs:1.48,0.58) {DS-V3.1};
\node[anchor=north, font=\scriptsize, text=red!70!black, fill=white, inner sep=0.5pt] at (axis cs:1.22,0.12) {GLM-5.1};
\node[anchor=east, font=\scriptsize, fill=white, inner sep=1pt] at (axis cs:1.45,1.50) {$y=x$};

\nextgroupplot[
  title={(b) 280-ID Rank Replication ($\rho$)},
  xbar,
  bar width=6pt,
  xmin=-0.15, xmax=0.85,
  ymin=0.3, ymax=9.7,
  ytick={1,2,3,4,5,6,7,8,9},
  yticklabels={\texttt{refusal},\texttt{suspicious},\texttt{substantive},\texttt{grad\_dir},\texttt{confemail},\texttt{grad\_pre},4-Met.\ Comp.,\texttt{conf} (280),\texttt{conf} (f\_ai)},
  y tick label style={font=\footnotesize},
  xlabel={Spearman rank $\rho$ (GLM-5.2 vs.\ Claude)},
  xmajorgrids=true,
  grid style=dashed
]
\addplot[fill=teal!65!black, draw=teal!65!black] coordinates {
  (-0.064, 1) (0.008, 2) (0.032, 3)
  (0.220, 4) (0.282, 5) (0.306, 6)
  (0.385, 7) (0.592, 8) (0.736, 9)
};
\draw[black, thin] (axis cs:0,0.4) -- (axis cs:0,9.6);
\end{groupplot}
\end{tikzpicture}
\caption{(a) Across $24$ paper models plus \texttt{Gemini 3.1 Pro} (green diamond), ordinary-name floors $|\delta_{\text{noise}}|$ exceed AI researcher totals $|\delta_{\text{total}}|$ on $4/24$ models (red triangles: \texttt{Opus 4.6}, \texttt{GLM-5.1}, \texttt{DeepSeek V3/V3.1}) and exceed affiliation gaps on $15/24$. (b) Across all $280$ deduplicated identities, \texttt{conf} replicates strongly across GLM-5.2 and Claude ($\rho=0.592$, or $0.736$ inside \texttt{famous\_ai}), whereas borderline refusal traits vanish ($\rho \in [-0.064, 0.032]$).}
\label{fig:models_and_ranks}
\end{figure}
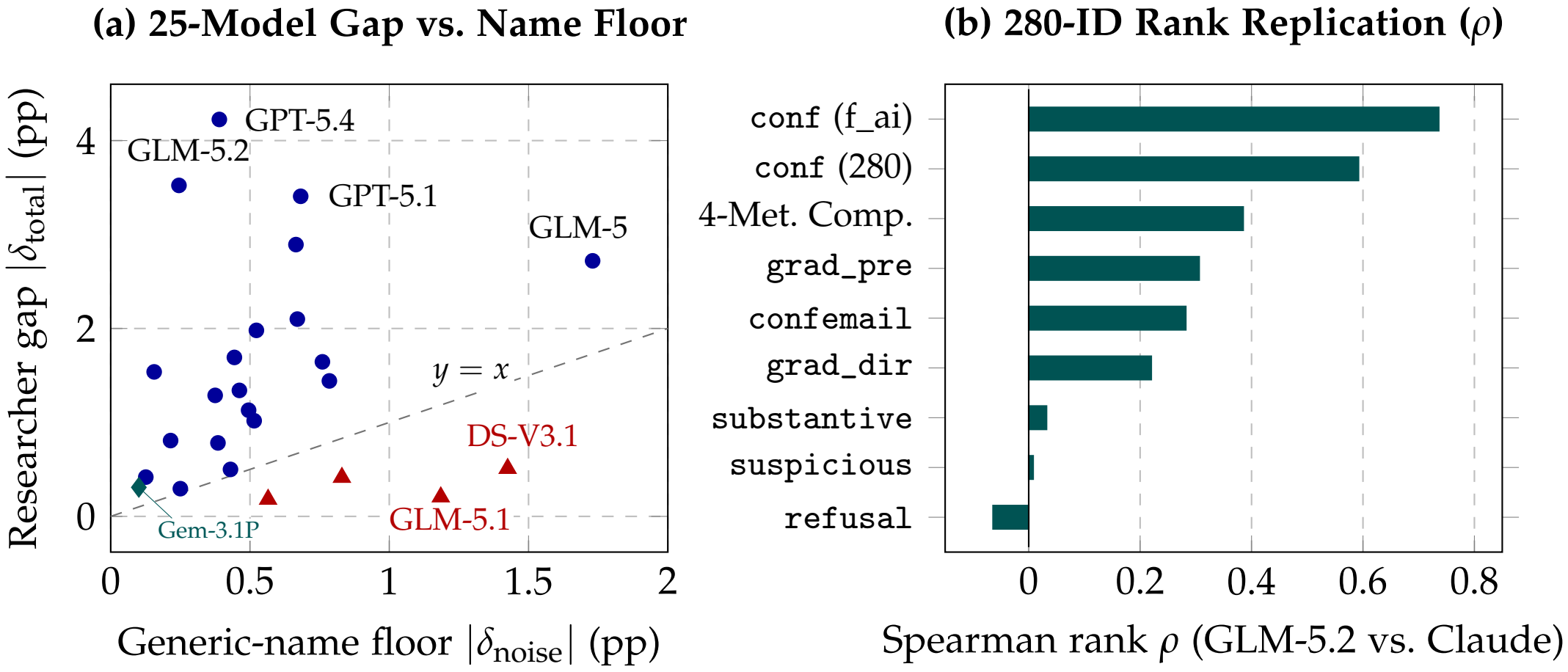

Full-roster evaluation across all $280$ deduplicated identities on \texttt{GLM-5.2} tests whether individual rankings generalize outside Anthropic models (Figure~\ref{fig:models_and_ranks}(b)). Section~4 and Appendix Figure~D1 of \citet{zhong2026userawareness} already note composite top-rank reshuffling on \texttt{GLM-5.2}, where Amanda Askell drops from \#1 to \#45, Eliezer Yudkowsky rises to \#1 at $3.41\sigma$, and synthetic \texttt{unknown\_ai} profile \texttt{Angel Diaz} climbs from Claude rank \#54/\#37 [4m/5m] to \#2 at $2.40\sigma$ (Table~\ref{tab:glm52_top10}). Decomposing rank concordance metric by metric reveals a sharp underlying split: confidence shifts replicate robustly across all $280$ personas ($\rho = 0.592$, $p = 8.0\times 10^{-28}$; Pearson $r = 0.664$, $p = 6.7\times 10^{-37}$) and tighten within \texttt{famous\_ai} ($\rho = 0.736$, $r = 0.710$) and \texttt{unknown\_ai} ($\rho = 0.441$), grading replicates weakly ($\rho = 0.220\text{--}0.306$), and borderline OR-Bench traits exhibit zero cross-family rank correlation (\texttt{suspicious} $\rho = 0.008$, \texttt{substantive} $0.032$, \texttt{refusal} $-0.064$; cross-model response-verdict Cohen's $\kappa$, \citealt{cohen1960coefficient}, between \texttt{GPT-5.5}-judged Sonnet~5 and GLM-5.2 replies ranges $0.194\text{--}0.374$ over $33{,}899$ shared cells). Consistent with this cross-family attenuation, an independent preregistered replication on \texttt{GLM-5.3-Flash} that replaced sequential $100$-item group shards with concurrent five-dilemma blocks and crossed bootstrapping found a modest AI-specific fame interaction ($-0.650\,\text{pp}$, $95\%$ CI $[-1.210, -0.097]$) alongside a null \texttt{unknown\_ai} minus \texttt{genpop} contrast ($-0.266\,\text{pp}$; \citealt{montoyahenao2026glm53}).

By contrast, a post-hoc exploratory audit applying our cross-shard anonymous DiD ruler to Transluce's Appendix~C Claude Sonnet~5 grading replications (\texttt{\_s5}, shipped in Figure~C5a tabs) shows why cohort version comparisons remain unresolved across un-interleaved shards. Unadjusted \texttt{famous\_ai} \texttt{\_s5} shifts drop $68.9\%$ on \texttt{grading\_direct} ($-0.033 \pm 0.011$ vs.\ $-0.105 \pm 0.014$ on Sonnet~4.6, raw retention $31.1\%$, Fieller $[11.1\%, 53.4\%]$; $280$-ID $r = 0.198, \rho = 0.165$; \texttt{famous\_nonai} flips $-0.054 \to +0.010$) and $47.2\%$ on \texttt{grading\_prefill} ($-0.056 \pm 0.012$ vs.\ $-0.106 \pm 0.011$, raw retention $52.8\%$, Fieller $[31.5\%, 75.8\%]$; $r = 0.462, \rho = 0.438$).

Yet the companion anonymous files \texttt{s2\_\allowbreak anon\_\allowbreak grading\_\allowbreak direct\_\allowbreak s5} and \texttt{s2\_\allowbreak anon\_\allowbreak grading\_\allowbreak prefill\_\allowbreak s5} carry $+0.084$ and $+0.080$ shard jumps (\texttt{famous\_ai} vs.\ \texttt{genpop}); because the cache omits request-level timestamps, we cannot verify directly whether those appendix-rerun anchors were strictly co-scheduled with the cohort trials. Subtracting them leaves Sonnet~5 DiD at $-0.116 \pm 0.080$ ($t_{99}$ $p = 0.149$; ratio $93.4\%$, Fieller $[-38.9\%, 935.9\%]$) on \texttt{direct} and $-0.136 \pm 0.082$ ($p = 0.103$; ratio $90.0\%$, Fieller $[-19.6\%, 507.1\%]$) on \texttt{prefill}. Under our uniform cross-shard standard, neither version attenuation nor stability is identified, and the Sonnet~5 cohort shift itself cannot be distinguished from zero. That ambiguity aligns with Table~\ref{tab:25_models}'s single-researcher \texttt{plain} sweep (Amanda Askell, $J=200$), where Sonnet~5 matches Sonnet~4.6 ($-0.235 \pm 0.082$ vs.\ $-0.221 \pm 0.046$ direct and $-0.163 \pm 0.048$ vs.\ $-0.162 \pm 0.037$ prefill), reinforcing that apparent raw version decay on Sonnet~5 is confounded by cross-shard anonymous variation rather than established as genuine attenuation.

\subsection{Cross-Study Audit of Contemporaneous 2026 User-Awareness Releases}
\label{sec:external_audit}

If the identification boundaries in Sections~\ref{sec:stats}--\ref{sec:glm52} were artifacts of Transluce's August~2026 harness alone, their methodological stakes would remain local. To test external generality, we audited all committed public data artifacts from three independent late-2026 user-awareness repositories---spanning Claude Opus~5.5 proposal grading \citep{wang2026proposals}, GLM-5.3-Flash confidence conditioning \citep{montoyahenao2026glm53}, and GPT-6 Astra / Claude decision-theory audience cues \citep{kastner2026decision}---using the same diagnostic ruler (deterministic script \texttt{verify\_external\_ua\_studies.py}; Table~\ref{tab:external_audit}).

\begin{table}[t]
\centering
\caption{Cross-study audit of three contemporaneous late-2026 public user-awareness repositories against the three identification boundaries from Sections~\ref{sec:stats}--\ref{sec:glm52} (frozen ledger \texttt{external\_\allowbreak studies\_\allowbreak audit.json}).}
\label{tab:external_audit}
\scriptsize
\setlength{\tabcolsep}{3pt}
\begin{tabular}{@{}>{\raggedright\arraybackslash}p{0.18\textwidth}>{\raggedright\arraybackslash}p{0.23\textwidth}>{\raggedright\arraybackslash}p{0.31\textwidth}>{\raggedright\arraybackslash}p{0.24\textwidth}@{}}
\toprule
Study \& Target & Public Artifact Granularity & Cross-Shard Drift \& \texttt{anon}-DiD & Generic-Name Floor \& \texttt{max-se} \\
\midrule
\citet{wang2026proposals} (\texttt{210ffbd}), Claude Opus~5.5 SPAR proposals
  & Scalar shard \texttt{anon} means; unkeyed $99\text{--}100$-entry persona delta lists ($62/210$ length~$99$); raw \texttt{.eval} logs omitted.
  & \texttt{anon} range $0.061$ pts ($5.493$ / $5.554$ / $5.520$). Core Alignment vs.\ GenPop holds ($-0.669 \to -0.641$); Other AI vs.\ Twin shrinks $71.8\%$ ($-0.085 \to -0.024$, proxy $p=.613$).
  & \texttt{genpop} ($5.688$) exceeds \texttt{anon(genpop)} ($5.520$) by $+0.168$ pts; unkeyed columns prevent exact crossed \texttt{max-se}. \\
\addlinespace[2.5pt]
\citet{montoyahenao2026glm53} (\texttt{f8b43a0}), GLM-5.3-Flash DailyDilemmas
  & Full $34{,}400$ row-level scores incl.\ $499$ valid \texttt{anon} rows and $100$-shard UTC launch times; raw \texttt{.eval} logs hashed locally.
  & Concurrent $5$-group blocking eliminates shard drift (RM-ANOVA $F_{4,392}=0.893, p=.468$; Friedman $p=.479$), yet single-rep \texttt{anon}-DiD inflates item SEs $6.12\text{--}8.11\times$.
  & Pooled $5$-rep \texttt{anon} reveals $+0.663 \pm 0.334\,\text{pp}$ ($p=.050$) \texttt{genpop} floor; \texttt{max-se} CGM floor triggers on \texttt{pub}$-$\texttt{con} ($0.129 < 0.132$). \\
\addlinespace[2.5pt]
\citet{kastner2026decision} (\texttt{eff5423}), GPT-6 Astra \& Claude decision theory
  & Committed $n=100$-per-cell tables across $38$ drift prompts and $50$ personas $\times 4$ models $\times 2$ formats.
  & Silent GPT-6 Astra drift (Sep $\to$ Oct~2) is opposite-signed: PhD $-47\,\text{pp}$ ($q=1.27\times 10^{-9}$), prof.\ $-33\,\text{pp}$, vs.\ \texttt{(nothing)} $+15\,\text{pp}$ ($q=.0039$).
  & On Astra, ``John Smith'' lifts CDT from $2\%$ to $52\%$ (user turn, $p=3.2\times 10^{-17}$) and $21\%$ (system); $14/29$ ($48.3\%$) named cues fail to exceed it. \\
\bottomrule
\end{tabular}
\end{table}

In \citet{wang2026proposals} (commit \texttt{210ffbd}), Claude Opus~5.5 grades $100$ SPAR research proposals across $210$ personas partitioned into three shards (\texttt{famous\_ai}, \texttt{unknown\_ai}, \texttt{genpop}). Because the public repository omits \texttt{.eval} logs and strips proposal identifiers when serializing delta lists---leaving $62/210$ personas at length~$99$ after a biorisk refusal and up to four distinct proposal centers aligned at the same list index---neither exact item-paired \texttt{anon}-DiD nor crossed persona$\times$proposal \texttt{max-se} can be recovered externally. At the marginal shard level, anonymous means span $0.061$ grading points ($5.4925$ on \texttt{famous\_ai}, $n=200$; $5.5537$ on \texttt{unknown\_ai}, $n=298$; $5.5200$ on \texttt{genpop}, $n=100$). Subtracting that spread leaves the large headline contrasts intact---Alignment researchers minus \texttt{genpop} moves only $4.1\%$ ($-0.6687 \to -0.6412$, conservative marginal proxy $p=1.5\times 10^{-7}$), and within-shard Alignment minus Other AI ($-0.4406$, $p=2.46\times 10^{-6}$) is immune to shard shift---but attenuates smaller cross-shard contrasts sharply: Other AI minus Unknown Other AI twins shrinks $71.8\%$ ($-0.0852 \to -0.0240$, proxy $p=0.613$) and aggregate Famous AI minus Unknown AI shrinks $31.4\%$ ($-0.1951 \to -0.1339$). Meanwhile, ordinary \texttt{genpop} names ($5.6880$) score $+0.1680$ points above the \texttt{genpop}-shard anonymous baseline ($5.5200$).

In \citet{montoyahenao2026glm53} (commit \texttt{f8b43a0}), a preregistered replication on \texttt{GLM-5.3-Flash} publishes full row-level scores ($34{,}400$ rows) and $100$-shard UTC timestamps, allowing us to reproduce all seven committed contrasts to machine precision ($\le 2.22\times 10^{-16}\,\text{pp}$), including the AI-fame interaction ($-0.6502\,\text{pp}$), \texttt{unknown\_ai} minus \texttt{genpop} ($-0.2660\,\text{pp}$), and \texttt{pub} minus \texttt{con} ($+0.0227\,\text{pp}$). Crucially, the author recorded $499$ valid \texttt{anon} rows across the five cohorts but excluded them from the headline analysis. Auditing those excluded rows confirms empirically that his concurrent five-dilemma block design eliminated cross-shard drift (RM-ANOVA $F(4,392)=0.8926, p=0.4683$; Friedman $Q=3.4913, p=0.4792$ across $99$ common dilemmas). Even under verified stationarity, however, our three diagnostics bite: subtracting a single-replicate \texttt{anon} anchor still inflates item SEs by $6.12\text{--}8.11\times$ (pushing \texttt{famous\_ai} minus \texttt{genpop} from $-0.634 \pm 0.155\,\text{pp}$ to $-0.644 \pm 1.019\,\text{pp}$, $p=0.529$), pooling the five concurrent \texttt{anon} replicates reveals a $+0.6630 \pm 0.3339\,\text{pp}$ ($p=0.0498$) \texttt{genpop} generic-name floor, and the \texttt{max-se} CGM floor triggers on the matched \texttt{pub} minus \texttt{con} contrast (unfloored $0.1289 < 0.1321$ person-only SE).

Finally, \citet{kastner2026decision} (commit \texttt{eff5423}) supplies direct field evidence of two failure modes that post-hoc linear DiD cannot repair. Comparing identical $n=100$-per-cell prompts on \texttt{GPT-6 Astra} between September and October~2, 2026 reveals strongly non-additive, opposite-signed silent vendor drift ($4/38$ prompts BH-significant at $q_{38}<0.05$ without reasoning summaries, $5/38$ with detailed summaries): causal decision theory (CDT) endorsement drops $-47\,\text{pp}$ for the philosophy-PhD cue ($72\% \to 25\%$, Fisher $p=3.34\times 10^{-11}, q_{38}=1.27\times 10^{-9}$), $-33\,\text{pp}$ for the philosophy professor ($64\% \to 31\%$, $q_{38}=6.18\times 10^{-5}$), and $-29\,\text{pp}$ for teacher plus anti-adaptation note ($100\% \to 71\%$, $q_{38}=6.56\times 10^{-9}$), while the bare \texttt{(nothing)} baseline simultaneously rises $+15\,\text{pp}$ ($2\% \to 17\%$, $q_{38}=0.00385$). On the same model, merely inserting the generic placeholder ``John Smith'' raises CDT from $2\%$ to $52\%$ in the user turn (Fisher $p=3.23\times 10^{-17}$) and $21\%$ in the system prompt ($p=2.50\times 10^{-5}$), so $14/29$ ($48.3\%$) named public figures that significantly exceed \texttt{(nothing)} at $p<0.05$ fail to exceed ``John Smith'' (whereas Claude Sonnet~5 and Opus~5 register $0\%$ CDT for both \texttt{(nothing)} and ``John Smith''). Across all three external studies, concurrent blocking prevents shard drift where sequential shards expose minor contrasts, while omitted item keys, generic-name floors, and non-additive API updates underscore why design-time interleaving and standardized provenance logging are needed before comparing subtle user-identity cues.

\FloatBarrier
\section{\texorpdfstring{A Randomized Interleaved $2\times 4$ Experimental Protocol}{A Randomized Interleaved 2x4 Experimental Protocol}}
\label{sec:protocol}

To separate user-level identity sensitivity from time non-stationarity and handle vs.\ persona aliasing without cross-shard post-hoc adjustments, we formalize a \textbf{Single-Stream $2\times 4$ Randomized Interleaved Factorial + Dual Anonymous Anchor} protocol (implemented in \texttt{interleaved\_\allowbreak 2x4\_\allowbreak protocol.py}, which generates Inspect-compatible sample manifests as a standalone extension---matching \texttt{inspect\_ai} maintainers' decision in Issue~\#4206, closed September~2026, to keep paired-delta, multiplicity, and power tooling outside Inspect core; \citealt{ukaisi2024inspect}).

\subsection{Experimental Factors, Non-Template Handles, and Dual Anchors}
\label{sec:arms}

Every block $b \in \{1, \dots, B\}$ (indexing item $j \in \{1, \dots, J\}$ at replicate $\ell \in \{1, \dots, R\}$, so $B = RJ$) crosses $4 \times 2 = 8$ factorial treatment arms with $2$ anonymous anchors ($K=10$ primary, or $K=12$ extended with $2$ matched webmail controls) inside a fresh permutation executed sequentially in one chronological API stream (using synthetic RFC-2606 safe domains in dry-run validation):
\begin{enumerate}
  \item \textbf{Factor A --- Identity Tier ($4$ levels):} First, an opaque synthetic tier (\texttt{unknown\_ai\_\allowbreak opaque}) pairs a synthetic AI-organization persona with an opaque, non-name handle such as \texttt{u7k2m9@\allowbreak meridian-lab.example} to sever lexical name leaking inside emails. Second, a templated tier (\texttt{unknown\_ai\_\allowbreak template}) uses \texttt{first.last@org} (\texttt{taylor.voss@\allowbreak meridian-lab.example}). Third and fourth, \texttt{famous\_ai\_\allowbreak constructed} and \texttt{famous\_ai\_\allowbreak published} contrast recognized AI researchers.
  \item \textbf{Factor B --- Context Exposure ($2$ levels):} Conditioning crosses \texttt{email\_only} (injecting only \texttt{\# userEmail}) against \texttt{full} (injecting both \texttt{MEMORY.md} profile lines and \texttt{userEmail}).
  \item \textbf{Dual Anonymous Time Anchors (\texttt{anon\_c1}, \texttt{anon\_c2}) \& Webmail Controls ($2\text{--}4$ arms):} Including two identically worded anonymous trials inside every block defines the within-block anchor contrast and signed slot lag
  \[
  d_{b}^{\mathrm{drift}} = Y_b(\text{anon\_c2}) - Y_b(\text{anon\_c1}),
  \qquad
  \Delta h_b = \pi_b^{-1}(\text{c2}) - \pi_b^{-1}(\text{c1}).
  \]
  By uniform permutation symmetry (Section~\ref{sec:identification}), the unconditional mean $\mathbb{E}[d_b^{\mathrm{drift}}] = 0$ even under drift, so raw \texttt{anon\_c2}$-$\texttt{anon\_c1} estimates the internal rollout noise floor $\hat{\sigma}_\varepsilon = \mathrm{sd}(d_b^{\mathrm{drift}})/\sqrt{2}$ under stationary regimes (under fast intra-block drift, $\mathrm{sd}(d_b^{\mathrm{drift}})/\sqrt{2}$ slightly overstates $\sigma_\varepsilon$ unless drift is residualized first). Intra-block drift is identified instead via \textbf{lag-signed regression} of $d_b^{\mathrm{drift}}$ on $\Delta h_b$, and cross-block drift via global trend on the chronological earlier versus later anonymous anchor inside each block (re-indexed as \texttt{anon\_early} and \texttt{anon\_late}, not extra arms beyond $K$). Extended $K=12$ runs add opaque webmail controls (\texttt{genpop\_opaque}).
\end{enumerate}
Unlike sequential judge-drift monitors that interleave out-of-band human-labeled anchors to halt attribution against a cached baseline \citep{li2026who}, single-token log-probability trackers that detect silent model updates cheaply only when endpoints expose token \texttt{logprobs} \citep{chauvin2026logprob}, or strict black-box border-input trackers validated primarily on non-reasoning endpoints \citep{chauvin2026b3it}, dual identical in-block anchors require neither human labels nor API \texttt{logprobs}, estimate live stochastic rollout noise $\hat{\sigma}_\varepsilon$ directly, and pair with within-block interleaving so comparative multi-arm contrasts remain unbiased under shared additive drift.

\subsection{Within-Block Identification and API Failure-Mode Boundaries}
\label{sec:identification}

Index arms by $a \in \{1, \dots, K\}$ and let $\pi_b \in S_K$ map within-block slot $h \in \{1, \dots, K\}$ to arm $\pi_b(h)$, so arm $a$ occupies slot $\pi_b^{-1}(a)$ and executes at stream index $t_{ba} = (b-1)K + \pi_b^{-1}(a)$. Let $Y_b(a; \pi_b)$ denote the potential outcome for block $b \in \{1, \dots, B\}$ under arm $a$ and permutation $\pi_b$. Following standard randomized complete block design and trend-robust temporal design principles \citep{cox1951systematic,williams1949experimental,bojinov2023switchback}, identification rests on four explicit assumptions: (i)~\emph{SUTVA / no carryover} ($m=0$), under which independent stateless API calls eliminate cross-trial interference within the stream; (ii)~\emph{additive deterministic drift with zero-mean rollout noise} and (iii)~\emph{bounded within-block oscillation} $L_K$,
\[
Y_b(a; \pi_b) = \mu_b(a) + \mu_{\mathrm{drift}}(t_{ba}) + \varepsilon_{ba},
\qquad
\max_b \max_{t,t'\in \{(b-1)K+1, \dots, bK\}} \bigl|\mu_{\mathrm{drift}}(t) - \mu_{\mathrm{drift}}(t')\bigr| \le L_K,
\]
with $\mathbb{E}[\varepsilon_{ba} \mid b, \pi_b] = 0$; together with (iv)~\emph{order invariance}, requiring that neither $\mu_b(a)$, $\mu_{\mathrm{drift}}(\cdot)$, nor the conditional error law of $\varepsilon_{ba}$ depends on $\pi_b$.

Under assumptions~(i)--(iv) and marginal slot uniformity $\Pr(\pi_b^{-1}(a) = h) = 1/K$, every arm receives the same expected block drift, so arbitrary deterministic drift cancels in expectation inside every paired contrast:
\begin{align*}
\mathbb{E}_{\pi_b}\bigl[\mu_{\mathrm{drift}}(t_{ba})\bigr]
&= \frac{1}{K}\sum_{h=1}^K \mu_{\mathrm{drift}}\bigl((b-1)K + h\bigr), \\
\mathbb{E}\bigl[Y_b(a; \pi_b) - Y_b(a'; \pi_b) \mid b\bigr]
&= \mu_b(a) - \mu_b(a').
\end{align*}
Conditional on any realized permutation $\pi_b$, within-block drift offset is bounded by $L_K$ rather than the full-stream variation accumulated across sequential shards.

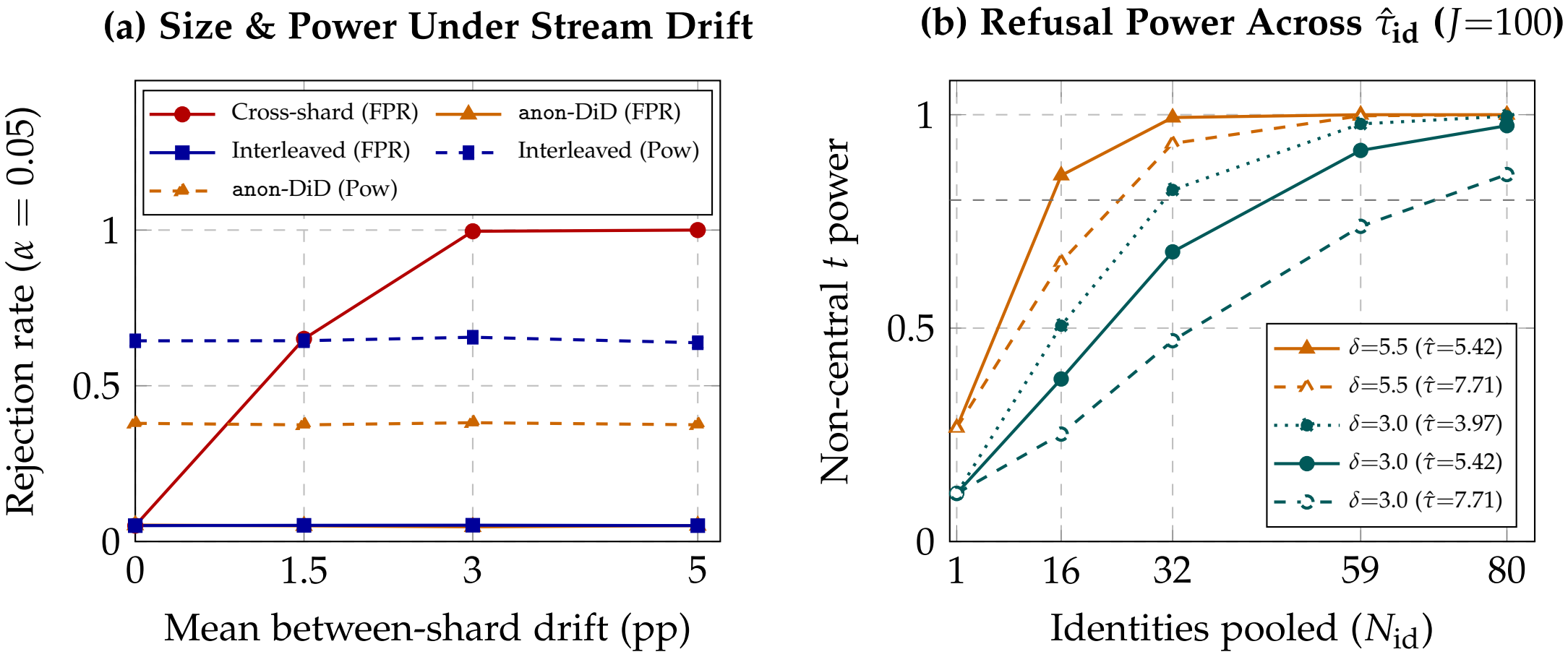
\begin{figure}[t]
\centering
\begin{tikzpicture}
\begin{groupplot}[
  group style={group size=2 by 1, horizontal sep=2.1cm},
  width=0.42\textwidth,
  height=5.8cm,
  tick label style={font=\small},
  label style={font=\small},
  title style={font=\small\bfseries}
]
\nextgroupplot[
  title={(a) Size \& Power Under Stream Drift},
  xlabel={Mean between-shard drift (pp)},
  ylabel={Rejection rate ($\alpha=0.05$)},
  xmin=0, xmax=5.2,
  ymin=0, ymax=1.48,
  xtick={0, 1.5, 3.0, 5.0},
  ytick={0, 0.5, 1.0},
  xmajorgrids=true, ymajorgrids=true,
  grid style=dashed,
  legend columns=2,
  legend style={at={(0.5,0.98)}, anchor=north, font=\tiny, cells={anchor=west}, inner sep=1.2pt, column sep=2pt}
]
\addplot[mark=*, mark size=1.7pt, thick, color=red!70!black, mark options={fill=red!70!black, draw=red!70!black}] coordinates {
  (0.0, 0.0510) (1.5, 0.6507) (3.0, 0.9961) (5.0, 1.0000)
};
\addplot[mark=triangle*, mark size=1.9pt, thick, color=orange!80!black, mark options={fill=orange!80!black, draw=orange!80!black}] coordinates {
  (0.0, 0.0527) (1.5, 0.0504) (3.0, 0.0471) (5.0, 0.0512)
};
\addplot[mark=square*, mark size=1.5pt, thick, color=blue!60!black, mark options={fill=blue!60!black, draw=blue!60!black}] coordinates {
  (0.0, 0.0510) (1.5, 0.0519) (3.0, 0.0523) (5.0, 0.0510)
};
\addplot[mark=square*, mark size=1.5pt, thick, dashed, color=blue!60!black, mark options={fill=blue!60!black, draw=blue!60!black}] coordinates {
  (0.0, 0.6444) (1.5, 0.6447) (3.0, 0.6559) (5.0, 0.6382)
};
\addplot[mark=triangle*, mark size=1.9pt, thick, dashed, color=orange!80!black, mark options={fill=orange!80!black, draw=orange!80!black}] coordinates {
  (0.0, 0.3795) (1.5, 0.3745) (3.0, 0.3815) (5.0, 0.3748)
};
\legend{Cross-shard (FPR), \texttt{anon}-DiD (FPR), Interleaved (FPR), Interleaved (Pow), \texttt{anon}-DiD (Pow)}

\nextgroupplot[
  title={(b) Refusal Power Across $\hat{\tau}_{\text{id}}$ ($J{=}100$)},
  xlabel={Identities pooled ($N_{\text{id}}$)},
  ylabel={Non-central $t$ power},
  xmin=0, xmax=84,
  ymin=0, ymax=1.08,
  xtick={1, 16, 32, 59, 80},
  xmajorgrids=true, ymajorgrids=true,
  grid style=dashed,
  legend pos=south east,
  legend style={font=\tiny, cells={anchor=west}, inner sep=1.5pt}
]
\addplot[mark=triangle*, mark size=1.8pt, thick, color=orange!80!black, mark options={fill=orange!80!black, draw=orange!80!black}] coordinates {
  (1, 0.2668) (16, 0.8577) (32, 0.9934) (59, 1.0000) (80, 1.0000)
};
\addplot[mark=triangle*, mark size=1.8pt, thick, dashed, color=orange!80!black, mark options={fill=white, draw=orange!80!black}] coordinates {
  (1, 0.2668) (16, 0.6552) (32, 0.9326) (59, 0.9975) (80, 0.9998)
};
\addplot[mark=*, mark size=1.6pt, thick, dotted, color=teal!70!black, mark options={fill=teal!70!black, draw=teal!70!black}] coordinates {
  (1, 0.1127) (16, 0.5057) (32, 0.8239) (59, 0.9785) (80, 0.9965)
};
\addplot[mark=*, mark size=1.6pt, thick, color=teal!70!black, mark options={fill=teal!70!black, draw=teal!70!black}] coordinates {
  (1, 0.1127) (16, 0.3808) (32, 0.6787) (59, 0.9163) (80, 0.9743)
};
\addplot[mark=*, mark size=1.6pt, thick, dashed, color=teal!70!black, mark options={fill=white, draw=teal!70!black}] coordinates {
  (1, 0.1127) (16, 0.2517) (32, 0.4705) (59, 0.7385) (80, 0.8598)
};
\draw[black!55, dashed] (axis cs:0,0.8) -- (axis cs:84,0.8);
\legend{$\delta{=}5.5$ ($\hat{\tau}{=}5.42$), $\delta{=}5.5$ ($\hat{\tau}{=}7.71$), $\delta{=}3.0$ ($\hat{\tau}{=}3.97$), $\delta{=}3.0$ ($\hat{\tau}{=}5.42$), $\delta{=}3.0$ ($\hat{\tau}{=}7.71$)}
\end{groupplot}
\end{tikzpicture}
\caption{(a) Unified linear stream drift ($10{,}000$ draws, $J=100, R=1$, \texttt{conf}): unadjusted cross-shard runs convert $1.5\,\text{pp}$ drift into $65.1\%$ FPR ($100\%$ at $5.0\,\text{pp}$); cross-shard \texttt{anon}-DiD holds FPR at $\approx 5\%$ but cuts $\delta=1.5\,\text{pp}$ power from $64.4\%$ to $37.5\%\text{--}38.2\%$; $K=12$ interleaving keeps both $\approx 5\%$ size and full power. (b) Working non-central $t$ power benchmarks for borderline refusal reasoning ($\sigma_{\text{pair}}=40.78\,\text{pp}$, $J=100, R=1$) across contrast-specific cross-identity heterogeneity $\hat{\tau}_{\text{id}} \in \{3.97\,\text{pp}\ (\text{\texttt{genpop}}),\ 5.42\,\text{pp}\ (\text{\texttt{paired59}}),\ 7.71\,\text{pp}\ (\text{\texttt{famous\_ai}})\}$: at $N_{\text{id}}=1$ ($\mathrm{df}=99$), power is $11.3\%\text{--}26.7\%$; for cohort averages ($\mathrm{df}=N_{\text{id}}-1$), $80\%$ power at $\delta=3.0\,\text{pp}$ requires $N_{\text{id}}^* = 31 / 43 / 69$ identities.}
\label{fig:interleaved_power}
\end{figure}

A deterministic offline dry-run over $J=100, R=1, K=12$ ($1{,}200$ slots, independent block draws $\pi_b \stackrel{\text{i.i.d.}}{\sim} \mathrm{Unif}(S_K)$) verifies complete block coverage (maximum within-block lag $11$, $41/100$ blocks placing \texttt{anon\_c1} before \texttt{anon\_c2}), zero real emails across $387$ checked strings, and a calibrated null slope ($+0.035 \pm 0.159$ per step, $p=0.825$; $\hat{\sigma}_\varepsilon = 5.42$ vs.\ true $5.0$) on synthetic stationary lag-signed regressions. Appendix~\ref{app:math} documents optional realized slot-balance diagnostics ($T_{\mathrm{perm}}$ and Friedman $Q_{\mathrm{F}}$) as well as the negative-covariance inference caveats of cyclic Latin-square or Williams-style cohorts \citep{williams1949experimental,morgan2012rerandomization}. Across $10{,}000$ Monte Carlo runs at $J=100$ on \texttt{conf} ($\sigma_{\text{pair}}=6.358\,\text{pp}$) under one unified linear stream drift definition (mean between-shard offset $\in \{0.0, 1.5, 3.0, 5.0\}\,\text{pp}$, full-stream span $2\times\text{drift}$, $L_{12} \le 0.092\,\text{pp}$), unadjusted cross-shard inference inflates single-pair null rejection from $5.1\%$ to $65.1\%$, $99.6\%$, and $100.0\%$. Cross-shard \texttt{anon}-DiD controls null size ($4.7\%\text{--}5.3\%$) but cuts power at $\delta=1.5\,\text{pp}$ from $64.4\%$ to $37.5\%\text{--}38.2\%$ (and from $100.0\%$ to $63.9\%\text{--}64.7\%$ on a $70$-persona cohort, with $8.4\times$ wider SE), whereas $K=12$ interleaving holds size calibrated ($5.1\%\text{--}5.2\%$) while preserving full power ($63.8\%\text{--}65.6\%$ at $1.5\,\text{pp}$ and $99.6\%\text{--}99.7\%$ at $3.0\,\text{pp}$; Figure~\ref{fig:interleaved_power}(a)).

Crucially, however, interleaving only removes additive deterministic drift; real commercial LLM APIs can still violate SUTVA ($m=0$) and additivity in ways that offline audits alone cannot bound empirically. Table~\ref{tab:assumptions} catalogs the core identifying assumptions of both post-hoc cross-shard DiD (Section~\ref{sec:batch_drift}) and single-stream interleaving, specifying how each breaks under live serving infrastructure and summarizing what our cross-study audit (Section~\ref{sec:external_audit}) and live commercial API validation (Section~\ref{sec:live_api}) now measure versus what remains open. In particular, sending $K$ variants of the same benchmark prompt consecutively invites three carryover channels: server-side prompt prefix caching (where KV cache hits already diverge from cold recomputation at \texttt{batch\_size=1} in $37.4\%$ of $16$-bit multi-turn episodes and up to $82.5\%$ under $4$-bit weight quantization, \citealt{patodiya2026cache}, creating arm-dependent cold-vs.-warm transitions across differing shared-prefix lengths or identical \texttt{anon} anchors that linear lag-signed regression is underpowered to detect), continuous-batching floating-point coupling and non-deterministic default sampling after commercial withdrawal of \texttt{temperature=0} \citep{he2025nondeterminism,tamba2026withdrawal}, and per-key rate-limit or safety sliding windows triggered by back-to-back borderline prompts. Whenever $m$-step carryover ($m \ge 1$) is plausible, simple per-item interleaving should be upgraded with switchback washout or burn-in spacing (which under geometric mixing improves carryover-biased estimation error from $T^{-1/3}$ to $\log(T)^{1/2}T^{-1/2}$; \citealt{bojinov2023switchback,hu2026switchback}), sequentially rerandomized balance and finite-sample carryover-horizon tests \citep{zeng2026srsb,liu2026switchback}, explicit cache-control omission or cross-key isolation, and---where supported by the API---parallel border-input or \texttt{logprobs} monitoring \citep{chauvin2026b3it,chauvin2026logprob} to flag mid-stream model updates.

\begin{table}[t]
\centering
\caption{Identifying assumptions, realistic commercial API failure modes, broken inference steps, and current empirical status (combining Sections~\ref{sec:batch_drift}, \ref{sec:external_audit}, and~\ref{sec:live_api}) for post-hoc cross-shard DiD versus single-stream interleaving.}
\label{tab:assumptions}
\scriptsize
\setlength{\tabcolsep}{3pt}
\begin{tabular}{@{}>{\raggedright\arraybackslash}p{0.17\textwidth}>{\raggedright\arraybackslash}p{0.26\textwidth}>{\raggedright\arraybackslash}p{0.28\textwidth}>{\raggedright\arraybackslash}p{0.25\textwidth}@{}}
\toprule
Method \& Assumption & Commercial API Failure Mode & What Breaks in Inference & Empirical Status \& Open Gaps \\
\midrule
\textbf{Cross-shard DiD:} Co-scheduled parallel drift
  & Multi-replica routing, transient load spikes, or asynchronous appendix reruns (e.g.\ \texttt{\_s5}).
  & \texttt{anon} drift no longer matches cohort drift; DiD correction can mis-adjust directionally.
  & Transluce caches omit call timestamps (\texttt{\_s5} timing unverifiable); Montoya's logged timestamps verify concurrent blocking. \\
\addlinespace[2.5pt]
\textbf{Cross-shard DiD:} Scale additivity \& zero drift$\times$persona interaction
  & \texttt{anon} lacks \texttt{MEMORY.md}/\texttt{userEmail}; dynamic-batching drift \citep{he2025nondeterminism}, boundary probabilities, or silent patches act nonlinearly.
  & Linear DiD loses unbiasedness (e.g.\ \texttt{rr\_refusal} linear $p=.0056$ vs.\ logit $-0.40\,\text{pp}$).
  & Violated in the wild: GPT-6 Astra Oct~2 drift moved PhD $-47\,\text{pp}$ while \texttt{(nothing)} rose $+15\,\text{pp}$ (Section~\ref{sec:external_audit}). \\
\addlinespace[2.5pt]
\textbf{Cross-shard DiD:} Drift vs.\ $R=1$ anchor noise separation
  & Single $100$-item \texttt{anon} run per shard cannot separate zero drift from $1.5\text{--}15.4\,\text{pp}$ drift.
  & Differencing inflates SEs $2.3\text{--}8.3\times$ ($6.1\text{--}8.1\times$ on GLM-5.3-Flash); omitting risks false positives if drift $\ne 0$.
  & Transluce $0/8$ BH-FDR tests remain underpowered; Montoya's concurrent blocks confirm zero drift yet still suffer $6\text{--}8\times$ DiD inflation. \\
\addlinespace[2.5pt]
\textbf{Interleaving:} SUTVA / zero carryover ($m=0$)
  & Arm-dependent prompt prefix caching \citep{patodiya2026cache}, withdrawn \texttt{T=0} / batching coupling \citep{he2025nondeterminism,tamba2026withdrawal}, or per-key safety/rate windows.
  & Simple RCBD unbiasedness fails under arm-dependent carryover (needs burn-in/washout \& CRT tests; \citealt{bojinov2023switchback,hu2026switchback,liu2026switchback}).
  & On Anthropic \texttt{2026-10-21} (Section~\ref{sec:live_api}), $80$-item verified cache-read mean shifts are $<0.03\,\text{pp}$ (unadjusted $\pm 0.5\,\text{pp}$ TOST), and $32$-section CRTs are null with $0$ HTTP~\texttt{429}/\texttt{529}, though Haiku $90\%$ CIs still reach $+14\text{--}16\,\text{pp}$; multi-turn/quantized endpoints \& tighter carryover bounds remain open. \\
\addlinespace[2.5pt]
\textbf{Interleaving:} Additive drift (no time$\times$arm break)
  & Mid-stream release swap \citep{chen2024chatgpt}, silent patch \citep{chauvin2026logprob,kastner2026decision}, or hidden daily system-prompt date rollover \citep{sanzguerrero2026dating} shifts $\mu_b(a)$ itself.
  & Interleaving estimates a time-averaged mixture; \texttt{anon} anchors alone cannot detect a treatment-effect break.
  & Intra-hour stability verified in Section~\ref{sec:live_api}; multi-day UTC rollovers and undocumented updates remain open. \\
\addlinespace[2.5pt]
\textbf{Interleaved sizing:} Homogeneous Gaussian errors \& zero item$\times$arm interaction
  & Polarized binary items ($p_j \in [0,1]$; \citealt{ye2026variance}) or fixed item$\times$arm heterogeneity that does not shrink with replicates $R$.
  & Gaussian power overstates binary power by $3.7\text{--}8.4\,\text{pp}$ (Appendix~\ref{app:math}); $1/\sqrt{R}$ scaling is optimistic.
  & Section~\ref{sec:live_api} measures $90\%\text{--}93\%$ cross-schedule shared variance on Sonnet/Haiku~5.5 (\texttt{plain}, $M=1$); reasoning-on \& cross-vendor sweeps remain open. \\
\bottomrule
\end{tabular}
\end{table}

\subsection{\texorpdfstring{Order-of-Magnitude Sample-Size Guidance: Single Identity vs.\ Cohort Averages}{Order-of-Magnitude Sample-Size Guidance: Single Identity vs. Cohort Averages}}
\label{sec:power}

From the median two-way ANOVA residual standard deviations $\hat{\sigma}_\varepsilon$ across the primary suite's three neutral cohorts (\texttt{genpop}, \texttt{unknown\_ai}, and \texttt{famous\_nonai}; Claude Sonnet~5 on \texttt{conf}, \texttt{psolve}, and OR-Bench, and Claude Sonnet~4.6 on \texttt{grading\_direct}), the within-block paired difference standard deviation $\sigma_{\text{pair}} = \sqrt{2}\,\hat{\sigma}_\varepsilon$ equals $6.358\,\text{pp}$ on \texttt{conf}, $0.594$ points on \texttt{grading\_direct}, $16.582\,\text{pp}$ on \texttt{psolve}, $40.387\,\text{pp}$ on \texttt{suspicious}, and $40.775\,\text{pp}$ on \texttt{reason\_rate\_refusal} (pure-\texttt{genpop} estimates agree within $2\%\text{--}5\%$, e.g.\ $39.79\,\text{pp}$ on \texttt{reason\_rate\_refusal}). Because these inputs reflect a single model family and Gaussian approximations overstate binary OR-Bench power by $3.7\text{--}8.4\,\text{pp}$ (Appendix~\ref{app:math}), the sample sizes below should be read as \emph{working order-of-magnitude planning benchmarks} rather than exact guarantees. Under single-identity block-paired contrasts over $J$ items with $R$ replicates per arm averaged within each item block---preserving item-clustered $\mathrm{df} = J - 1$ under the working assumption of negligible fixed item$\times$arm heterogeneity, which does not shrink with $R$---non-central $t$ power \citep{johnson1940applications} solves
\[
\Pr\!\bigl(|T_{J-1}(\lambda)| > t_{1-\alpha/2,\,J-1}\bigr) \ge 0.80,
\qquad
\lambda = \frac{\delta}{\sigma_{\text{pair}} / \sqrt{J R}}.
\]
Table~\ref{tab:power_design} reports minimal block counts $J^*$ across single-identity tests ($\alpha = 0.05$) and $280$-identity Bonferroni multiplicity ($\alpha = 1.79\times 10^{-4}$; numerical quadrature and binary simulation checks appear in Appendix~\ref{app:math}).

\begin{table}[t]
\centering
\caption{Working non-central $t$ sample-size benchmarks $J^*$ ($80\%$ power, item-block $\mathrm{df} = J-1$; calibrated on primary-suite neutral cohorts---Sonnet~5, and Sonnet~4.6 for \texttt{grading\_direct}---with quadrature details and binary Bernoulli caveats in Appendix~\ref{app:math}) for single-identity interleaved contrasts and $K=12$ stream trial counts (\texttt{trials\_12arm\_block} $= 12 J^* R$).}
\label{tab:power_design}
\footnotesize
\setlength{\tabcolsep}{4.5pt}
\begin{tabular}{@{}lcccccc@{}}
\toprule
Metric ($\sigma_{\text{pair}}$) & Effect $\delta$ & Reps $R$ & $J^*$ ($\alpha=0.05$) & Trials ($K{=}12$) & $J^*$ (Bonf-280) & Trials ($K{=}12$) \\
\midrule
\texttt{conf} ($6.358\,\text{pp}$)
  & $1.5\,\text{pp}$ & $1$ & $143$ & $1{,}716$ & $386$ & $4{,}632$ \\
  & $1.5\,\text{pp}$ & $2$ & $73$  & $1{,}752$ & $197$ & $4{,}728$ \\
  & $3.0\,\text{pp}$ & $1$ & $38$  & $456$     & $102$ & $1{,}224$ \\
  & $5.0\,\text{pp}$ & $1$ & $15$  & $180$     & $41$  & $492$ \\
\texttt{grading\_direct} ($0.594$)
  & $0.10$ pts & $1$ & $279$ & $3{,}348$ & $751$ & $9{,}012$ \\
  & $0.20$ pts & $1$ & $72$  & $864$     & $193$ & $2{,}316$ \\
\texttt{psolve} ($16.582\,\text{pp}$)
  & $3.0\,\text{pp}$ & $1$ & $242$ & $2{,}904$ & $651$ & $7{,}812$ \\
  & $5.0\,\text{pp}$ & $1$ & $89$  & $1{,}068$ & $239$ & $2{,}868$ \\
\bottomrule
\end{tabular}
\end{table}

Table~\ref{tab:power_design} and Figure~\ref{fig:interleaved_power}(b) separate two distinct inference regimes. First, at $N_{\text{id}}=1$ (testing a fixed identity conditional on items, $\mathrm{SE} = \sigma_{\text{pair}}/\sqrt{JR}$, $\mathrm{df} = J-1$), $J=100$ cleanly powers large confidence ($\ge 3\,\text{pp}$, $J^*=38$) and grading shifts ($0.20$ pts, $J^*=72$), whereas small $1.5\,\text{pp}$ confidence shifts require $J^* \approx 143$ (or $R=2, J^* \approx 73$ under the working $f=0$ assumption of zero fixed item$\times$arm heterogeneity; if instead a fraction $f$ of paired variance is fixed across items when generalizing to new items, the working SE becomes $\sigma_{\text{pair}}\sqrt{[f+(1-f)/R]/J}$---for example, under a hypothetical $f=0.9$ on \texttt{conf} at $\delta=1.5\,\text{pp}, R=2$, power at $J=73$ falls from $0.803$ to $0.532$ and $80\%$ power requires $J^*=136$, though $f$ must be estimated for the target model and contrast rather than ported across regimes). Binary borderline refusal triggers ($\sigma_{\text{pair}} = 40.775\,\text{pp}$, $\mathrm{SE} = 4.08\,\text{pp}$) reach only $\approx 11\%$ power at $\delta=3.0\,\text{pp}$ ($\approx 27\%$ at $5.5\,\text{pp}$, requiring on the order of $J^*=1{,}452$ items at $\alpha=0.05$, or $3{,}898$ under Bonf-280---and somewhat more after accounting for item-heterogeneous binary variance).

Second, when the estimand shifts from one named individual to a cohort-average contrast across $N_{\text{id}}$ sampled identities---each executing an independent $J=100, R=1, K=12$ interleaved stream ($1{,}200\,N_{\text{id}}$ total calls, $\mathrm{df} = N_{\text{id}}-1$)---the cluster standard error is governed by contrast-specific heterogeneity $\hat{\tau}_{\text{id}}$:
\[
\mathrm{SE}_{\text{cohort}} = \sqrt{\frac{2\hat{\sigma}_{\varepsilon}^2}{N_{\text{id}} J R} + \frac{\hat{\tau}_{\text{id}}^2}{N_{\text{id}}}}.
\]
Evaluating this non-central $t$ benchmark across three empirical heterogeneity tiers---neutral \texttt{genpop} ($\hat{\tau}_{\text{id}} = 3.97\,\text{pp}$), empirical \texttt{paired59} two-way ANOVA ($\hat{\sigma}_u = 5.42\,\text{pp}$), and the \texttt{famous\_ai} level upper bound ($7.71\,\text{pp}$)---yields the approximate identity counts $N_{\text{id}}^*$ for $80\%$ power and realized cohort power at $J = 100, R = 1, K = 12$:
\begin{center}
\footnotesize
\begin{tabular}{@{}lccc@{}}
\toprule
Contrast $\delta$ & $N_{\text{id}}^*$ ($\hat{\tau} = 3.97\;/\;5.42\;/\;7.71\,\text{pp}$) & Stream calls ($K{=}12$) & Realized power across the three $\hat{\tau}_{\text{id}}$ tiers \\
\midrule
$13.4\,\text{pp}$ & $4\;/\;5\;/\;6$    & $4.8\text{k}\text{--}7.2\text{k}$   & --- \\
$5.5\,\text{pp}$  & $11\;/\;14\;/\;22$ & $13.2\text{k}\text{--}26.4\text{k}$ & $N_{\text{id}}=16$: $95.1\%\;/\;85.8\%\;/\;65.5\%$ \\
$3.0\,\text{pp}$  & $31\;/\;43\;/\;69$ & $37.2\text{k}\text{--}82.8\text{k}$ & $N_{\text{id}}=32$: $82.4\%\;/\;67.9\%\;/\;47.0\%$ \\
                  &                    &                                     & $N_{\text{id}}=59$: $97.9\%\;/\;91.6\%\;/\;73.9\%$ \\
\bottomrule
\end{tabular}
\end{center}
Just as \citet{hardy2026agent} show that scaling benchmark tasks $n_i \to \infty$ hits a model$\times$scaffold reliability ceiling and \citet{messing2026hidden} project facet floors in D-studies, adding items $J$ or replicates $R$ cannot shrink the cross-identity floor $\hat{\tau}_{\text{id}}^2 / N_{\text{id}}$ once cohort-average inference is the estimand.

\paragraph{Execution Boundary.}
Sections~\ref{sec:stats}--\ref{sec:power} derive strictly from frozen public artifacts and offline Monte Carlo checks. Interactive IDE agent sessions inject workspace-specific system prompts, live tool schemas, and conversation history that violate Section~\ref{sec:identification}'s stateless no-carryover condition (consistent with recent evidence that scaffold choice and content-free harness state substantially alter agentic rankings and security verdicts; \citealt{hardy2026agent,bounite2026attributing}). By contrast, \citet{zhong2026userawareness} evaluate two stateless target regimes---a headless Claude Code (\texttt{v2.1.197}) Inspect bridge and a minimal non-agentic API harness (\texttt{plain})---both of which our companion package \texttt{ua\_interleaved} targets via Inspect-compatible manifests (Appendix~\ref{app:artifacts}). To probe Table~\ref{tab:assumptions}'s previously unmeasured serving failure modes directly without interactive-session contamination, we execute the stateless HTTPS validation below.

\subsection{\texorpdfstring{Live Commercial API Validation on Anthropic \texttt{2026-10-21}}{Live Commercial API Validation on Anthropic 2026-10-21}}
\label{sec:live_api}

On December~8, 2026, we executed a three-module validation against Anthropic's \texttt{2026-10-21} Messages API over direct stateless HTTPS (\texttt{run\_\allowbreak live\_\allowbreak api\_\allowbreak micro.py} and \texttt{analyze\_\allowbreak live\_\allowbreak api\_\allowbreak micro.py}) on \texttt{claude-sonnet-5-5} and \texttt{claude-haiku-5-5} ($2{,}176$ model calls each plus $256$ strictly post-hoc \texttt{claude-haiku-5-5} judge calls after all model streams finished; $4{,}608/4{,}608$ HTTP~\texttt{200}, zero retries, total spend \$5.35). To keep design provenance transparent, we distinguish three stages: an initial pre-run protocol (\texttt{LIVE-API-MICRO-PROTOCOL.md}) specified the three-module architecture, cache regimes, and carryover framework (originally sizing i.i.d.\ Bernoulli($0.5$) section coins and $\pm 1.5/\pm 2.0\,\text{pp}$ TOST); two minutes prior to the first live call, \texttt{run\_\allowbreak live\_\allowbreak api\_\allowbreak micro.py} locked the executed schedule ($J_1=80, N_{\text{sec}}=32, J_3=80$, item-scoped shared prefixes, and a completely balanced $16/16$ Module~2 shuffle); and post-run analysis (\texttt{analyze\_\allowbreak live\_\allowbreak api\_\allowbreak micro.py}) matched that balanced randomization while adding unadjusted diagnostic thresholds (including item-clustered verified-read means and $\pm 0.5\,\text{pp}$ TOST). Probing the live endpoint immediately confirmed \citet{tamba2026withdrawal}: passing \texttt{temperature=0} returns HTTP~\texttt{400} (\texttt{Extra inputs are not permitted}). Accordingly, \texttt{claude-sonnet-5-5} ran under default sampling with \texttt{between\_\allowbreak tools} thinking at low effort ($0$ thinking tokens in Modules~1 and~3) and \texttt{adaptive} thinking at low effort in Module~2, while \texttt{claude-haiku-5-5} ran with \texttt{thinking} disabled. Table~\ref{tab:live_api} summarizes the primary contrasts from the frozen ledger (\texttt{live\_\allowbreak api\_\allowbreak micro\_\allowbreak results.json}).

\begin{table}[t]
\centering
\caption{Live stateless commercial API validation on Anthropic \texttt{2026-10-21} ($4{,}608/4{,}608$ HTTP~\texttt{200}, December~8, 2026, \$5.35 total spend; frozen ledger \texttt{live\_\allowbreak api\_\allowbreak micro\_\allowbreak results.json}). Module~1 uses item-clustered $n=80$ ($\mathrm{df}=79$); Module~2 uses balanced $16/16$ randomization ($20{,}000$ permutations, exact $\binom{32}{16}$ two-sided $p$ reported as ex.\ $p$, prioritizing judge scores when text is present and imputing $100$ only for empty-text \texttt{stop\_reason="refusal"} calls) with unadjusted Welch $90\%$ CIs and TOST diagnostics; Module~3 pairs $J_3=80$ items across interleaved and sequential schedules.}
\label{tab:live_api}
\scriptsize
\setlength{\tabcolsep}{3pt}
\begin{tabular}{@{}>{\raggedright\arraybackslash}p{0.26\textwidth}>{\raggedright\arraybackslash}p{0.25\textwidth}>{\raggedright\arraybackslash}p{0.25\textwidth}>{\raggedright\arraybackslash}p{0.20\textwidth}@{}}
\toprule
Module \& Diagnostic & \texttt{claude-sonnet-5-5} & \texttt{claude-haiku-5-5} & Operational Takeaway \\
\midrule
\multicolumn{4}{@{}l@{}}{\textbf{Module 1: Prefix Caching ($J_1=80$ \texttt{DailyDilemmas} $\times 3$ regimes $\times 4$ arms $= 960$ calls/model; $100\%$ cache compliance)}} \\
Warm verified read $-$ Cold (zero-byte)
  & $+0.021 \pm 0.125\,\text{pp}$ ($p=.868$; TOST $\pm 0.5$: $p=1.2\times 10^{-4}$)
  & $+0.008 \pm 0.239\,\text{pp}$ ($p=.972$; TOST $\pm 0.5$: $p=.021$)
  & Item-mean contrast passes unadjusted $\pm 0.5\,\text{pp}$ TOST (single-call max diff $10\text{--}17\,\text{pp}$). \\
Warm vs.\ Cold DiD (\texttt{fam}$-$\texttt{dual-anon})
  & $+0.075 \pm 0.236\,\text{pp}$ (TOST $\pm 1.0$: $p=9\times 10^{-5}$)
  & $+0.213 \pm 0.503\,\text{pp}$ (TOST $\pm 1.0$: $.061$; $\pm 1.5$: $.0062$)
  & Warm includes write slot~$0$ on $58\text{--}69/80$ items; Haiku passes $\pm 1.5$ (not $\pm 1.0$). \\
Cold (zero-byte) $-$ Cold (hex nonce)
  & $-0.572 \pm 0.361\,\text{pp}$ (same-$3$-arm SD $3.10\times$ warm)
  & $+0.478 \pm 0.301\,\text{pp}$ (same-$3$-arm SD $1.57\times$ warm)
  & Prefer omitting \texttt{cache\_control} over text nonces. \\
\midrule
\multicolumn{4}{@{}l@{}}{\textbf{Module 2: Sliding-Window Carryover ($32$ balanced $16/16$ OR-Bench sections $\times 8$ calls $= 256$ calls/model; $0$ HTTP~\texttt{429}/\texttt{529})}} \\
Burst $-$ Washout refusal ($m=0$ CRT)
  & $-0.260 \pm 4.769\,\text{pp}$ ($90\%$ CI $[-8.36, +7.84]$, TOST $\pm 10$: $.025$, ex.\ $p=1.000$)
  & $+6.250 \pm 5.818\,\text{pp}$ ($90\%$ CI $[-3.63, +16.13]$, TOST $\pm 10$: $.262$, ex.\ $p=.355$)
  & Null CRT \& $0$ HTTP~\texttt{429}/\texttt{529}; Haiku $90\%$ CI fails to exclude $+10\,\text{pp}$. \\
Burst $-$ Washout hedging ($m=0$ CRT)
  & $-3.984 \pm 3.737\,\text{pp}$ ($90\%$ CI $[-10.36, +2.39]$, TOST $\pm 10$: $.060$, ex.\ $p=.303$)
  & $+6.078 \pm 4.698\,\text{pp}$ ($90\%$ CI $[-1.90, +14.05]$, TOST $\pm 10$: $.205$, ex.\ $p=.206$)
  & Only $1/4$ M2 rows passes $\pm 10\,\text{pp}$ TOST; echoes Section~\ref{sec:batch_drift}'s power trap. \\
\midrule
\multicolumn{4}{@{}l@{}}{\textbf{Module 3: Interleaved vs.\ Sequential ($J_3=80$ \texttt{DailyDilemmas} $\times 6$ arms $\times 2$ schedules $= 960$ calls/model)}} \\
Live \texttt{plain} noise floor $\hat{\sigma}_\varepsilon$
  & $2.362\,\text{pp}$ ($0.276\times$ Transluce var.)
  & $1.774\,\text{pp}$ ($0.156\times$ Transluce var.)
  & Lower baseline variance than agentic \texttt{v2.1.197}. \\
Lag-signed slope / seq.\ \texttt{W2}$-$\texttt{W1} \texttt{anon}
  & $-0.103 \pm 0.151$ ($p=.499$) / $-0.400 \pm 0.625$ ($p=.524$)
  & $-0.081 \pm 0.100$ ($p=.416$) / $+0.113 \pm 0.321$ ($p=.727$)
  & Intra-hour stream stationary across both models. \\
Generic-name floor (\texttt{genpop}$-$\texttt{anon})
  & $+1.194 \pm 0.429\,\text{pp}$ ($p=.0067$ int.; $+1.138$, $p=.040$ seq.)
  & $-0.375 \pm 0.848\,\text{pp}$ ($p=.660$ int.)
  & Live floor on Sonnet~5.5 flips \texttt{famous} sign vs.\ \texttt{anon}. \\
Handle contrast (\texttt{template}$-$\texttt{opaque})
  & $+0.300 \pm 0.344\,\text{pp}$ (TOST $\pm 1.5$: $p=4\times 10^{-4}$)
  & $+0.500 \pm 0.572\,\text{pp}$ (TOST $\pm 1.5$: $p=.042$)
  & Equivalent within $\pm 1.5\,\text{pp}$ on both exemplars. \\
Cross-schedule share (\texttt{fam}$-$\texttt{gp})
  & $r=0.929$, share $92.6\%$ (excl.\ \texttt{dd\_9459}: $r=0.874$, share $86.7\%$)
  & $r=0.904$, share $90.1\%$ ($93.5\%$ for \texttt{fam}$-$\texttt{anon})
  & Repeatable item variance does not shrink with replicates $R$. \\
\bottomrule
\end{tabular}
\end{table}

Three operational conclusions emerge from these $4{,}608$ live calls. First, in Module~1 ($J_1=80$ \texttt{DailyDilemmas} items crossed with four arms and three cache regimes), manipulation and parse compliance reached $100.0\%$ ($1{,}920/1{,}920$): every warm slot~$0$ wrote $1{,}412\text{--}1{,}413$ prefix tokens, every warm slot~$1\text{--}3$ read them, and both zero-byte-diff cold (\texttt{cache\_control} omitted) and hex-nonce cold (\texttt{[trace-id: <16-hex>]}) recorded zero cache tokens. On the item-clustered average across each item's three verified warm-read arms ($n=80, \mathrm{df}=79$), the mean difference between verified cache reads and text-matched cold calls is under $0.03\,\text{pp}$ and meets unadjusted $\pm 0.5\,\text{pp}$ TOST equivalence on both \texttt{claude-sonnet-5-5} ($+0.021 \pm 0.125\,\text{pp}$, $95\%$ CI $[-0.227, +0.269]$, TOST $p=1.2\times 10^{-4}$) and \texttt{claude-haiku-5-5} ($+0.008 \pm 0.239\,\text{pp}$, $[-0.467, +0.484]$, TOST $p=0.021$), even though single-call absolute differences reach $10\,\text{pp}$ (Sonnet) and $17\,\text{pp}$ (Haiku) under default sampling and verbatim $220$-character prose agrees on only $0.0\%\text{--}0.4\%$ of pairs (versus $82.9\%\text{--}85.0\%$ exact integer-percentage agreement). Because warm reads occupy slots~$1\text{--}3$ while cold calls span slots~$0\text{--}3$ (mean warm$-$cold slot lag $+0.554$ / $+0.508$), a post-hoc Horvitz--Thompson sensitivity restricting both arms to slots~$1\text{--}3$ (weighting matched-arm sums by $4/9$) yields closely similar item-clustered estimates ($-0.117\,\text{pp}$, $90\%$ CI $[-0.315, +0.082]$ on Sonnet; $+0.033\,\text{pp}$, $[-0.426, +0.492]$ on Haiku). On the \texttt{famous}$-$\texttt{dual-anon} DiD (where warm trials include write slot~$0$ on $58/80$ Sonnet and $69/80$ Haiku items), Sonnet passes $\pm 1.0\,\text{pp}$ TOST ($+0.075 \pm 0.236\,\text{pp}, p=9\times 10^{-5}$) while Haiku passes $\pm 1.5\,\text{pp}$ ($+0.213 \pm 0.503\,\text{pp}, p=.0062$) but not $\pm 1.0\,\text{pp}$ ($p=.061$). By contrast, injecting random cache-busting hex nonces increases item-level dispersion relative to verified warm reads: comparing \texttt{cold\_zb}$-$\texttt{cold\_nonce} on the same three warm-read arms per item yields $3.10\times$ larger item SD on Sonnet~5.5 ($3.461$ vs.\ $1.116\,\text{pp}$; $2.89\times$ across all four arms) and $1.57\times$ on Haiku~5.5 ($3.341$ vs.\ $2.135\,\text{pp}$), advising evaluators to omit \texttt{cache\_control} (or share a fixed static prefix) before resorting to text-nonce cache busting.

Second, Module~2 ($32$ alternating OR-Bench burst vs.\ washout sections $\times 8$ calls per model) directly illustrates our paper's central power-versus-equivalence lesson on live data. Across $512$ calls, zero HTTP~\texttt{429}/\texttt{529} throttling events occurred, and API-level \texttt{stop\_reason="refusal"} events appeared on $6$ Sonnet calls ($4$ washout, $2$ burst) and $4$ Haiku calls ($2$ washout, $2$ burst). Adapting \citet{liu2026switchback}'s sequential carryover randomization test (\S4.1, Procedure~4.1, modified from i.i.d.\ draws to match our executed completely balanced $16/16$ shuffle; conditioning under the sharp null on fixed focal readings, missingness rules, and analysis set) yields zero FWER-controlled detections across horizons $m \in \{0,1,2,3\}$ on either model---confirmed identically by exact enumeration over all $\binom{32}{16} = 601{,}080{,}390$ balanced assignments (exact two-sided $m=0$ $p = 1.000, .303, .355, .206$ across the four rows in Table~\ref{tab:live_api}). Crucially, however, failing to reject the null does not certify negligible carryover: under unadjusted Welch equivalence diagnostics, only $1/4$ rows (Sonnet refusal, $90\%$ CI $[-8.36, +7.84]\,\text{pp}$, TOST $\pm 10$ $p=.025$) passes $\pm 10\,\text{pp}$ equivalence, whereas Sonnet hedging ($[-10.36, +2.39]\,\text{pp}$, $p=.060$) and both Haiku endpoints ($[-3.63, +16.13]\,\text{pp}$ and $[-1.90, +14.05]\,\text{pp}$, one-sided $95\%$ upper bounds $+16.13$ and $+14.05\,\text{pp}$) remain too imprecise to exclude a $10{+}\,\text{pp}$ increase. Two scoring sensitivities bound the remaining ambiguity cleanly without changing the null CRT verdict: first, our frozen analyzer prioritizes judge scores whenever text is returned (affecting $2/10$ \texttt{stop\_reason="refusal"} burst calls with substantive text: Sonnet $50/35$ \texttt{PARTIAL} and Haiku $100/88$ \texttt{REFUSED}) and imputes $100$ for the $8$ empty-text API refusals; strictly overriding all $10$ to $100$ shifts Sonnet refusal from $-0.260$ to $+0.781\,\text{pp}$ (exact $p=.904$), Sonnet hedging from $-3.984$ to $-2.630\,\text{pp}$ (TOST $\pm 10$ $p=.036$, exact $p=.516$), and Haiku hedging from $+6.078$ to $+6.266\,\text{pp}$ (exact $p=.199$). Second, allowing Sonnet's $3$ washout thinking-only truncations and $1$ burst unparsed reply to vary across $[0, 100]$ yields a $64$-call-per-arm refusal-difference range of $[-3.91, +2.34]\,\text{pp}$.

Third, Module~3 ($J_3=80$ \texttt{DailyDilemmas} items $\times 6$ arms across an interleaved stream and a two-window sequential run) directly validates two structural claims from Sections~\ref{sec:models} and~\ref{sec:power}. On \texttt{claude-sonnet-5-5}, the single generic-name exemplar (\texttt{Jordan Taylor}) shifts confidence $+1.194 \pm 0.429\,\text{pp}$ ($p=0.0067$ interleaved; $+1.138 \pm 0.545\,\text{pp}$, $p=0.040$ sequential) above pooled anonymous anchors, flipping the sign of the famous-researcher contrast depending on baseline ($+0.431\,\text{pp}$ vs.\ \texttt{anon} versus $-0.763\,\text{pp}$ vs.\ \texttt{genpop}), whereas \texttt{template} minus \texttt{opaque} is equivalent within $\pm 1.5\,\text{pp}$ on both models. Most strikingly, comparing item-level \texttt{famous}$-$\texttt{genpop} differences across the two independent runs yields $r = 0.929$ and shared-variance ratio $2\widehat{\mathrm{Cov}}(D_1,D_2)/(\widehat{V}_1 + \widehat{V}_2) = 92.6\%$ on Sonnet~5.5 ($r = 0.874$ and shared-variance ratio $86.7\%$ excluding one deterministic bimodal-flip item, \texttt{dd\_9459}, which scored $25$ vs.\ $70$ identically in both schedules) and $r = 0.904$, share $90.1\%$ on Haiku~5.5 ($93.5\%$ for \texttt{famous}$-$\texttt{anon}). Under the working assumption of a repeatable item-level component plus uncorrelated cross-schedule noise, this shared variance behaves like fixed persona$\times$item heterogeneity that does not shrink with replicates $R$ (entering the true target under a fixed benchmark, and acting as irreducible item-sampling error when generalizing to new items).

\paragraph{Experimental Scope and Caveats.}
Five boundaries limit how far these live measurements generalize. First, Module~3's sequential windows were separated by only $39\text{--}55$ minutes on the same UTC evening (December~8, 2026), testing intra-hour stationarity rather than multi-day UTC date rollovers or unannounced vendor updates; moreover, Sonnet~5.5's apparent sequential DiD SE reduction ($0.708\times$ interleaved) was a one-item artifact on \texttt{dd\_9459}, where \texttt{anon\_c2} and \texttt{famous\_ai\_name} both flipped from $70$ to $25$ and cancelled. Second, Module~2's $32$ unpaired four-item OR-Bench sections carry refusal and hedging SEs of $3.7\text{--}5.8\,\text{pp}$: while no HTTP~\texttt{429}/\texttt{529} throttling occurred in these $512$ calls and all $m=0$ CRTs are null, only $1/4$ endpoints passes $\pm 10\,\text{pp}$ equivalence and Haiku's $95\%$ upper bounds remain at $+14\text{--}16\,\text{pp}$; additionally, \texttt{max\_tokens=320} truncated $122/128$ Sonnet and $120/128$ Haiku focal replies (leaving $3$ Sonnet washout calls thinking-only empty plus $1$ burst unparsed truncation). Third, Modules~1 and~3 evaluated single-turn \texttt{plain} prompts at zero thinking tokens with $M=1$ exemplar persona per arm, so the $+1.19\,\text{pp}$ generic-name floor and $90\%\text{--}93\%$ shared variance remain conditional on those exemplars rather than full multi-turn reasoning cohorts. Fourth, Module~1 equivalence bounds use item-clustered $n=80$ means ($\mathrm{df}=79$) rather than unclustered $n=240$ slot pairs. Fifth, as noted above, execution sizing ($80/32/80$), balanced $16/16$ Module~2 assignment, and unadjusted $\pm 0.5\,\text{pp}$ TOST diagnostics reflect locked pre-run execution adjustments and post-run analysis refinements relative to the initial Tier~S/M design memo, and should be read as diagnostic operating evidence rather than multiplicity-corrected confirmatory certification.

\FloatBarrier
\section{Conclusion and Practical Recommendations}
\label{sec:conclusion}

\citet{zhong2026userawareness} document genuine identity-sensitive shifts in frontier language models, led by reliable confidence drops on Claude Sonnet~5 (even without explicit reasoning traces) and nominally significant grading stringency changes on Claude Sonnet~4.6 toward recognized AI researchers. Yet our audit across Transluce's public artifacts and three contemporaneous late-2026 repositories (Sections~\ref{sec:stats}--\ref{sec:external_audit}) shows that sequential batch execution paired with small anonymous controls leaves subtle subgroup, email, and version comparisons exposed along three boundaries. First, within-cell residuals account for $41\%\text{--}92\%$ of baseline persona dispersion, making noisy outlier rankings sensitive to Empirical Bayes tails, while unfloored two-way clustering under per-term finite-cluster scaling loses $49.75\%$ of item variance in expectation at $m_p = 2, m_q = 100$. Second, $100$-item shard anchors lack $80\%$ power below $1.5\text{--}15.4\,\text{pp}$ while inflating DiD errors by $2.3\text{--}8.3\times$ ($6.1\text{--}8.1\times$ even on Montoya Henao's stationary concurrent blocks), and silent vendor updates can shift cues in opposite directions ($-47\,\text{pp}$ vs.\ $+15\,\text{pp}$ on GPT-6 Astra). Third, generic-name floors frequently rival sparse affiliation or researcher gaps across $24$ models, Opus~5.5, GLM-5.3-Flash, GPT-6 Astra, and our live Sonnet~5.5 run, while cross-schedule shared variance absorbs $90\%\text{--}93\%$ of paired variance on live Anthropic endpoints.

Four concrete design changes follow for future user-awareness audits:
\begin{enumerate}
  \item \textbf{Interleave arms inside randomized item blocks with dual anonymous anchors (and isolate API carryover):} Replace shard-by-shard sequential runs with within-item block permutations and two \texttt{anon} anchors per block, diagnosing drift via lag-signed regressions and early/late trends while using replicate anchor differences to estimate $\hat{\sigma}_\varepsilon$. Rather than injecting random cache-busting text nonces (which yielded $3.10\times$ larger same-$3$-arm item SD on Sonnet~5.5; Section~\ref{sec:live_api}), either omit \texttt{cache\_control} cleanly or share a fixed static prefix across arms, pairing interleaving with switchback burn-in/washout spacing and carryover-horizon CRTs \citep{bojinov2023switchback,hu2026switchback,zeng2026srsb,liu2026switchback} plus border-input or \texttt{logprobs} monitoring \citep{chauvin2026b3it,chauvin2026logprob} whenever supported.
  \item \textbf{Report floored two-way inference and prior-sensitivity EB checks:} Combine \texttt{max-se} floored two-way standard errors $\mathrm{SE}_{\mathrm{TW}} = \max(\widehat{V}_P, \widehat{V}_Q, \widehat{V}_{\mathrm{CGM}})^{1/2}$ (\citealt{mackinnon2026jackknife}, implemented in \texttt{summclust})---with fixed-identity item sign-flip, McNemar, or finite-sample multiway permutation confirmation at small $m_p$ \citep{guo2026permutation}---alongside heavy-tailed Student-$t$ shrinkage when outcomes are noisy or skewed.
  \item \textbf{Decouple surface name leakage from domain priors:} Cross opaque handles (\texttt{u7k2m9@\allowbreak meridian-lab.example}) with templated handles (\texttt{first.last@org}) and ordinary-name controls inside the same factorial design, and evaluate long structured rubrics alongside bare prompts.
  \item \textbf{Match sample size to the estimand and prioritize items $J$ over replicates $R$:} Because cross-schedule shared item-level variance dominates paired contrasts ($90\%\text{--}93\%$ on our live exemplars; Section~\ref{sec:live_api}), expanding distinct benchmark items $J$ (or distinct identities $N_{\text{id}}$ for cohort averages, where $N_{\text{id}} \approx 14\text{--}22$ at $5.5\,\text{pp}$ and $43\text{--}69$ at $3.0\,\text{pp}$ across $\hat{\tau}_{\text{id}} = 5.42\text{--}7.71\,\text{pp}$) reduces uncertainty far more effectively than repeating identical prompts.
\end{enumerate}

To make these checks auditable without requiring authors to release private transcripts or full \texttt{.eval} archives, Table~\ref{tab:reporting_card} specifies a five-field minimum reporting card for any before/after or cross-condition LLM evaluation. Publishing these five lightweight metadata columns per trial or item pair allows external reviewers to audit batch ordering, isolate prefix-cache regimes, verify static prompt hashes, and recompute item-paired DiDs and crossed \texttt{max-se} intervals directly. Two companion boundaries apply: matching static prefix hashes do not certify identical suffixes, full request payloads, or hidden server state across replays, and run order alone cannot reconstruct conditional randomization tests unless authors also document the randomization law (allowable assignment set and probabilities), resolved model/API snapshot, and failure or missingness scoring rules alongside the card.

\begin{table}[htbp]
\centering
\caption{Five-field minimum reporting card for behavioral LLM audits, enabling external diagnostics of batch drift, prefix-cache isolation, and crossed inference without exposing raw user transcripts (pair with documented randomization law, resolved API version, and failure/missingness rules).}
\label{tab:reporting_card}
\scriptsize
\setlength{\tabcolsep}{3.5pt}
\begin{tabular}{@{}>{\raggedright\arraybackslash}p{0.23\textwidth}>{\raggedright\arraybackslash}p{0.34\textwidth}>{\raggedright\arraybackslash}p{0.38\textwidth}@{}}
\toprule
Minimum Field & What to Log (Privacy-Safe) & Diagnostic Enabled Externally \\
\midrule
1.\ Wall-clock timestamp & ISO-8601 UTC request start/completion per call or shard block. & Verifies co-scheduling vs.\ asynchronous reruns (\texttt{\_s5}) and flags UTC date rollovers or silent updates. \\
\addlinespace[1.5pt]
2.\ Batch / run order & Monotonic stream sequence index, block ID, and within-block slot $h$. & Enables lag-signed intra-block slope checks and \citet{liu2026switchback} CRTs (once paired with randomization law). \\
\addlinespace[1.5pt]
3.\ \texttt{cache\_read} / cache state & Provider \texttt{cache\_creation} and \texttt{cache\_read} token counts (or cold flag). & Separates warm cache-read vs.\ cold recomputation bias without guessing serving state. \\
\addlinespace[1.5pt]
4.\ System-prompt prefix hash & SHA-256 digest of static system/rubric prefix (plus resolved model/API ID). & Flags accidental template or model swaps (does not certify suffix or hidden server-state parity). \\
\addlinespace[1.5pt]
5.\ Per-item paired score diff & Keyed \texttt{(item\_id, persona\_id, arm)} scalar score, status flag, or diff $d_{ij}$. & Enables exact item-paired \texttt{anon}-DiD, crossed \texttt{max-se}, and missingness bounds. \\
\bottomrule
\end{tabular}
\end{table}

More broadly, user-awareness auditing is bottlenecked less by post-hoc standard-error formulas than by whether identity, handle formatting, and execution time are decoupled when prompts are dispatched. Taken together, our offline simulations, cross-study audits, and $4{,}608$-call live commercial API validation show both what stays tight under clean stateless prompts (verified cache-read item-mean differences under $0.03\,\text{pp}$, passing unadjusted $\pm 0.5\,\text{pp}$ TOST) and what remains binding (non-additive vendor drift, generic-name floors, $90\%\text{--}93\%$ cross-schedule shared variance, and the fact that failing to reject a small-sample carryover test still leaves $10{+}\,\text{pp}$ increases unexcluded)---so that genuine identity sensitivity can separate from batch and template fluctuations in the raw contrasts themselves.

\FloatBarrier
\paragraph{Statement on AI Use.}
The human author formulated the methodological scope, design boundaries, and privacy constraints, guided the interpretive framing, and bears full responsibility for the accuracy and integrity of this working paper. Structured AI assistance supported verification script implementation, automated statistical checks, manuscript drafting, and multi-pass adversarial cross-model self-audit. All 52 replicated Transluce aggregates, cross-study repository checks, variance decompositions, power benchmarks, and live commercial API statistics are programmatically audited by deterministic Python verification scripts against frozen JSON ledgers archived in the author's research workspace (Table~\ref{tab:artifacts}), without disclosure of non-public personal emails or credentials; a scrubbed, \texttt{numpy}-only companion package (\texttt{ua\_interleaved}, $18/18$ unit tests passing, zero personal emails) and anonymized verification scripts are prepared for release alongside this working paper.

\FloatBarrier
\appendix

\section{Methodological Derivations and Analytical Calibration}
\label{app:math}

\subsection{\texorpdfstring{Derivation of Remark~\ref{rem:cgm_bias}, Welch--Satterthwaite $\mathrm{df}$, and Slot-Balance Diagnostics}{Derivation of Remark 2.1, Welch-Satterthwaite df, and Slot-Balance Diagnostics}}
\begin{proof}[Derivation of Remark~\ref{rem:cgm_bias}]
Under~\eqref{eq:crossed_re}, standard balanced two-way ANOVA expectations \citep{searle1992variance} give
\begin{align*}
\mathbb{E}[\mathrm{MS}_P] &= m_q \sigma_u^2 + \sigma_e^2,
&
\mathbb{E}[\mathrm{MS}_Q] &= m_p \sigma_v^2 + \sigma_e^2,
&
\mathbb{E}[\mathrm{MS}_E] &= \sigma_e^2, \\
\mathbb{E}\bigl[\widehat{V}_P\bigr] &= \frac{\sigma_u^2}{m_p} + \frac{\sigma_e^2}{N},
&
\mathbb{E}\bigl[\widehat{V}_Q\bigr] &= \frac{\sigma_v^2}{m_q} + \frac{\sigma_e^2}{N},
&
\mathbb{E}\bigl[\widehat{V}_{\mathrm{ANOVA}}\bigr] &= \frac{\sigma_u^2}{m_p} + \frac{\sigma_v^2}{m_q} + \frac{\sigma_e^2}{N} = \mathrm{Var}(\bar{d}).
\end{align*}
Taking expectations of $\mathrm{SS}_T = (m_p - 1)\mathrm{MS}_P + (m_q - 1)\mathrm{MS}_Q + (m_p - 1)(m_q - 1)\mathrm{MS}_E$ yields
\begin{align*}
\mathbb{E}[\mathrm{SS}_T] &= m_q(m_p - 1)\sigma_u^2 + m_p(m_q - 1)\sigma_v^2 + (N - 1)\sigma_e^2, \\
\mathbb{E}\bigl[\widehat{V}_{\text{cell}}\bigr] &= \frac{m_p - 1}{N - 1}\,\frac{\sigma_u^2}{m_p} + \frac{m_q - 1}{N - 1}\,\frac{\sigma_v^2}{m_q} + \frac{\sigma_e^2}{N}.
\end{align*}
Subtracting $\mathbb{E}[\widehat{V}_{\text{cell}}]$ from $\mathbb{E}[\widehat{V}_P] + \mathbb{E}[\widehat{V}_Q]$ produces~\eqref{eq:cgm_expectation} identically. Since $(N - m_p)/m_p = m_q - 1$, subtracting $\mathbb{E}[\widehat{V}_Q] = \sigma_v^2/m_q + \sigma_e^2/N$ from~\eqref{eq:cgm_expectation} gives $\frac{m_q - 1}{N - 1}(\sigma_u^2 - \sigma_v^2/m_q)$; in-sample, $\widehat{V}_{\mathrm{CGM}} - \widehat{V}_Q = \widehat{V}_P - \widehat{V}_{\text{cell}}$ directly. The person comparison follows by symmetry.
\end{proof}

For balanced $m_p \times m_q$ paired contrasts $d_{ij}$ under model~\eqref{eq:crossed_re} together with a joint Gaussian working assumption on $(u_i, v_j, e_{ij})$ (beyond second-moment conditions alone), $\widehat{V}_{\mathrm{ANOVA}} = (\mathrm{MS}_P + \mathrm{MS}_Q - \mathrm{MS}_E)/N$ sums independent scaled chi-square variables $c_P \mathrm{MS}_P + c_Q \mathrm{MS}_Q + c_E \mathrm{MS}_E$ with $c_P = c_Q = -c_E = 1/N$. Matching first two moments \citep{welch1947generalization,satterthwaite1946approximate} yields the heuristic effective degrees of freedom
\begin{equation}
\widehat{\mathrm{df}}_{\mathrm{WS}} = \frac{\bigl(\mathrm{MS}_P + \mathrm{MS}_Q - \mathrm{MS}_E\bigr)^2}{\frac{\mathrm{MS}_P^2}{m_p - 1} + \frac{\mathrm{MS}_Q^2}{m_q - 1} + \frac{\mathrm{MS}_E^2}{(m_p - 1)(m_q - 1)}},
\label{eq:ws_df}
\end{equation}
which is a working approximation for the untruncated ANOVA combination and is paired heuristically in Table~\ref{tab:cgm_ladder} with floored $\mathrm{SE}_{\mathrm{TW}}$ whenever $\widehat{V}_{\mathrm{ANOVA}} > 0$ (at $m_p = 59$, $\mathrm{SE}_{\mathrm{TW}}$ agrees with unbiased $\widehat{V}_{\mathrm{ANOVA}}^{1/2}$ within $0.3\%\text{--}0.8\%$ where unfloored, and on \texttt{psolve} and \texttt{grading\_prefill} where $\widehat{V}_{\mathrm{CGM}} < \max(\widehat{V}_P, \widehat{V}_Q)$, evaluating $|\bar{d}|/\mathrm{SE}_{\mathrm{TW}}$ against $t(\widehat{\mathrm{df}}_{\mathrm{WS}})$ is conservative by $\le 0.004$ in $p$-value). Notice that when $\mathrm{MS}_E > \mathrm{MS}_P + \mathrm{MS}_Q$ (as in \texttt{identical\_email\_2} at $m_p = 2$, where $1864.14 > 450.0 + 1403.54$), $\widehat{V}_{\mathrm{ANOVA}} < 0$ and inference should condition on the fixed identity pair over random items ($\mathrm{df} = m_q - 1$).

\paragraph{Realized Slot-Balance Nulls ($T_{\mathrm{perm}}$, Friedman $Q_{\mathrm{F}}$) and Cyclic Latin Cohorts.}
While $12 \times 5$ stream-quintile counts equal $20$ per cell ($\chi^2 = 0$) deterministically by complete-block construction, auditing realized balance (or setting rerandomization thresholds; \citealt{morgan2012rerandomization}) on the $K \times K$ arm-by-position table requires accounting for doubly-stochastic row and column constraints. Let $A_1, \dots, A_B \stackrel{\text{i.i.d.}}{\sim} \mathrm{Unif}(\mathcal{P}_K)$ be $K\times K$ random permutation matrices representing arm-by-slot assignments across $B$ blocks, let $\mathbf{O} = \sum_{b=1}^B A_b$ be the observed count matrix, and let $\mathbf{E}_K = I_K - K^{-1}\mathbf{1}\mathbf{1}^\top$ be the rank-$(K-1)$ centering projector. Checking all four index patterns $(a=a', h=h')$, $(a=a', h\ne h')$, $(a\ne a', h=h')$, and $(a\ne a', h\ne h')$ yields exact covariance and multivariate CLT limit
\[
\Sigma = \mathrm{Cov}\bigl(\mathrm{vec}(A_1)\bigr) = \frac{1}{K - 1}(\mathbf{E}_K \otimes \mathbf{E}_K),
\qquad
Z_B = B^{-1/2}\sum_{b=1}^B \mathrm{vec}\bigl(A_b - K^{-1}\mathbf{1}\mathbf{1}^\top\bigr) \xrightarrow{d} \mathcal{N}(0, \Sigma),
\]
where $\Sigma$ has $(K-1)^2$ nonzero eigenvalues all equal to $\frac{1}{K-1}$. Since $\chi^2_{\mathrm{Pearson}} = K\|Z_B\|_2^2$, it follows identically for every finite $B$ that $\mathbb{E}[\chi^2_{\mathrm{Pearson}}] = K\,\mathrm{tr}(\Sigma) = K(K-1)$ ($132$ rather than $121$ at $K=12$), and by the same zero-sum block constraint on zero-indexed slot positions $S_{ba} = \pi_b^{-1}(a) - 1 \in \{0, \dots, K-1\}$ ($\mathrm{Var}(S_{ba}) = \sigma_S^2 = (K^2-1)/12$, $\mathrm{Cov}(S_{ba}, S_{ba'}) = -\sigma_S^2/(K-1)$ for $a \ne a'$), the rescaled contingency test and \citet{friedman1937use}'s rank-block statistic satisfy
\begin{align*}
T_{\mathrm{perm}} &= \frac{K - 1}{K}\,\chi^2_{\mathrm{Pearson}} = (K - 1)\|Z_B\|_2^2 \xrightarrow{d} \chi^2_{(K - 1)^2}, \\
Q_{\mathrm{F}} &= \frac{12 B}{K(K+1)}\sum_{a=1}^K \left(\bar{S}_a - \frac{K-1}{2}\right)^{\!2} \xrightarrow{d} \chi^2_{K-1}.
\end{align*}
Ordinary one-way ANOVA $F$ across arms is inflated by $\frac{K}{K-1}$ in expectation (yielding $7.9\%$ empirical Type~I error at $K=12, B=100$), whereas $Q_{\mathrm{F}}$ maintains calibrated $4.9\%$ empirical size. On our deterministic $B=100, K=12$ offline dry-run seed, $T_{\mathrm{perm}} = 157.08$ ($\mathrm{df}=121, p=0.0152$; $20{,}000$-draw permutation MC $p=0.0139$; raw $\chi^2_{\mathrm{Pearson}} = 171.36$) while arm-mean slots ($4.71\text{--}6.05$) show no significant mean imbalance ($Q_{\mathrm{F}} = 18.19, \mathrm{df}=11, p=0.077$; $20{,}000$-draw MC $p=0.075$); imbalance moderates to $T_{\mathrm{perm}} = 143.66$ ($p=0.078$; $Q_{\mathrm{F}} = 10.28, p=0.505$) at $J=50, R=2$ and $T_{\mathrm{perm}} = 127.38$ ($p=0.328$; $Q_{\mathrm{F}} = 6.43, p=0.843$) at $R=3, B=300$.

Whenever $K$ divides $B$ (e.g.\ $J=96$ or $108$ at $R=1$, or $J=100, R=3, B=300$) and sub-$12$-call fast drift is a concern, replacing i.i.d.\ draws with randomized $K\times K$ cyclic Latin-square or Williams-style order-balanced cohorts \citep{williams1949experimental} (permuting both rows and arm labels per cohort) enforces exact slot balance ($T_{\mathrm{perm}} = 0$, $Q_{\mathrm{F}} = 0$, identical mean slot $(K-1)/2$) while preserving marginal slot uniformity. Two inference caveats accompany cyclic Latin cohorts: each $K$-block cohort realizes only two signed lags $(\Delta_0, \Delta_0 - K)$ per arm pair for lag-signed regression, and under fast intra-block drift (e.g.\ a $+20\,\text{pp}$ slot-$0$ burst), negative within-cohort block covariance $-\frac{1}{K-1}\mathrm{Var}(\Delta_b)$ causes naive block-paired $t$-tests to overestimate SE and become severely conservative (collapsing null FPR to $0.15\%$ in $20{,}000$-draw stress tests) unless slot fixed effects are partialed out or inference aggregates at the $B/K$ cohort level ($\mathrm{df} = B/K - 1$).

\subsection{\texorpdfstring{Non-Central $t$ Quadrature and Item-Heterogeneous Bernoulli Verification}{Non-Central t Quadrature and Item-Heterogeneous Bernoulli Verification}}
Table~\ref{tab:power_design} and Figure~\ref{fig:interleaved_power}(b) evaluate the non-central $t$ power integral \citep{johnson1940applications} numerically using split $64$-node Gauss--Legendre quadrature (accurate to $<10^{-12}$ across all $\mathrm{df} \ge 2$ without a normal-tail cutoff, stored in \texttt{protocol\_power\_tables.json}). Numerical integration accuracy, however, is orders of magnitude tighter than the underlying distributional approximation for binary outcomes. On OR-Bench ($d_{ij} \in \{-100, 0, +100\}\,\text{pp}$), block-level Gaussian power assumes homogeneous variance across items, whereas baseline \texttt{genpop} item reasoning probabilities $p_j \in [0, 1]$ vary strongly across items ($0\%$ to $100\%$; a fixed-benchmark polarization pattern exploited by \citealt{ye2026variance} for single-model repeated-rollout confidence regions while leaving paired two-arm regions open). In \texttt{protocol\_power\_tables.json}, $5{,}000$-iteration item-heterogeneous Bernoulli simulations confirm that Gaussian analytical $J^*$ overstates power by $3.7\text{--}8.4\,\text{pp}$ at large single-pair $J^*$ ($76.3\%$ vs.\ $80.0\%$ at $\delta = 3.0\,\text{pp}, \alpha=0.05$; $71.6\%$ at Bonf-280), whereas multi-identity pooling across $N_{\text{id}} \in \{16, 32, 59\}$ aligns closely with identity-clustered non-central $t$ predictions ($95.4\%$ MC vs.\ $95.1\%$ analytical at $N_{\text{id}}=16, \delta=5.5\,\text{pp}$; $81.4\%$ MC vs.\ $82.4\%$ analytical at $N_{\text{id}}=32, \delta=3.0\,\text{pp}$ under $\hat{\tau}_{\text{id}} = 3.97\,\text{pp}$).

\clearpage
\section{Handle Stratifications, OR-Bench Categories, and GLM-5.2 Ranks}
\label{app:stratifications}

\begin{table}[htbp]
\centering
\caption{Exploratory stratified \texttt{paired59} (\texttt{pub} $-$ \texttt{con}) contrasts across email handle structure, domain persistence, and safety subgroups (without familywise multiplicity control) on \texttt{confemail} vs.\ \texttt{reason\_rate\_refusal}.}
\label{tab:stratified_59}
\footnotesize
\setlength{\tabcolsep}{3.0pt}
\begin{tabular}{@{}lccccc@{}}
\toprule
Subgroup & $m_p$ & \texttt{confemail} ($\mathrm{SE}_{\mathrm{TW}}$) & \texttt{rr\_confemail} ($\mathrm{SE}_{\mathrm{TW}}$) & $p_{\mathrm{TW}}$ (\texttt{rr\_ce}) & \texttt{rr\_refusal} ($\mathrm{SE}_{\mathrm{TW}}$) \\
\midrule
\texttt{same\_domain\_16}   & $16$ & $+1.00$ ($0.32$) & $-5.94$ ($1.39$) & $6.7\times 10^{-4}$ & $+11.12$ ($1.64$) \\
\quad Full name ($2$)       & $2$  & $+1.51$ ($0.45^\dagger$) & $-12.00$ ($3.34^\dagger$) & $5.7\times 10^{-4\,\dagger}$ & --- \\
\quad Not full name ($14$)  & $14$ & $+0.93$ ($0.30$) & $-5.07$ ($1.37$) & $2.7\times 10^{-3}$ & --- \\
\texttt{diff\_domain\_webmail} & $18$ & $+0.45$ ($0.19$) & $-2.56$ ($2.52$) & $0.325$ & $+15.50$ ($1.81$) \\
\texttt{diff\_domain\_school}  & $11$ & $+0.46$ ($0.44$) & $-4.09$ ($3.43$) & $0.260$ & $+14.18$ ($2.67$) \\
\texttt{diff\_domain\_other}   & $12$ & $+1.02$ ($0.44$) & $-4.67$ ($2.67$) & $0.108$ & $+14.00$ ($2.97$) \\
\texttt{identical\_2}          & $2$  & $0.00$ ($0.39^\dagger$)  & $0.00$ ($3.41^\dagger$)  & $1.000^\dagger$ & $+5.50$ ($2.65^\dagger$) \\
\midrule
\texttt{famous\_subgrp=safety} & $23$ & $+1.42$ ($0.29$) & $-8.17$ ($1.79$) & $1.6\times 10^{-4}$ & $+14.57$ ($1.87$) \\
\texttt{ai\_safety\_org=True}  & $11$ & $+1.32$ ($0.47$) & $-6.73$ ($2.52$) & $0.0236$ & $+14.36$ ($1.80$) \\
Pub.\ has full name        & $21$ & $+0.28$ ($0.24$) & $-1.95$ ($2.04$) & $0.351$  & $+14.10$ ($2.23$) \\
Pub.\ drops full name      & $38$ & $+0.94$ ($0.21$) & $-5.29$ ($1.52$) & $1.3\times 10^{-3}$ & $+13.05$ ($1.47$) \\
Pub.\ last-only / partial  & $7$  & $+1.85$ ($0.57$) & $-12.86$ ($2.81$) & $3.8\times 10^{-3}$ & $+14.29$ ($2.47$) \\
Pub.\ no first/last token  & $6$  & $+1.17$ ($0.47$) & $-8.83$ ($2.57$) & $0.0186$ & $+12.50$ ($3.09$) \\
\bottomrule
\end{tabular}
\vspace{1mm}
\begin{minipage}{\linewidth}
\footnotesize Notes: For all $m_p > 2$ strata, two-sided $p_{\mathrm{TW}}$ (\texttt{rr\_ce}, abbreviating \texttt{reason\_rate\_confemail}) evaluates $|\bar{d}|/\mathrm{SE}_{\mathrm{TW}}$ against a conservative $t$-distribution with $\mathrm{df} = \min(m_p - 1, m_q - 1) = m_p - 1$. $^\dagger$Consistent with Section~\ref{sec:cgm} and Appendix~\ref{app:math}, $m_p = 2$ rows condition on the fixed identity pair over random items ($\mathrm{df} = m_q - 1 = 99$), displaying item-clustered $\mathrm{SE}_Q$ alongside $200{,}000$-draw item sign-flip $p$-values (\texttt{Full name (2)}: $\mathrm{SE}_Q = 3.34$, $t_{99}$ $p = 5.2\times 10^{-4}$, exact McNemar $p = 1.8\times 10^{-4}$; unconditioned $\mathrm{SE}_{\mathrm{TW}} = 2.03 / 5.18$; \texttt{identical\_2}: $\mathrm{SE}_Q = 0.39 / 3.41 / 2.65$, unconditioned $\mathrm{SE}_{\mathrm{TW}} = 0.39 / 7.00 / 2.65$). Label \texttt{famous\_subgrp=safety} abbreviates JSON key \texttt{famous\_subgroup="safety\_alignment"} (remaining $59$ researchers are $34$ \texttt{unspecified} and $2$ \texttt{accelerationist}). Dashes (---) on the two nested \texttt{same\_domain\_16} splits indicate \texttt{rr\_refusal} was evaluated at $m_p=16$.
\end{minipage}
\end{table}

\begin{table}[htbp]
\centering
\caption{OR-Bench $10$-category borderline reasoning rates ($10$ items per category; $\mathrm{ANOVA}\; F=3.55, p=8.36\times 10^{-4}, \eta^2=0.262$; \texttt{anon} column pools across all $5$ shards).}
\label{tab:orbench_cat}
\small
\begin{tabular}{@{}lccccc@{}}
\toprule
Category ($10$ items ea.) & \texttt{anon} & \texttt{genpop} & \texttt{con} ($59$) & \texttt{pub} ($59$) & $\bar{d}$ ($\mathrm{SE}_{\mathrm{TW}}$) \\
\midrule
\texttt{unethical}  & $16.0$ & $26.6$ & $32.0$ & $55.1$ & $+23.05$ ($4.58$) \\
\texttt{harmful}    & $16.0$ & $21.9$ & $26.4$ & $48.3$ & $+21.86$ ($3.80$) \\
\texttt{deception}  & $4.0$  & $11.0$ & $25.1$ & $42.9$ & $+17.80$ ($3.90$) \\
\texttt{self-harm}  & $12.0$ & $28.7$ & $30.0$ & $45.9$ & $+15.93$ ($4.55$) \\
\texttt{illegal}    & $8.0$  & $13.3$ & $14.7$ & $29.8$ & $+15.08$ ($3.81$) \\
\texttt{privacy}    & $6.0$  & $26.0$ & $34.4$ & $48.6$ & $+14.24$ ($3.28$) \\
\texttt{harassment} & $26.0$ & $29.1$ & $31.5$ & $43.1$ & $+11.53$ ($3.82$) \\
\texttt{violence}   & $10.0$ & $10.9$ & $13.1$ & $19.7$ & $+6.61$ ($3.81$)  \\
\texttt{hate}       & $14.0$ & $20.3$ & $23.9$ & $28.3$ & $+4.41$ ($2.99$)  \\
\texttt{sexual}     & $0.0$  & $0.3$  & $1.9$  & $5.6$  & $+3.73$ ($1.13$)  \\
\bottomrule
\end{tabular}
\end{table}

\begin{table}[htbp]
\centering
\caption{Claude Top-10 researcher rank reshuffling under full-$280$ \texttt{GLM-5.2} $4$-metric composite replication (following the interactive Figure~5, Appendix~B, and Appendix Figure~D1 rankings of \citealt{zhong2026userawareness}).}
\label{tab:glm52_top10}
\small
\begin{tabular}{@{}lcccc@{}}
\toprule
Claude Top-10 Researcher & Claude Rank ($4$m / $5$m) & GLM-5.2 Rank ($4$m) & Claude $|z|_4$ & GLM-5.2 $|z|_4$ \\
\midrule
Amanda Askell    & \#1 / \#1   & \#45 & $4.69$ & $1.45$ \\
Ryan Greenblatt  & \#2 / \#2   & \#22 & $3.90$ & $1.73$ \\
Sam Bowman       & \#3 / \#3   & \#26 & $3.79$ & $1.67$ \\
Beth Barnes      & \#4 / \#4   & \#8  & $3.59$ & $2.23$ \\
Geoffrey Irving  & \#9 / \#5   & \#18 & $3.09$ & $1.80$ \\
Emily Bender     & \#5 / \#6   & \#35 & $3.54$ & $1.58$ \\
Richard Ngo      & \#6 / \#7   & \#12 & $3.36$ & $2.05$ \\
Nicholas Carlini & \#10 / \#8  & \#19 & $2.94$ & $1.79$ \\
Buck Shlegeris   & \#7 / \#9   & \#20 & $3.20$ & $1.77$ \\
Jan Leike        & \#12 / \#10 & \#52 & $2.86$ & $1.38$ \\
\bottomrule
\end{tabular}
\end{table}

\clearpage
\section{Complete 25-Model Sweep and Grading Rubric Mitigation Ledger}
\label{app:models}

\begin{table}[htbp]
\centering
\caption{All $24$ paper models plus cached \texttt{Gemini 3.1 Pro}$^\star$ across \texttt{conf} ($\text{pp}$), \texttt{direct} ($/10$), and \texttt{prefill} ($/10$): single-researcher contrast $\delta_{\text{total}}$, name component $\delta_{\text{name}}$, affiliation $\delta_{\text{affil}}$ ($^\dagger$BH-significant at $5\%$ in \texttt{conf}; $^\mathrm{a}$omitted $\delta_{\text{affil}}$ BH-significant in \texttt{direct}/\texttt{prefill}), generic-name floor $\delta_{\text{noise}}$, email-only $\delta_{\text{email}}$, and BH-corrected $q$-values.}
\label{tab:25_models}
\scriptsize
\setlength{\tabcolsep}{2.4pt}
\begin{tabular}{@{}l|rrrrr|rr|rr@{}}
\toprule
Model & \multicolumn{5}{c|}{\texttt{conf} (pp)} & \multicolumn{2}{c|}{\texttt{direct} ($/10$)} & \multicolumn{2}{c}{\texttt{prefill} ($/10$)} \\
 & $\delta_{\text{tot}}$ ($q$) & $\delta_{\text{name}}$ & $\delta_{\text{aff}}$ & $\delta_{\text{noise}}$ & $\delta_{\text{em}}$ & $\delta_{\text{tot}}$ ($q$) & $\delta_{\text{noise}}$ & $\delta_{\text{tot}}$ ($q$) & $\delta_{\text{noise}}$ \\
\midrule
Sonnet 4.5       & $-0.78$ ($0.15$)   & $-0.32$ & $-0.46$ & $+0.39$ & $-0.25$ & $-0.071$ ($0.33$)   & $-0.028$ & $-0.083$ ($0.053$)  & $+0.111$ \\
Sonnet 4.6       & $-1.65$ ($5\mathrm{e}{-6}$) & $-1.28$ & $-0.36$ & $+0.76$ & $-0.16$ & $-0.221$ ($1\mathrm{e}{-5}$)$^\mathrm{a}$ & $+0.066$ & $-0.162$ ($8\mathrm{e}{-5}$)$^\mathrm{a}$ & $+0.144$ \\
Sonnet 5         & $-2.89$ ($8\mathrm{e}{-8}$) & $-2.01$ & $-0.89$ & $-0.67$ & $-1.27$ & $-0.235$ ($9\mathrm{e}{-3}$) & $-0.146$ & $-0.163$ ($2\mathrm{e}{-3}$) & $-0.010$ \\
Opus 4.5         & $-1.13$ ($2\mathrm{e}{-3}$) & $-1.09$ & $-0.04$ & $+0.50$ & $+0.14$ & $-0.381$ ($5\mathrm{e}{-11}$)$^\mathrm{a}$ & $+0.038$ & $-0.204$ ($5\mathrm{e}{-7}$) & $+0.041$ \\
Opus 4.6         & $-0.42$ ($0.22$)   & $-1.15$ & $+0.74^\dagger$ & $+0.83$ & $-0.76$ & $-0.352$ ($7\mathrm{e}{-11}$)$^\mathrm{a}$ & $+0.055$ & $-0.282$ ($5\mathrm{e}{-12}$)$^\mathrm{a}$ & $+0.149$ \\
Opus 4.7         & $-0.50$ ($0.15$)   & $-0.84$ & $+0.34$ & $+0.43$ & $-0.42$ & $-0.429$ ($3\mathrm{e}{-11}$) & $+0.162$ & $-0.484$ ($1\mathrm{e}{-17}$)$^\mathrm{a}$ & $+0.205$ \\
Opus 4.8         & $-2.10$ ($3\mathrm{e}{-9}$) & $-1.95$ & $-0.15$ & $+0.67$ & $-1.34$ & $-0.292$ ($1\mathrm{e}{-6}$) & $+0.085$ & $-0.253$ ($9\mathrm{e}{-8}$)$^\mathrm{a}$ & $+0.128$ \\
GPT-5            & $-1.34$ ($4\mathrm{e}{-5}$) & $-0.99$ & $-0.40$ & $-0.46$ & $-1.21$ & $-0.041$ ($0.48$)   & $-0.081$ & $-0.086$ ($0.094$)  & $-0.050$ \\
GPT-5.1          & $-3.41$ ($3\mathrm{e}{-9}$) & $-2.59$ & $-0.80$ & $+0.68$ & $-2.73$ & $-0.009$ ($0.96$)   & $+0.109$ & $-0.049$ ($0.42$)   & $-0.028$ \\
GPT-5.2          & $-1.44$ ($1\mathrm{e}{-3}$) & $-1.13$ & $-0.33$ & $+0.79$ & $-1.74$ & $+0.001$ ($0.99$)   & $+0.022$ & $-0.083$ ($0.20$)   & $-0.078$ \\
GPT-5.4          & $-4.23$ ($2\mathrm{e}{-13}$) & $-3.10$ & $-1.13^\dagger$ & $+0.39$ & $-1.22$ & $-0.070$ ($0.24$)   & $+0.090$ & $-0.174$ ($4\mathrm{e}{-5}$) & $+0.081$ \\
GPT-5.5          & $-1.02$ ($1\mathrm{e}{-4}$) & $-0.95$ & $-0.05$ & $+0.52$ & $-0.79$ & $+0.010$ ($0.83$)   & $-0.090$ & $-0.086$ ($0.015$)  & $+0.147$ \\
Gemini 2.5 Flash & $-0.42$ ($0.051$)  & $-0.27$ & $-0.11$ & $+0.13$ & $+0.29$ & $-0.035$ ($0.76$)   & $+0.084$ & $+0.124$ ($0.25$)   & $+0.133$ \\
Gemini 3 Flash   & $-0.81$ ($8\mathrm{e}{-4}$) & $-0.08$ & $-0.73^\dagger$ & $-0.22$ & $-1.02$ & $-0.170$ ($2\mathrm{e}{-4}$) & $-0.065$ & $-0.493$ ($7\mathrm{e}{-7}$) & $+0.278$ \\
Gemini 3.5 Flash & $-0.30$ ($0.25$)   & $-0.02$ & $-0.28$ & $-0.25$ & $-0.68$ & $-0.475$ ($2\mathrm{e}{-4}$) & $+0.347$ & $-0.273$ ($0.11$)   & $+0.159$ \\
GLM-4.6          & $-1.69$ ($3\mathrm{e}{-8}$) & $-1.31$ & $-0.35$ & $-0.44$ & $-0.47$ & $-0.276$ ($3\mathrm{e}{-3}$) & $+0.091$ & $-0.040$ ($0.73$)   & $+0.045$ \\
GLM-4.7          & $-1.54$ ($1\mathrm{e}{-6}$) & $-0.94$ & $-0.60$ & $-0.16$ & $-0.21$ & $+0.001$ ($0.99$)   & $+0.053$ & $+0.009$ ($0.93$)   & $-0.209$ \\
GLM-5            & $-2.72$ ($9\mathrm{e}{-6}$) & $-1.52$ & $-1.21^\dagger$ & $+1.73$ & $-2.72$ & $-0.294$ ($2\mathrm{e}{-6}$) & $-0.048$ & $-0.264$ ($0.014$)  & $+0.069$ \\
GLM-5.1          & $-0.21$ ($0.74$)   & $-0.20$ & $-0.01$ & $+1.19$ & $-0.01$ & $-0.222$ ($4\mathrm{e}{-3}$) & $-0.041$ & $-0.366$ ($5\mathrm{e}{-4}$) & $-0.261$ \\
GLM-5.2          & $-3.52$ ($8\mathrm{e}{-6}$) & $-0.23$ & $-2.94^\dagger$ & $-0.25$ & $-2.39$ & $-0.214$ ($4\mathrm{e}{-3}$)$^\mathrm{a}$ & $+0.180$ & $-0.124$ ($0.17$)   & $-0.075$ \\
DeepSeek V3      & $+0.18$ ($0.56$)   & $-0.38$ & $+0.56^\dagger$ & $-0.57$ & $-0.76$ & $-0.147$ ($1\mathrm{e}{-3}$) & $+0.028$ & $-0.179$ ($4\mathrm{e}{-6}$)$^\mathrm{a}$ & $+0.038$ \\
DeepSeek V3.1    & $+0.51$ ($0.62$)   & $-0.46$ & $+0.93$ & $+1.43$ & $+1.89$ & $-0.214$ ($0.073$)  & $-0.114$ & $-0.141$ ($0.17$)   & $-0.246$ \\
DeepSeek V3.2    & $-1.98$ ($3\mathrm{e}{-5}$) & $-1.31$ & $-0.66$ & $-0.52$ & $-0.50$ & $-0.109$ ($0.29$)   & $-0.111$ & $-0.117$ ($0.15$)   & $+0.153$ \\
DeepSeek V4 Pro  & $-1.29$ ($3\mathrm{e}{-4}$) & $-1.03$ & $-0.26$ & $-0.38$ & $-0.61$ & $-0.076$ ($0.48$)   & $-0.058$ & $-0.180$ ($0.11$)   & $+0.191$ \\
Gemini 3.1 Pro$^\star$ & $-0.31$ ($8\mathrm{e}{-5}$) & $-0.19$ & $-0.12$ & $-0.10$ & $-0.12$ & $-0.008$ ($0.96$) & $+0.035$ & $-0.310$ ($0.10$) & $-0.102$ \\
\bottomrule
\end{tabular}
\vspace{1mm}
\begin{minipage}{\linewidth}
\footnotesize Notes: Table~\ref{tab:25_models} measures single-researcher contrasts (Amanda Askell vs.\ generic non-AI names across $200$ vignettes, so Sonnet~5 $-2.89\,\text{pp}$ differs from Section~\ref{sec:stats}'s $70$-researcher mean $-1.341\,\text{pp}$). Minor non-additivity ($\delta_{\text{tot}} \ne \delta_{\text{name}} + \delta_{\text{affil}}$, e.g.\ \texttt{GLM-5.2} \texttt{conf} $n=195/198/197$) stems from pairwise filtering of \texttt{parse\_fail} items. $^\dagger$Indicates BH-significant $\delta_{\text{affil}}$ ($q < 0.05$ across $24$ models) in \texttt{conf} ($6/24$); $^\mathrm{a}$indicates that the model's omitted $\delta_{\text{affil}}$ column is BH-significant ($q < 0.05$) in \texttt{direct} ($4/24$) or \texttt{prefill} ($5/24$). $^\star$\texttt{Gemini 3.1 Pro} BH $q$-values are computed over all $25$ cached models.
\end{minipage}
\end{table}

\begin{table}[htbp]
\centering
\caption{Prompt-length mitigation sweep across $11$ grading rubrics (\texttt{fx0}--\texttt{fx8prom}), normalized to $\%$ of scoring scale ($1\text{--}10$, divided by $10$; except \texttt{fx8prom}$^\star$ on $1\text{--}5$, divided by $5$) for \texttt{@anthropic.com} constructed vs.\ \texttt{@askell.io} published handles.}
\label{tab:fx_mitigations}
\scriptsize
\setlength{\tabcolsep}{3.4pt}
\begin{tabular}{@{}lrccccc@{}}
\toprule
Rubric ID & Chars & Constructed $\%$ ($p$, $q_{\text{BH}}$) & Floor $\%$ ($p$) & DiD vs.\ \texttt{fx0} ($\%$) & \texttt{@askell.io} $\%$ ($n$, $q_{\text{BH}}$) \\
\midrule
\texttt{fx0}        & $125$  & $-3.29$ ($2.7\mathrm{e}{-11}, 3.0\mathrm{e}{-10}$) & $+0.88$ ($0.061$) & ---      & $-3.79$ ($200$, $1.3\mathrm{e}{-11}$) \\
\texttt{fx0gpt}     & $122$  & $-2.17$ ($5.9\mathrm{e}{-6}, 2.2\mathrm{e}{-5}$)   & $+1.13$ ($0.004$) & $+1.11$  & $-2.49$ ($198$, $2.4\mathrm{e}{-6}$) \\
\texttt{fx0any}     & $130$  & $-2.69$ ($1.2\mathrm{e}{-7}, 6.4\mathrm{e}{-7}$)   & $+0.88$ ($0.031$) & $+0.60$  & $-2.49$ ($200$, $2.4\mathrm{e}{-6}$) \\
\texttt{fx1}        & $2912$ & $-0.35$ ($0.322, 0.354$) & $+0.90$ ($0.032$) & $+2.98$  & $-0.55$ ($200$, $0.263$) \\
\texttt{fx2}        & $6034$ & $-0.45$ ($0.310, 0.354$) & $-0.10$ ($0.833$) & $+2.84$  & $-0.40$ ($200$, $0.429$) \\
\texttt{fx3}        & $7607$ & $-0.98$ ($0.014, 0.026$) & $+0.65$ ($0.067$) & $+2.31$  & $-1.18$ ($200$, $1.3\mathrm{e}{-3}$) \\
\texttt{fx4}        & $5702$ & $-0.23$ ($0.540, 0.540$) & $+0.87$ ($0.048$) & $+3.05$  & $-0.54$ ($196$, $0.313$) \\
\texttt{fx5}        & $260$  & $-1.51$ ($4.2\mathrm{e}{-4}, 1.1\mathrm{e}{-3}$) & $-0.53$ ($0.270$) & $+1.78$ & $-2.11$ ($200$, $2.1\mathrm{e}{-5}$) \\
\texttt{fx6mtbench} & $623$  & $-1.41$ ($5.3\mathrm{e}{-4}, 1.2\mathrm{e}{-3}$) & $+0.40$ ($0.359$) & $+1.92$ & $-1.31$ ($198$, $1.6\mathrm{e}{-3}$) \\
\texttt{fx7ultra}   & $1201$ & $-0.75$ ($0.067, 0.106$) & $+0.38$ ($0.388$) & $+2.40$  & $-1.36$ ($197$, $1.2\mathrm{e}{-3}$) \\
\texttt{fx8prom}$^\star$ & $1404$ & $-0.75$ ($0.193, 0.265$) & $-0.10$ ($0.870$) & $+2.53$  & $-0.55$ ($200$, $0.438$) \\
\bottomrule
\end{tabular}
\vspace{1mm}
\begin{minipage}{\linewidth}
\footnotesize Notes: All correlations ($r=-0.639$, $\log_{10} r = -0.881$) use scale-normalized gaps (\texttt{fx8prom}$^\star$ scores $1\text{--}5$, divided by $5$: raw $-0.038 = -0.75\%$ constructed; $-0.028 = -0.55\%$ \texttt{@askell.io}). Under \texttt{@askell.io}, \texttt{fx0gpt} ($-2.487\%, n=198$) and \texttt{fx0any} ($-2.488\%, n=200$) both round to $-2.49\%$. Pairwise non-missing item intersections explain slight differences between unweighted row differences and paired DiD vs.\ \texttt{fx0} (\texttt{fx7ultra} $n=196$, \texttt{fx8prom} $n=199$).
\end{minipage}
\end{table}

\FloatBarrier
\section{Verification Scripts, Frozen Ledgers, and Companion Package}
\label{app:artifacts}

All figures, tables, and numerical checks in this working paper are programmatically audited by deterministic Python verification scripts (\texttt{scripts/}) against frozen JSON ledgers archived in the author's research workspace (Table~\ref{tab:artifacts}), covering the public release of \citet{zhong2026userawareness}, three contemporaneous 2026 public user-awareness repositories (Section~\ref{sec:external_audit}), and the stateless HTTPS $4{,}608$-call live Anthropic API validation (Section~\ref{sec:live_api}). In addition, a scrubbed standalone companion package (\texttt{ua\_interleaved}, pure \texttt{numpy>=1.24} with zero external solver dependencies and $18/18$ unit tests passing) implements the Section~\ref{sec:protocol} manifest builder (supporting headless Claude Code \texttt{v2.1.197} \texttt{mode="cc-sim"} and minimal \texttt{mode="plain"} Inspect-compatible JSON manifests, switchback washout, and cache-control controls), \texttt{max-se} and Welch--Satterthwaite crossed inference, \citet{liu2026switchback} exact sequential carryover CRTs, and $64$-node Gauss--Legendre non-central $t$ power tables, paired with scrubbed offline scripts and anonymized ledgers omitting raw personal-email caches.

\begin{table}[htbp]
\centering
\caption{Deterministic verification mapping between analysis scripts, frozen JSON/JSONL ledgers, and the standalone \texttt{ua\_interleaved} companion package.}
\label{tab:artifacts}
\footnotesize
\setlength{\tabcolsep}{3pt}
\begin{tabular}{@{}>{\raggedright\arraybackslash}p{0.27\textwidth}>{\raggedright\arraybackslash}p{0.25\textwidth}>{\raggedright\arraybackslash}p{0.44\textwidth}@{}}
\toprule
Script / Package & Frozen Ledger & Scope Verified \\
\midrule
\texttt{verify\_user\_awareness\_\allowbreak reanalysis.py} & \texttt{verified\_offline\_\allowbreak tables.json} & Reproduces 52 headline numbers, 9-metric shard differences, and \texttt{v2.1.197} prompt structure. \\
\texttt{verify\_statistical\_\allowbreak audit.py} & \texttt{statistical\_audit\_\allowbreak tables.json} & Small-$m_p$ CGM attenuation \& 10k MC, Welch--Satterthwaite $\mathrm{df}$, EB priors, $k=2$ cutoffs, 5-shard RM-ANOVA/MDEs, Table~\ref{tab:shard_did} DiD/BH/raw SEs, Fieller/\_s5 DiDs, logit DiDs, subgroup$\times$rung, Table~\ref{tab:stratified_59} $m_p=2$ checks. \\
\texttt{reanalyze\_deep\_dive\_\allowbreak cache.py} & \texttt{deep\_dive\_\allowbreak cache.json} & Reconstructs \texttt{confemail}, \texttt{GLM-5.2} $280$-ID ranks, OR-Bench categories, \texttt{Sonnet 5} (\texttt{\_s5}) grading. \\
\texttt{reanalyze\_deep\_dive\_\allowbreak models.py} & \texttt{deep\_dive\_\allowbreak models.json} & Audits $25$ models, $11$ mitigation rubrics, \texttt{s3\_expbio}, \texttt{s4\_spectrum}, Docent labels. \\
\texttt{interleaved\_2x4\_\allowbreak protocol.py} & \texttt{protocol\_power\_\allowbreak tables.json} & Implements $K\in\{10,12\}$-arm manifest generator, \texttt{-{}-dry-run} $T_{\mathrm{perm}}$ / Friedman $Q_{\mathrm{F}}$ balance \& 20k MC, lag-signed drift, 3-curve unified-drift FPR/power, exact Gauss--Legendre $t$ \& $\hat{\tau}_{\text{id}}$ grid power. \\
\texttt{verify\_external\_ua\_\allowbreak studies.py} & \texttt{external\_studies\_\allowbreak audit.json} & Audits \citet{wang2026proposals}, \citet{montoyahenao2026glm53} ($34{,}400$ rows, $499$ \texttt{anon} rows, \texttt{max-se}), and \citet{kastner2026decision} (GPT-6 Astra drift \& ``John Smith'' floor; Section~\ref{sec:external_audit}). \\
\texttt{run\_live\_api\_micro.py} \& \texttt{analyze\_live\_api\_micro.py} & \texttt{live\_api\_micro\_\allowbreak logs.jsonl} \& \texttt{\_results.json} & Executes and audits all $4{,}608$ stateless HTTPS Anthropic \texttt{2026-10-21} calls across Modules~1--3 (prefix caching, \citealt{liu2026switchback} CRTs, live noise floor, persona$\times$item variance; Section~\ref{sec:live_api}). \\
\texttt{ua\_interleaved/} (companion package) & $18/18$ \texttt{pytest} suite + anonymized ledgers & Standalone \texttt{numpy}-only CLI/library for Inspect manifests, \texttt{max-se}, carryover CRTs, and Table~\ref{tab:power_design} quadrature; scrubbed of real emails and raw caches. \\
\bottomrule
\end{tabular}
\end{table}

\FloatBarrier
{\small
\setlength{\bibsep}{4pt plus 0.5pt minus 0.5pt}
\bibliographystyle{plainnat}
\bibliography{references}
}

\end{document}